\documentclass[11pt,a4paper]{article}
\usepackage[margin=25mm,top=24mm,bottom=24mm,headheight=16pt,headsep=9mm,footskip=12mm]{geometry}
\usepackage{iftex}
\ifPDFTeX
  \usepackage[T1]{fontenc}
  \usepackage{lmodern}
\else
  \usepackage{fontspec}
\fi
\usepackage{amsmath,amssymb,booktabs,array,tabularx,graphicx,fancyhdr,titlesec,tikz,caption,enumitem,microtype}
\usetikzlibrary{arrows.meta,calc,positioning,fit,decorations.pathreplacing}
\definecolor{blue}{HTML}{1D58AB}
\definecolor{ink}{HTML}{172838}
\definecolor{pur}{HTML}{713F9E}
\definecolor{teal}{HTML}{007A71}
\definecolor{muted}{HTML}{586D81}
\definecolor{line}{HTML}{D4DEEA}
\definecolor{rust}{HTML}{B04F30}
\usepackage[colorlinks,linkcolor=blue,citecolor=blue,urlcolor=blue,bookmarksnumbered,pdfauthor={Tian Zhou, Beverly Jin, Linxiao Yang, Xue Wang, Wenwei Wang, Bingqing Peng, Mengni Ye, Jinjie Gu, Liang Sun},pdftitle={RefineICL-2: Thinking in Two Spaces},pdfsubject={Error-driven feature generation for tabular foundation models}]{hyperref}
\fancypagestyle{first}{\fancyhead[L]{\small\sffamily\bfseries\color{blue}RefineICL-2}\fancyhead[R]{\sffamily\small Technical Report\quad\textcolor{muted}{December 2026}}}
\titleformat{\section}{\large\bfseries\color{blue}}{\thesection}{.75em}{}
\titleformat{\subsection}{\normalsize\bfseries\color{blue}}{\thesubsection}{.75em}{}
\titlespacing*{\section}{0pt}{11pt}{8pt}
\titlespacing*{\subsection}{0pt}{9pt}{4pt}
\setlist{nosep,leftmargin=1.45em}
\renewcommand{\arraystretch}{1.16}
\newcommand{\fig}[2]{\par\medskip\begin{minipage}{\linewidth}\centering #1\par\captionof{figure}{#2}\end{minipage}\par\medskip}

\newcommand{\tbl}[2]{\par\smallskip\begin{minipage}{\linewidth}\captionof{table}{#1}\centering\small #2\end{minipage}\par\smallskip}
\newcommand{\lead}[1]{\textbf{#1.}\enspace}
\newcommand{\mdl}{RefineICL-2}
\newcommand{\sys}{RefineICL-2-Thinking}
\newcommand{\E}{\mathbb E}
\newcommand{\R}{\mathbb R}
\DeclareMathOperator{\soft}{softmax}

\DeclareMathOperator{\clip}{clip}
\DeclareMathOperator{\norm}{Norm}
\newcommand{\txt}[1]{\textsf{\bfseries\color{ink}#1}}
\newcommand{\hi}[1]{\textcolor{pur}{\textbf{#1}}}
\tikzset{flow/.style={-{Stealth[length=2mm]},draw=muted,thick},box/.style={rounded corners=2pt,draw=#1!50,fill=#1!5,minimum height=10mm,align=center,inner sep=3pt},dot/.style={circle,fill=#1,inner sep=1.8pt}}
\makeatletter\let\tabinput\@@input\makeatother
\definecolor{gold}{HTML}{BE7821}
\definecolor{sea}{HTML}{087A78}
\definecolor{azure}{HTML}{2164BC}
\definecolor{violet}{HTML}{7840AC}
\definecolor{paper}{HTML}{F4F7FB}
\definecolor{pale}{HTML}{EBF2FC}
\definecolor{navy}{HTML}{122D49}
\tikzset{
 atlas/.style={x=1cm,y=-1cm,text=navy,font=\sffamily\small,inner sep=0pt,line join=round,line cap=round},
 mtitle/.style={font=\sffamily\bfseries\LARGE,anchor=west},
 subtitle/.style={font=\sffamily\small,anchor=west,text=muted},
 sub/.style={font=\sffamily\bfseries\large,anchor=west},
 hd/.style={font=\sffamily\bfseries\small,align=center},
 sm/.style={font=\sffamily\footnotesize,align=center},
 tinylabel/.style={font=\sffamily\fontsize{8}{9.5}\selectfont,align=center},
 flag/.style={fill=#1,text=white,font=\sffamily\bfseries\small,minimum width=5.4mm,minimum height=5.4mm,rounded corners=1.5pt},
 conn/.style={-{Stealth[length=1.85mm,width=1.55mm]},line width=.72pt,draw=#1},
 wire/.style={line width=.72pt,draw=#1},
 tag/.style={rounded corners=2pt,draw=#1!42,fill=#1!6,text=#1,font=\sffamily\bfseries\footnotesize,inner xsep=4pt,inner ysep=3.5pt,align=center},
 op/.style={circle,draw=#1,line width=.85pt,text=#1,fill=white,minimum size=6mm,font=\bfseries\large},
}
\newcommand{\bandhead}[4]{\node[flag=#4] at (.37,#1) {#2};\node[sub] at (.92,#1) {#3};}
\newcommand{\vectorrow}[5]{\begin{scope}[shift={(#1,#2)}]
\foreach \u in {0,...,7}{\pgfmathtruncatemacro{\mix}{28+mod(19*\u+17*#5,64)}
\fill[#4!\mix,rounded corners=.5pt] ({\u*#3/8},0) rectangle ++({#3/8-.029},.21);}
\end{scope}}

\newcommand{\question}[1]{\par\smallskip{\large\bfseries\color{navy}#1\par}\smallskip}
\newcommand{\prediction}[1]{\textcolor{blue}{\textbf{#1}}}
\newcommand{\representation}[1]{\textcolor{sea}{\textbf{#1}}}

\tikzset{lt/.style={anchor=west,font=\sffamily\bfseries\small},rt/.style={anchor=east,font=\sffamily\small},note/.style={font=\sffamily\footnotesize,text=muted,anchor=west},num/.style={font=\sffamily\bfseries\Large},lblcap/.style={anchor=west,font=\sffamily\bfseries\footnotesize}}

\begin{document}
\thispagestyle{first}
\begin{center}
{\fontsize{23}{28}\selectfont\bfseries\color{navy}RefineICL-2:\ Thinking in Two Spaces\par}
\vspace{4pt}{\large\color{blue}Error-Driven Feature Generation for Tabular Foundation Models\par}
\vspace{6pt}
{\linespread{1.06}\small
\normalfont
Tian Zhou\textsuperscript{1},
Beverly Jin\textsuperscript{2},
Linxiao Yang\textsuperscript{1},
Xue Wang\textsuperscript{2},\\
Wenwei Wang\textsuperscript{1},
Bingqing Peng\textsuperscript{1},
Mengni Ye\textsuperscript{2},
Jinjie Gu\textsuperscript{1},
Liang Sun\textsuperscript{1}\\[3pt]
\textsuperscript{1}Ant Group
\qquad
\textsuperscript{2}Independent Researcher
\par}

\vspace{8pt}{\color{blue}\hrule}\vspace{8pt}
\textbf{Abstract}
\end{center}
\begin{list}{}{\setlength{\leftmargin}{5mm}\setlength{\rightmargin}{5mm}}\item\relax
A tabular foundation model can view the same feature in its original units or as a percentile. When these views disagree, which should it trust? When they agree and still fail, what did they miss?

We introduce \textbf{\mdl{}}, a general-purpose tabular foundation model for classification and regression. Its \emph{Thinking policy} learns from the frozen model's errors on held-out training examples through recursive Fourier feature generation in two spaces. In \prediction{prediction space}, it learns how much to trust each view. In \representation{representation space}, it changes how the model attends to labeled examples, enabling it to correct errors shared across views. We further introduce \emph{paired transfer} to efficiently extend adaptation to large ensembles.

Across TabArena and BeyondArena, \sys{} \textbf{outperforms all open-source baselines on three of four tasks}. We release the \href{https://huggingface.co/inclusionAI/LingSante-Pulse-RefineICL-2}{complete Thinking policy and model weights}, a first among the Thinking systems evaluated here.
\end{list}
\fig{\resizebox{\linewidth}{!}{\begin{tikzpicture}[atlas]
\path (0,0) rectangle (15.8,5.73);
\node[lt,navy] at (.08,.27){TabArena classification};
\node[rt,navy] at (15.72,.27){Native model \enspace$\cdot$\enspace \textbf{1954.7 Elo}};
\foreach \x/\co/\spaceName/\desc/\score/\gain in {
.07/blue/Prediction space/Learn which views to trust/1991.3/+36.6,
8.08/sea/Representation space/Learn how to read the examples/1976.4/+21.7}{
\begin{scope}[shift={(\x,0)}]
\fill[\co!5] (0,.86)rectangle(7.65,3.10);
\draw[\co,line width=1.15pt] (0,.86)--(7.65,.86);
\node[sub,\co] at (.28,1.42){\spaceName};
\node[note] at (.29,1.97){\desc};
\node[lt,\co] at (.29,2.64){\score\ Elo};
\node[num,anchor=east,\co] at (7.32,2.54){\gain};
\draw[wire=\co] (3.83,3.1)--(3.83,3.50)--(7.90-\x,3.50);
\end{scope}}
\draw[conn=navy] (7.90,3.50)--(7.90,3.92);
\fill[violet!6] (.07,3.96) rectangle (15.73,5.70);
\node[sub,violet] at (.36,4.48){RefineICL-2-Thinking};
\node[note] at (.36,5.11){Full system evaluated end to end};
\node[rt,navy] at (12.14,4.81){\textbf{2011.7 Elo}};
\node[num,anchor=east,violet] at (15.4,4.79){+57.0};
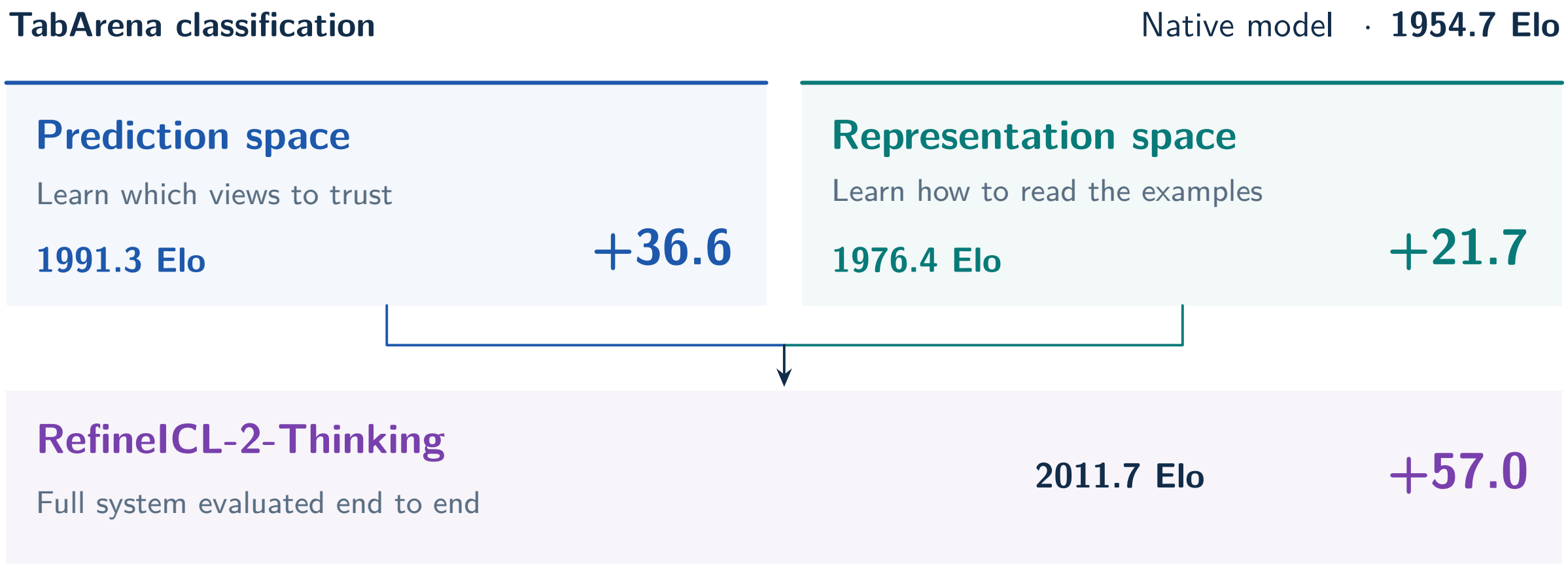
\end{tikzpicture}}}{\textbf{Two spaces, one baseline.} The upper panels evaluate each path separately against the same native classifier. The lower panel reports the full system, including paired transfer and any selected ranking corrections. Table~\ref{tab:paths} isolates the effect of transfer.\label{fig:headline}}
\par\medskip
{\sffamily\small\color{navy}\hrule height .6pt\vspace{8pt}
\begin{tabular*}{\linewidth}{@{\extracolsep{\fill}}lrrrr@{}}
&\multicolumn{2}{c}{\textbf{Classification}}&\multicolumn{2}{c}{\textbf{Regression}}\\
\cmidrule(lr){2-3}\cmidrule(l){4-5}
\textbf{Main comparison} & Elo & Rank & Elo & Rank\\
TabArena & 2011.7 & \textbf{2/123} & 2481.3 & \textbf{3/117}\\
BeyondArena & 1471.6 & \textbf{4/55} & 1562.7 & \textbf{3/54}
\end{tabular*}}
\clearpage
\section{Introduction}
\question{When reweighting cannot separate two rows}
Consider two loan applicants. One earns twice as much as the other and carries three times the debt. Four views of a credit model assign both applicants a 10\% risk of default. Even if we choose different weights for each applicant, every weighted average still gives both 10\%. Yet the training table may contain borrowers with similar income and debt profiles whose repayment histories differ.

\fig{\resizebox{\linewidth}{!}{\begin{tikzpicture}[atlas]
\path (0,0) rectangle (15.8,4.7);
\draw[line] (7.88,.03)--(7.88,4.55);
\foreach \x/\co/\s/\b in {0/blue/When views disagree/Weights affect the estimate,8.27/sea/When views agree/All weights give the same estimate}{
\begin{scope}[shift={(\x,0)}]
\node[lt,\co] at (.12,.31){\s};
\node[note] at (.12,.88){\b};
\foreach \y/\l in {1.85/A,2.83/B}{
\node[hd] at (.36,\y){\l};
\draw[line] (.98,\y)--(7.02,\y);}
\foreach \p in {0,0.25,0.5,0.75,1}{\draw[muted!60] (.98+6.04*\p,3.42)--++(0,.08);
\node[sm,muted] at (.98+6.04*\p,3.82){\p};}
\draw[muted!60] (.98,3.42)--(7.02,3.42);
\end{scope}}
\foreach \y/\a/\b/\c/\d in {1.85/.1/.18/.25/.67,2.83/.14/.68/.76/.85}{
\foreach \v/\s in {\a/45,\b/60,\c/75,\d/100}{\fill[blue!\s] (.98+6.04*\v,\y)circle(.102);}
\foreach \j in {0,1,2,3}{\fill[sea] (9.25+.604,\y-.24+.16*\j)circle(.066);}
\node[sm,anchor=west,sea] at (10.25,\y){All four predict 0.10};}
\node[sm,muted] at (4,4.46){Estimated risk};
\node[sm,muted] at (12.27,4.46){Estimated risk};
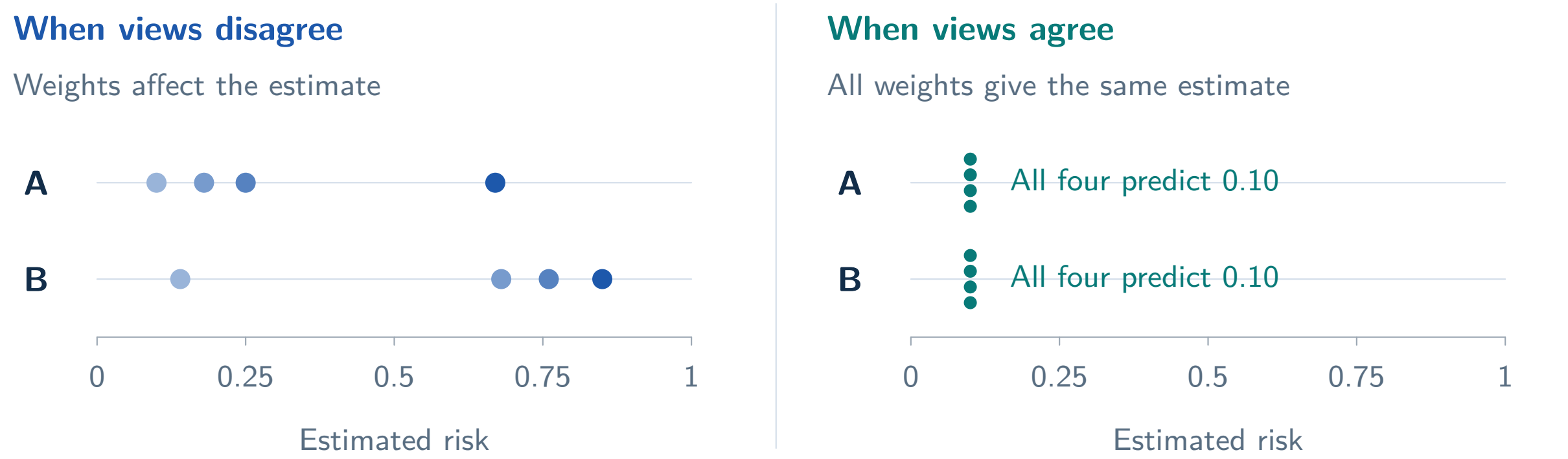
\end{tikzpicture}}}{\textbf{The limits of reweighting.} Each dot is one view's estimate of default probability. On the left, the weights can change the estimates. On the right, separating the two applicants requires evidence beyond the four scores.\label{fig:collision}}

In-context learning (ICL) lets us use a labeled row in two ways~\cite{pfn}. It can supply context for another prediction, or we can hide its label and ask the model to predict it. For past borrowers, we know the outcome. We can therefore check whether changing the weight of a view or the way the model reads the context would have reduced the error.

\lead{Two spaces for adaptation}Each choice of preprocessing and random seed gives one view of a row. In prediction space we learn how much to trust each view for a particular applicant. In representation space we change how the model reads past examples. TuneTables~\cite{tune} learns a compact context. We learn a map on the encoded support rows and a scale for their attention keys.

\lead{Error-driven feature generation}A feature that predicts the label well may duplicate information the model already uses. We score features by the errors they could correct. We use Hermite polynomials to model interactions and feed selected Fourier features back into the next round of search.

\lead{Paired transfer}Stacked generalization~\cite{stacking} learns from the outputs of other predictors. We also measure how those outputs change. We evaluate the same eight views before and after adapting the support memory. Their shift in log odds gives a correction for a larger ensemble, even when the ensembles start from different estimates.

\lead{What changes from table to table}Suppose a table contains several loans per borrower. To predict the risk of a first loan, we hold out all loans by the same borrower. To forecast defaults next month, we validate on later months using earlier records. The resulting errors guide feature selection, support adaptation and the weight assigned to each view.
\clearpage
\section{RefineICL-2}
An income can be high in one population and ordinary in another. A debt burden may stand out only in relation to income. To represent both effects, we let the encoder compare combinations of features across rows while it still has access to individual columns.

\fig{\resizebox{\linewidth}{!}{\begin{tikzpicture}[atlas]
\path (0,0) rectangle (15.8,7.12);
\bandhead{.42}{A}{Compare feature combinations across rows}{navy}
\foreach \x/\txt in {1.71/Feature tokens,6.05/Four readout slots,9.99/Across rows,14.13/Row states}{
\node[hd] at (\x,1.15){\txt};}
\foreach \i in {0,1,2,3,4}{
\pgfmathsetmacro{\yy}{1.57+.346*\i+.13*int(\i/4)}
\ifnum\i=4\def\col{gold}\else\def\col{navy}\fi
\foreach \j in {0,...,5}{\pgfmathtruncatemacro{\c}{16+mod(13*\i+23*\j,57)}
\fill[\col!\c] (.36+.46*\j,\yy)rectangle++(.421,.277);}
\foreach \j in {0,...,3}{
\pgfmathtruncatemacro{\k}{19+mod(23*\i+13*\j,45)}
\fill[\col!\k] (4.63+.715*\j,\yy)rectangle++(.66,.277);
\fill[\col!\k] (8.58+.715*\j,\yy)rectangle++(.66,.277);}
\ifnum\i=4\vectorrow{12.68}{\yy+.04}{2.99}{gold}{\i}\else\vectorrow{12.68}{\yy+.04}{2.99}{sea}{\i}\fi}
\foreach \x/\y in {3.31/4.36,7.62/8.34,11.63/12.43}{\draw[conn=navy] (\x,2.39)--(\y,2.39);}
\draw[navy,Stealth-Stealth,thick] (4.74,2.06)--(7.29,2.06);
\draw[sea,thick,Stealth-Stealth] (9.62,1.62)--(9.62,2.83);
\draw[sea,thick,-Stealth] (9.62,2.83)--(9.62,3.31);
\foreach \x/\txt in {1.71/Query in gold,6.05/Within each row,9.99/Blocks 2--6,14.13/$4\times256$}{
\node[sm,muted] at (\x,3.82){\txt};}
\draw[line] (.1,4.15)--(15.65,4.15);
\bandhead{4.66}{B}{Read the support memory}{navy}
\node[rt,muted] at (15.65,4.66){24 attention-gated ICL layers \quad / \quad FFN-free};
\node[hd,sea] at (1.81,5.69){Support states};
\node[sm] at (1.81,6.24){+ 8 task registers};
\draw[conn=sea] (3.44,5.74)--(4.68,5.74);
\node[hd,sea] at (5.93,5.71){Support keys};
\node[sm] at (5.93,6.24){and values};
\draw[conn=navy] (7.31,5.74)--(8.32,5.74);
\node[hd] at (9.72,5.71){Gated read};
\node[sm,gold] at (9.72,6.52){Query};
\draw[conn=gold] (9.72,6.29)--(9.72,5.99);
\draw[conn=blue] (11,5.74)--(12.68,5.74);
\node[sm,muted] at (11.85,6.22){Head};
\node[hd,blue] at (14.19,5.70){Class logits};
\foreach \i/\len in {0/.95,1/1.98,2/.4}{\fill[blue!80] (13.16,6.08+.17*\i)rectangle++(\len,.11);}
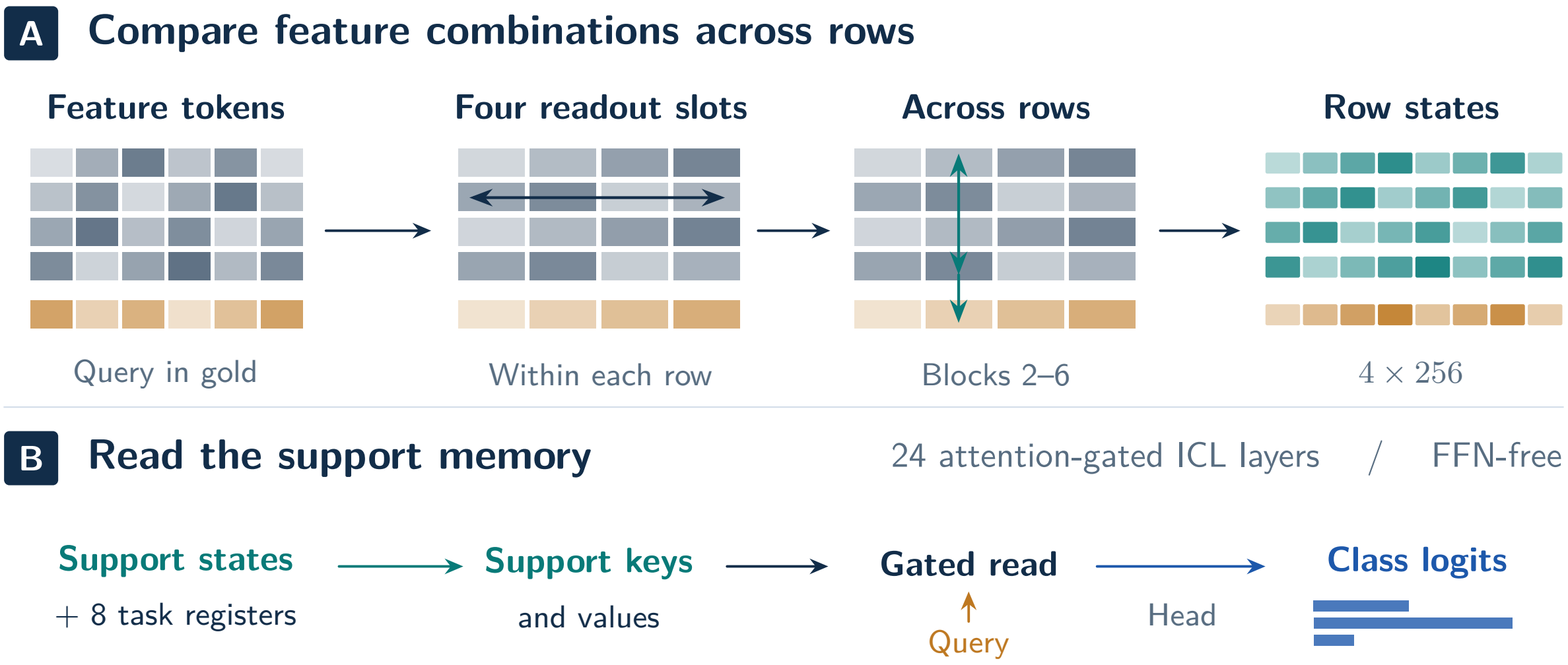
\end{tikzpicture}}}{\textbf{One forward pass and two places to learn.} A query reads the labeled rows throughout. Teal marks the support states and keys that the policy can adapt. Blue marks the class scores available to the prediction path. The two paths share the pretrained weights.\label{fig:backbone}}

\lead{Cross-row readout exchange}Kumo's four readout tokens summarize each row and skip column attention~\cite{kumoPaper,kumo}. In \mdl{}, the four slots also participate in column attention in blocks two through six. Each slot compares its partial summary with the corresponding summaries of labeled rows. The next within-row operation can use that comparison to revise the summary. After block six we concatenate the four 256-dimensional slots into one row state.

\lead{A memory the query can read}We add label information to the support states and append eight learned registers. In 24 FFN-free ICL layers, each receiving state gates an attention update, following RefineICL~\cite{first}. A query reads this evolving memory through layer-specific keys. We can therefore change the evidence it receives by moving the stored states or by changing the relative importance of key coordinates.

\lead{From one prediction to many views}The final query state feeds a two-layer classifier. Repeating the pass with different feature transformations and random seeds gives several views of the same row. The query can read cached support states, so fitting a table once serves many future queries.

\lead{What remains fixed}We follow Kumo's three-stage training framework~\cite{kumoPaper,kumo} for \mdl{}. We freeze the 163M-parameter classifier and learn a policy for each new table. Appendix~\ref{app:backbone} gives the backbone equations.
\clearpage

\section{Thinking through feature generation}
\subsection{A feature can predict the label and still hurt the model}
A duplicate of a column that separates most defaulters from other borrowers will score well against the labels. It offers little help on the cases the original column fails to resolve.

We tested a simple feature selection rule on TabArena classification. We projected numerical inputs onto random directions and ranked sine--cosine pairs by their association with class indicators. Each round appended two of 128 pairs to the next search input. We compared fixed proposals with proposals whose covariance adapts to high-scoring directions. After four rounds, both searches gave the classifier sixteen extra columns.

\fig{\resizebox{\linewidth}{!}{\begin{tikzpicture}[atlas]
\path (0,0)rectangle(15.8,5.42);
\node[lt] at (.1,.22){Training association};
\node[lt] at (8.49,.22){Final test performance};
\draw[line] (7.96,.1)--(7.96,5.24);
\foreach \y/\v in {4.15/0.2,2.79/0.4,1.43/0.6}{
\draw[line] (.87,\y)--(7.46,\y);\node[sm,muted] at (.42,\y){\v};}
\draw[muted!65,thick,dashed] plot coordinates {(1.33,3.8678)(2.84,2.7254)(4.35,2.038)(5.86,1.5653)};
\draw[blue,line width=1.45pt] plot coordinates {(1.33,3.6924)(2.84,2.4303)(4.35,1.6333)(5.86,1.1192)};
\foreach \j/\a/\b in {0/.2673/.2415,1/.4529/.4095,2/.5701/.5106,3/.6457/.5801}{
\fill[blue] (1.33+1.51*\j,5.51-6.8*\a) circle (.077);
\draw[muted,fill=white] (1.33+1.51*\j,5.51-6.8*\b) circle (.061);
\node[sm] at (1.33+1.51*\j,4.59){\the\numexpr\j+1\relax};}
\node[note,blue] at (6.07,.97){0.646};
\node[note] at (6.07,1.86){0.580};
\node[lblcap,blue] at (.93,.92){Adaptive proposals};
\node[note] at (4.64,3.57){Fixed proposals};
\node[sm,muted] at (3.56,5.08){Search round};
\node[num,rust,anchor=west] at (8.5,1.52){82.5\%};
\node[rt] at (15.55,1.54){of splits declined};
\fill[rust] (8.52,2.21)rectangle++(5.77,.66);
\fill[sea] (14.29,2.21)rectangle++(1.23,.66);
\node[lblcap,rust] at (8.52,3.34){475 worse};
\node[sm,sea,anchor=east] at (15.52,3.34){101 better};
\node[note] at (8.52,4.43){Original inputs + 16 selected columns};
\node[note] at (8.52,4.97){compared with the original inputs alone};
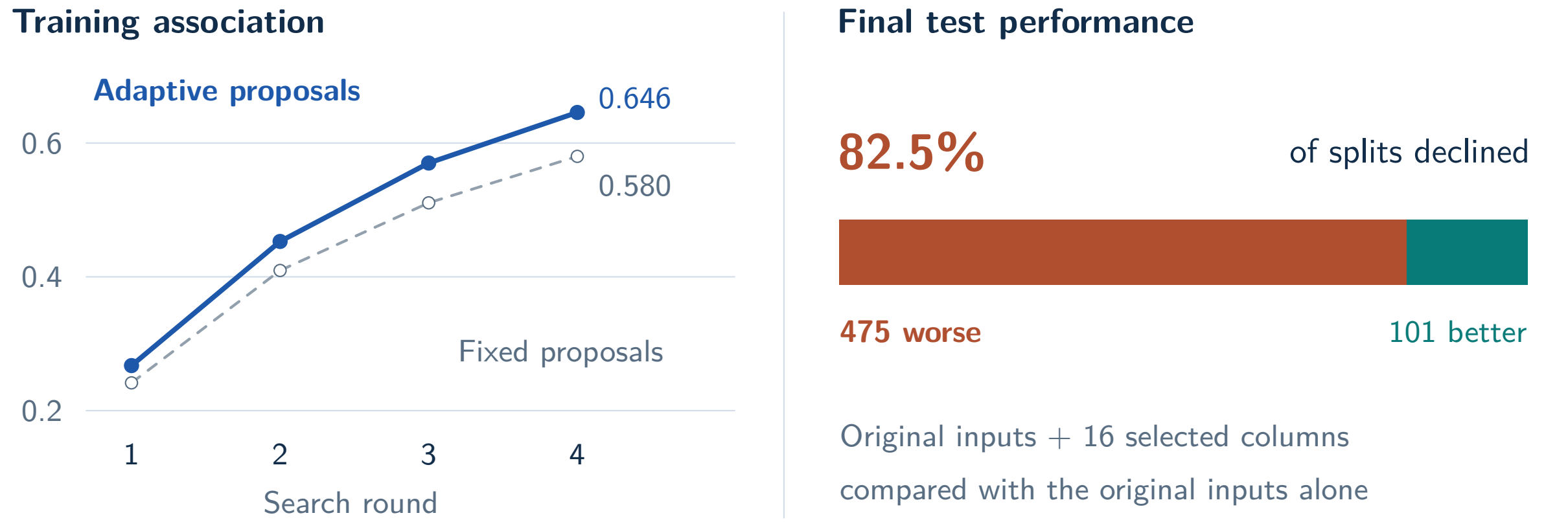
\end{tikzpicture}}}{\textbf{Training association and final predictive performance.} Left, median training association for each search. We sum squared correlations with class indicators and average over the two retained pairs. Right, the adaptive search after four rounds versus the native classifier. Eighteen splits had no eligible columns.\label{fig:association}}

For both searches, training association rose from the first to the fourth round on \textbf{all 576} eligible splits. Yet the adaptive search produced a worse classifier on \textbf{475 of the 576} test splits. Label association ignores what the current model already knows.

\subsection{Ask what changes if the feature is used}
Let $p_i$ be a class distribution predicted for a training row whose label was hidden from the model. For cross-entropy, the negative gradient with respect to the logits is $r_i=e_{y_i}-p_i$. A feature that changes the logits by $\delta_i$ offers first-order improvement
\[
                 \sum_i r_i^\top\delta_i .
\]
Consider two positive examples. If their current probabilities are $0.95$ and $0.20$, a $0.2$ increase in the positive logit has approximate gains of $0.01$ and $0.16$. The same feature can be sixteen times as valuable on the example the model finds difficult.

We use this dependence on the current prediction to guide the search. Hermite terms expose interactions, and recursive Fourier features let one discovery shape the next proposal.
\clearpage
\subsection{Hermite features expose interactions}
A member that disagrees with its peers may be valuable when confident and unreliable when uncertain. A model that scores disagreement and uncertainty independently gives disagreement the same slope at every confidence level. One extra product lets that slope change sign.

For standardized coordinates $u,v$, the second-order Hermite features include
\[
           (u^2-1)/\sqrt{2},\qquad uv,\qquad (v^2-1)/\sqrt{2}.
\]
A coefficient on $uv$ changes the effect of $u$ with $v$. The squares let a response at both extremes differ from the response near the center. For independent standard Gaussian coordinates these terms are orthogonal to the linear features. With observed data we can measure overlap directly. If $F$ is the current feature matrix, $g_\perp=(I-P_F)g$ is the part of a candidate outside its column space. For a least-squares fit with residual $r$, the reduction in half squared error is
\[
       \Delta(g)=\frac{(g_\perp^\top r)^2}{2\|g_\perp\|^2}
       \quad(g_\perp\ne0).
\]
An exact duplicate has zero gain. This calculation motivates the local loss estimates used for classification. Appendix~\ref{app:theory} develops both cases.

\subsection{Recursive random Fourier features}
Given coordinates $z_t$, draw a direction $w$ and form a pair
$\phi_w(z_t)=(\cos(w^\top z_t),\sin(w^\top z_t))$~\cite{rff}. Score the effect of using the pair, retain the best candidates and append their scaled coordinates to $z_t$. Recompute the errors under the updated predictor. Each round changes the inputs to the next search and the residuals against which candidates are scored.

\fig{\resizebox{\linewidth}{!}{\begin{tikzpicture}[atlas]
\path (0,0) rectangle(15.8,3.37);
\foreach \x/\t/\co in {0/First direction/navy,5.20/Recursive direction/violet}{
\begin{scope}[shift={(\x,0)}]
\node[lt,\co] at (.07,.27){\t};
\draw[line] (.1,1.58)--(4.46,1.58);
\foreach \j in {0,1,2}{\draw[line] (.12+2.12*\j,.81)--++(0,1.6);}
\end{scope}}
\draw[navy,line width=1.08pt] plot[domain=0:360,samples=100] ({.12+.01178*\x},{1.58-.67*sin(\x)});
\draw[violet,line width=1.08pt] plot[domain=0:360,samples=160] ({5.32+.01178*\x},{1.58-.67*sin(2*\x+80.21409*sin(\x))});
\draw[conn=violet] (4.47,1.58)--(5.19,1.58);
\node[sm] at (2.24,2.94){$f(x)=\sin x$};
\node[sm] at (7.43,2.94){$\sin(2x+1.4 f(x))$};
\draw[line] (10.1,.05)--(10.1,3.21);
\node[lt] at (10.53,.27){Selection signal};
\node[lblcap,blue] at (10.53,1.04){Prediction};
\node[note] at (10.53,1.56){Gain from shifting logits};
\node[lblcap,sea] at (10.53,2.25){Representation};
\node[note] at (10.53,2.77){Gradient through memory};
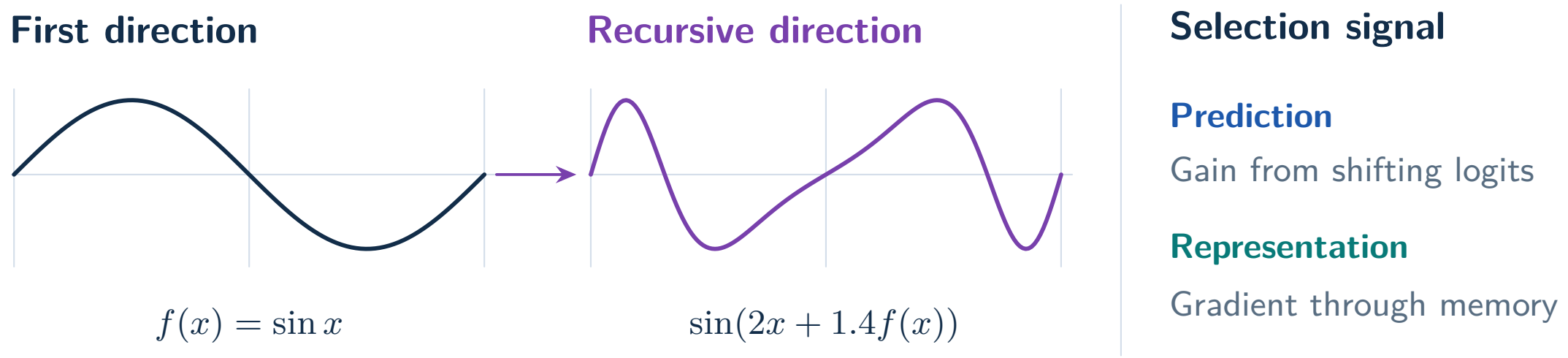
\end{tikzpicture}}}{\textbf{A later feature can depend on an earlier one.} The second curve uses the first sine coordinate in its phase. The last panel gives the selection signal in each space. Curves illustrate the recursion in one dimension.\label{fig:waves}}

A later phase can contain $a^\top z_0+b\sin(w^\top z_0)$. It can vary rapidly in one region and slowly in another. In prediction space we ask whether it improves the current scores. In representation space we ask whether changing a stored example helps another row. That distinction determines the feedback for the search.
\clearpage

\section{Thinking in two spaces}
In representation space we change the evidence presented to the frozen predictor. In prediction space we combine or correct its outputs. For classification we adapt encoded support rows and attention keys. For regression we transform features and targets, then combine predictions on the original target scale (Appendix~\ref{app:reg}).\par
For classification, we save each view's scores on held-out training rows. To adapt the support memory, we also sample training rows to serve as \emph{pseudo-queries}. We hide their labels during the forward pass and differentiate their prediction loss through the frozen network.

\fig{\resizebox{\linewidth}{!}{\begin{tikzpicture}[atlas]
\path (0,0)rectangle(15.8,15.38);
\fill[navy] (.05,.05)rectangle(15.75,1.84);
\foreach \i in {0,1,2,3}{
\foreach \j in {0,1,2,3,4,5}{
\pgfmathtruncatemacro{\s}{32+mod(31*\i+17*\j,65)}
\fill[white!\s!navy] (.55+.33*\j,.36+.30*\i)rectangle++(.292,.259);}
\ifnum\i=2\draw[white,dashed] (2.63,.36+.30*\i)rectangle++(.36,.259);
\else\fill[white] (2.63,.36+.30*\i)rectangle++(.36,.259);\fi}
\node[anchor=west,font=\sffamily\bfseries\large,white] at (3.46,.64){One training table, one frozen RefineICL-2};
\node[anchor=west,white,font=\sffamily\small] at (3.46,1.26){Errors on held-out training rows guide both paths.};
\foreach \x/\co/\spaceTitle/\spaceQ/\spaceSource/\a/\b/\c/\d in {
.04/blue/Prediction space/Estimate the value of each view./Scores on held-out rows/Hermite interactions/Fit weights from reliability signals./Family disagreement/Scale a family's deviation.,
8.1/sea/Representation space/Adapt how queries read the table./Loss on pseudo-queries/Context learning/Move support states and rescale keys./Support gradients/Learn a correction to stored rows.}{
\begin{scope}[shift={(\x,0)}]
\draw[conn=\co] (3.78,1.85)--(3.78,2.47);
\fill[\co!5] (0,2.55)rectangle(7.62,12.26);
\draw[\co,line width=1.2pt] (0,2.55)--(7.62,2.55);
\node[sub,\co] at (.37,3.13){\spaceTitle};
\node[anchor=west,font=\sffamily\small] at (.37,3.8){\spaceQ};
\node[lblcap,\co] at (.37,4.59){\spaceSource};
\node[lt] at (.37,6.72){\a};
\node[note] at (.37,7.22){\b};
\node[lt] at (.37,8.82){\c};
\node[note] at (.37,9.35){\d};
\draw[conn=\co] (3.78,12.27)--(3.78,12.86)--(7.83-\x,12.86)--(7.83-\x,13.3);
\end{scope}}
\foreach \i/\h in {0/.45,1/.5,2/.94,3/.85,4/.24,5/.30,6/.72,7/.65}{
\pgfmathtruncatemacro{\g}{50+13*int(\i/2)}
\fill[blue!\g] (.51+.43*\i,6.02)rectangle++(.35,-\h);}
\draw[blue] (.43,6.02)--(4,6.02);
\node[sm,blue] at (5.84,5.54){2 groups\\8 views each};
\foreach \i in {0,1,2}{\vectorrow{8.55}{5.05+.32*\i}{2.89}{sea}{\i}}
\foreach \h/\w in {5.16/.8,5.48/1.3,5.80/.6}{\draw[sea,line width=\w pt,-Stealth] (13.05,5.46)--(11.65,\h);}
\node[sm,sea] at (14.21,5.50){8 matched\\views};
\fill[violet] (.08,7.69)rectangle(15.7,8.34);
\node[hd,white] at (7.89,8.01){Recursive random Fourier features\quad $\cdot$ \quad Select, update, search again};
\foreach \x/\co/\lab/\val in {.04/blue/Prediction from $6 \times 8$ views/$p_A$,8.1/sea/Change in 8 views/$\log p_1-\log p_0$}{
\draw[\co!32] (\x+.38,10.98)--++(6.84,0);
\draw[\co!22] (\x+.48,10.20)--++(2.48,0);
\draw[\co] plot[variable=\xwave,domain=0:360,samples=55] ({\x+.48+.0068*\xwave},{10.2-.33*sin(\xwave)});
\draw[conn=violet] (\x+3.15,10.2)--(\x+4.29,10.2);
\draw[\co!22] (\x+4.57,10.20)--++(2.48,0);
\draw[\co,thick] plot[variable=\xwave,domain=0:360,samples=95] ({\x+4.57+.0068*\xwave},{10.2-.33*sin(2*\xwave+80.21409*sin(\xwave))});
\node[lt,\co] at (\x+.38,11.59){\lab};
\node[rt,\co] at (\x+7.16,11.59){\val};}
\node[font=\sffamily\bfseries\large,violet] at (7.89,13.75){Paired transfer};
\node[sm] at (7.89,14.39){Apply the bounded change to the 48-view prediction.};
\node[sm,muted] at (7.89,14.97){Binary ranking can refine close decisions after transfer.};
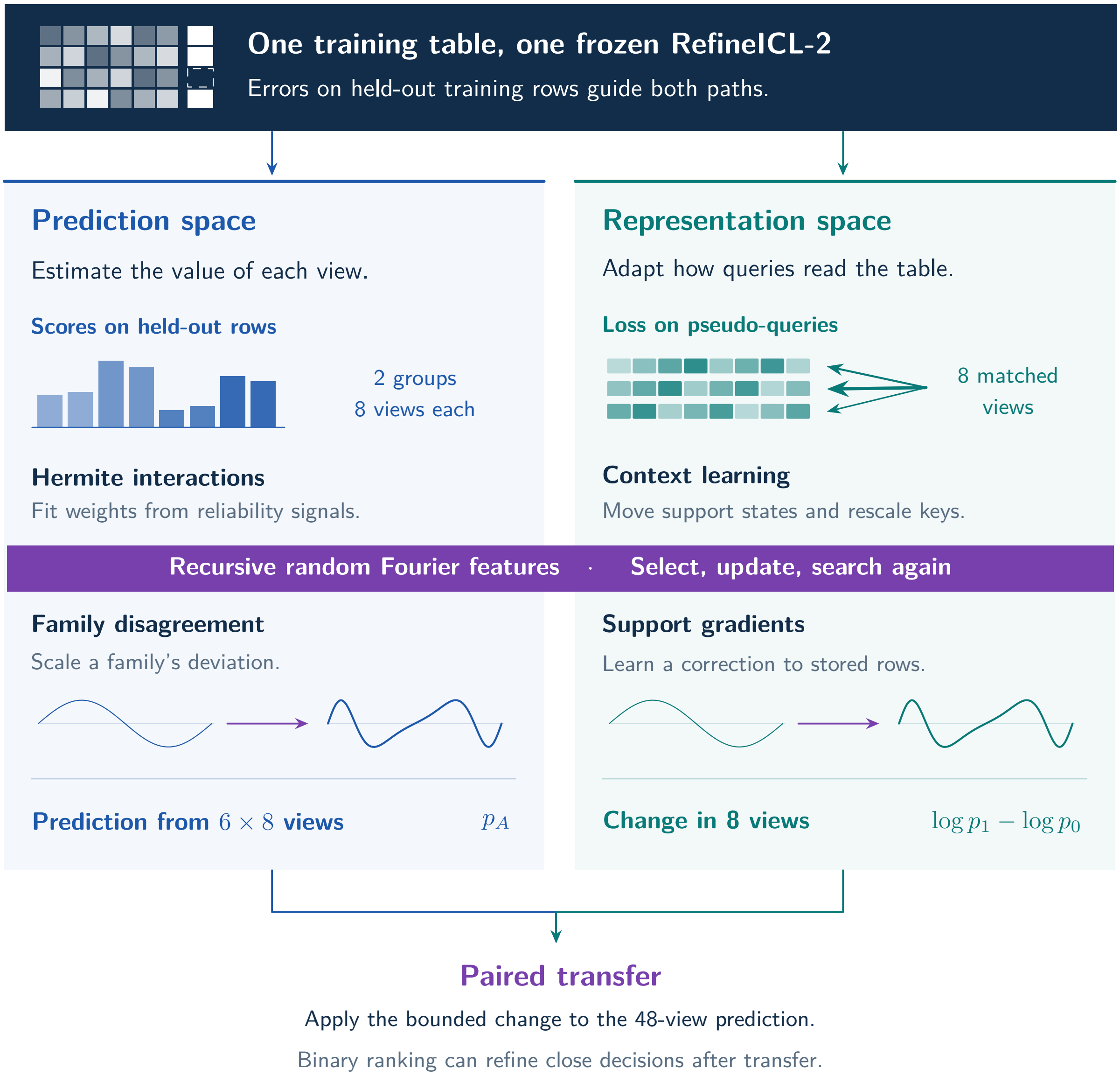
\end{tikzpicture}}}{\textbf{Two paths through the classifier.} Two groups of eight views supply held-out training scores. At prediction time, six groups of eight give the estimate on the left. The right path measures the change in eight matched views after support adaptation.\label{fig:spaces}}

We can test many score corrections on saved predictions. Evaluating a change to memory requires passing the revised states through the network. Paired transfer lets us fit the adapter on eight views and use its effect in an ensemble six times as large.
\clearpage
\subsection{Prediction space. Learning when to trust a view}
A view is a prediction from the same network under one choice of preprocessing and random seed. A view based on income rank preserves ordering, while one based on dollar amounts preserves distances. A few extreme incomes can change the latter considerably. The policy learns how to weight the two views for each applicant.

\lead{Learn the value of a disagreement}Within each group of eight views we describe a member using its agreement with the consensus, logit spread, entropy and probability distance. A model fitted on predictions for held-out training rows maps these four coordinates, their Hermite interactions and the preprocessing family to a reliability score. A softmax converts the scores to weights, with one quarter of the mass reserved for uniform averaging.

\fig{\resizebox{\linewidth}{!}{\begin{tikzpicture}[atlas]
\path (0,0)rectangle(15.8,4.68);
\node[lt] at (.1,.22){One interaction};
\node[lt] at (7.79,.22){From scores to weights};
\draw[muted,-Stealth] (1.08,3.92)--(1.08,.68);
\draw[muted,-Stealth] (.88,2.32)--(6.48,2.32);
\draw[blue,very thick] (1.35,3.46)--(5.64,1.18);
\draw[rust,very thick] (1.35,1.18)--(5.64,3.46);
\node[sm,rotate=90] at (.48,2.32){Reliability score};
\node[sm] at (3.48,4.27){Standardized disagreement $u$};
\node[sm,blue] at (5.55,.84){Confident, $v=-1$};
\node[sm,rust] at (5.55,3.83){Uncertain, $v=+1$};
\node[sm] at (1.47,2.62){$-1$};\node[sm] at (5.64,2.62){$+1$};
\draw[line] (7.15,.07)--(7.15,4.5);
\node[note] at (7.79,.83){Illustrative mixture on one row};
\foreach \j/\h in {0/.06,1/.09,2/.20,3/.17,4/.05,5/.08,6/.13,7/.22}{
\fill[blue!24] (8+.91*\j,3.49)rectangle++(.59,-.3125);
\fill[blue] (8+.91*\j,3.1775)rectangle++(.59,.3125-10*\h);
\node[sm] at (8.295+.91*\j,3.86){\the\numexpr\j+1\relax};}
\draw[navy,dashed] (7.85,2.24)--(15.32,2.24);
\node[note] at (7.89,4.34){View index \quad $\cdot$ \quad Dashed line at $1/8$};
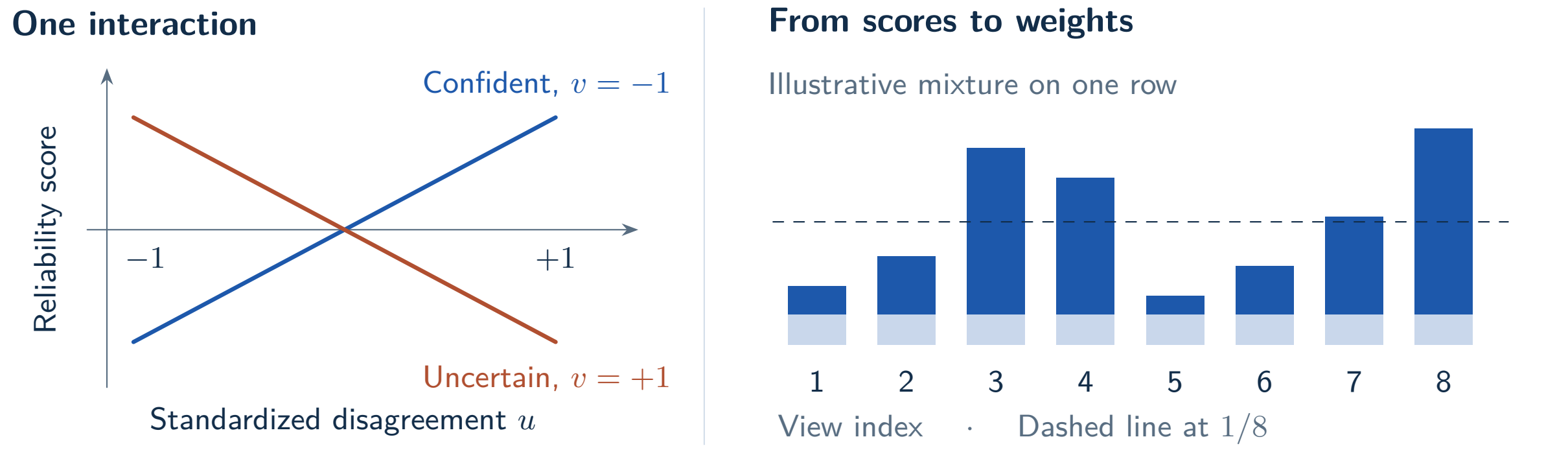
\end{tikzpicture}}}{\textbf{How an interaction changes a vote.} In this example a member's reliability score contains $-uv$, where $u$ measures disagreement and $v$ is standardized entropy. The slope reverses when uncertainty changes. The coefficients are fitted anew on each table.\label{fig:trust}}

\lead{How the table supplies the feedback}For each training fold we make predictions using the other folds as context. The outcomes of these held-out rows let us learn whether the product of disagreement and entropy predicts better ordering for binary labels or lower log loss for multiple classes. The learned rule assigns a fresh weight to every view of each new row.

\lead{Find where a family still helps}We use six groups of eight views. Each group has two members per preprocessing family and four families. A family can have a modest average weight and still be valuable for a small population. Let $d_{ig}$ be the difference between family $g$'s logits and the consensus on row $i$. We search for a sine--cosine pair $\phi_i$ that modulates this difference,
\[
               \delta_i=d_{ig}(\phi_i^\top v),\qquad v\in\mathbb R^2.
\]
For each candidate, a two-variable quadratic fit predicts how much the loss will fall. We take a half step with the best pair and add its coordinates to the next search. Four rounds let early discoveries shape later corrections. Auxiliary predictions from input interactions and alternative encodings of the target complete the estimate $p_A$ (Appendix~\ref{sec:auxiliary}).

\lead{The limit of a vote}When all families give the same centered logits, every $d_{ig}$ is zero. Reweighting those logits leaves the prediction unchanged. A support map can still change the attention read before the model computes the logits.
\clearpage
\subsection{Representation space. Adapting the support memory}
Two applicants with identical scores may have different neighbors in the training table. An attention read that gives more weight to examples with a similar debt burden could separate their risks. We call the process of learning how to read the labeled rows \emph{context learning}.

\fig{\resizebox{\linewidth}{!}{\begin{tikzpicture}[atlas]
\path (0,0)rectangle(15.8,5.85);
\node[lt] at (.08,.31){One adaptation episode};
\node[rt,muted] at (15.59,.31){Training rows take turns as pseudo-queries};
\foreach \j in {0,1,2,3,4,5,6}{
\ifnum\j<5\def\co{navy}\else\def\co{gold}\fi
\pgfmathsetmacro{\y}{1.13+.375*\j+.25*int(\j/5)}
\vectorrow{.18}{\y}{2.06}{\co}{\j}
\ifnum\j<5\fill[navy] (2.4,\y)rectangle++(.38,.21);\else\draw[gold,dashed] (2.4,\y)rectangle++(.38,.21);\fi}
\node[sm] at (1.49,4.49){Support above\\Pseudo-queries below};
\draw[conn=navy] (2.91,1.96)--(3.78,1.96);
\fill[sea!8] (3.89,1.12)rectangle(6.9,2.81);
\node[hd,sea] at (5.395,1.57){Row map};
\node[sm] at (5.395,2.23){+ Fourier pairs};
\draw[conn=sea] (7.00,1.96)--(7.85,1.96);
\draw[conn=gold] (2.91,3.51)--(7.85,3.51);
\node[sm,muted] at (5.10,3.91){Pseudo-query states};
\fill[paper] (7.98,1.1)rectangle(11.85,4.08);
\node[hd] at (9.915,1.58){Frozen model};
\node[sm] at (9.915,2.17){24 ICL layers};
\fill[sea!13] (8.26,2.75)rectangle(11.57,3.75);
\node[hd,sea] at (9.915,3.25){Key scales};
\draw[conn=navy] (11.98,2.06)--(13.03,2.06);
\node[hd,violet] at (14.33,2.06){Episode loss};
\node[sm,gold] at (14.33,1.02){Pseudo-query labels};
\draw[conn=gold] (14.33,1.29)--(14.33,1.73);
\draw[conn=violet,preaction={draw=white,line width=2.8pt},rounded corners=3pt] (14.33,2.42)--(14.33,4.96)--(7.30,4.96)--(7.30,2.56)--(6.91,2.56);
\draw[conn=violet] (9.91,4.96)--(9.91,3.8);
\node[sm,violet] at (10.5,5.45){Backpropagate to the two maps};
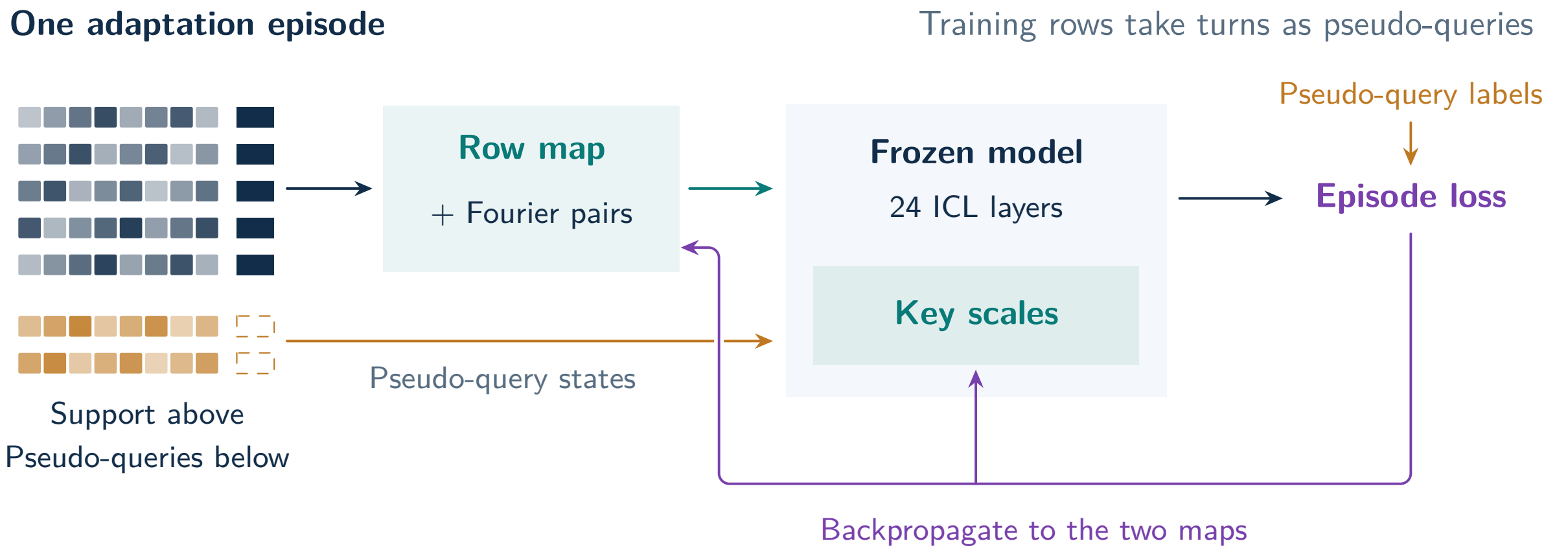
\end{tikzpicture}}}{\textbf{One adaptation episode.} We split training examples into support rows and disjoint pseudo-queries. The model predicts the pseudo-queries from the support rows. Their labels supply the loss used to update the support map and key scales.\label{fig:learning}}

\lead{Learn what to store and how to read it}A rank-four residual map moves each encoded support row before it enters the ICL stack. Each layer also learns a scale for the coordinates of support keys used by the query. The two base maps have 14,336 parameters per view. The query enters the stack with its original representation. A change to one labeled row can now affect every query that reads it.

\lead{Let the error choose additional features}Suppose the support map needs a nonlinear adjustment. Generate sine--cosine pairs on the normalized support states. Let $\Phi_j$ contain a candidate's two columns and $C_j$ its readout back to the row dimension. At $C_j=0$, every candidate leaves the prediction unchanged. A single backward pass gives the support gradient $G$, so we can score the whole bank by
\[
           \|\nabla_{C_j}\mathcal L\|_F^2=\|\Phi_j^\top G\|_F^2.
\]
We use the predicted decrease under a small gradient step to rank the candidates. We keep four of 32 pairs per round and fit their readouts. Their coordinates and directions influence the next proposals.

\lead{Episode size and prediction context}We use a training holdout to choose the number of updates and whether to include the expansion. We then refit the selected maps. An episode uses up to 8,192 support rows. At prediction time the same maps apply to a context of up to 200,000 rows per view, enough for every TabArena split. We optimize pairwise ranking for binary tasks and cross-entropy for multiclass tasks.
\clearpage
\subsection{Paired transfer from eight views to 48}
Suppose a 48-view predictor estimates an applicant's risk at 70\%. Eight adapted views estimate 60\%. Should the correction lower the risk?

Before adaptation, the same eight views estimated 40\%. Adaptation raised their estimate. Averaging the two final estimates would move the larger ensemble in the opposite direction.

\fig{\resizebox{\linewidth}{!}{\begin{tikzpicture}[atlas]
\path (0,0)rectangle(15.8,5.80);
\node[lt] at (.08,.24){Matched views reveal the direction};
\node[rt,muted] at (15.55,.24){Default probability};
\foreach \p in {0.3,0.4,0.5,0.6,0.7,0.8}{
\draw[line] ({4.08+21*(\p-.3)},.91)--++(0,3.94);
\node[sm,muted] at ({4.08+21*(\p-.3)},5.20){\p};}
\foreach \y/\co/\n/\k/\xstart/\xend/\a/\b in {1.61/sea/Eight views/Before and after/6.18/10.38/0.40/0.60,3.85/blue/Forty-eight views/Paired update/12.48/14.118/0.70/0.778}{
\node[lt,\co] at (.08,\y-.16){\n};
\node[note] at (.08,\y+.38){\k};
\draw[\co,-{Stealth[length=2.7mm]},line width=1.42pt] (\xstart,\y)--(\xend,\y);
\draw[\co,fill=white,line width=1pt] (\xstart,\y) circle(.095);
\fill[\co] (\xend,\y) circle(.08);
\node[hd,\co,fill=white,inner sep=1pt] at (\xstart,\y-.45){\a};
\node[hd,\co,fill=white,inner sep=1pt] at (\xend,\y-.45){\b};}
\draw[violet,dashed,-Stealth,rounded corners=3pt] (8.28,1.77)--(8.28,2.58)--(13.29,2.58)--(13.29,3.67);
\node[sm,violet,fill=white,inner sep=1pt] at (10.99,2.58){Half the shift in log odds};
\node[sm,muted] at (8.29,1.12){$+0.811$ log odds};
\draw[rust,thick,-Stealth] (12.48,4.46)--(11.43,4.46);
\node[sm,rust,anchor=east,fill=white,inner sep=1pt] at (11.29,4.46){Averaging would give 0.65};
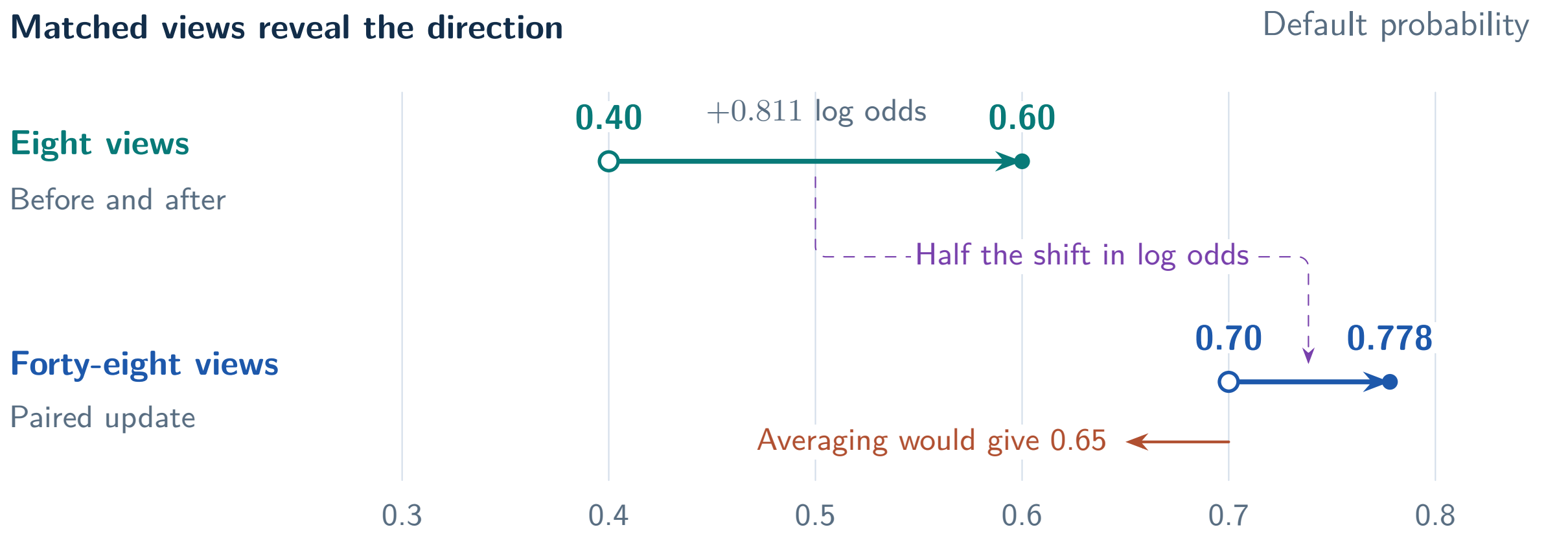
\end{tikzpicture}}}{\textbf{Transfer the change measured on matched views.} Illustrative probabilities are plotted on the probability scale. The computation takes place in log odds. Arrows show the change within each predictor.\label{fig:transfer}}

\lead{Measure the shift}On a new row, match each adapted view to its unadapted counterpart. Hold their support rows, seeds, label encodings and preprocessing fixed. Call the two pooled predictions $p_0$ and $p_1$. In a binary task, the transferred prediction $p_T$ satisfies
\[
 \operatorname{logit}p_T=\operatorname{logit}p_A+
 \clip\!\left(\frac{\operatorname{logit}p_1-\operatorname{logit}p_0}{2},-1,1\right).
\]
The move from 0.40 to 0.60 adds 0.811 to the eight-view log odds. Applying half of that change to 0.70 gives 0.778. When the adapter makes no change, $p_T=p_A$. For multiple classes we center the change in log probabilities and bound the largest shift of any pairwise log odds (Appendix~\ref{sec:paired}).

\lead{Complete the prediction}We fit the two branches separately on training rows and combine their predictions at this step. For binary ranking, the final policy can also use training-derived groups and a correction for pairs with nearly equal scores. The complete fitting and prediction sequence appears in Algorithm~1 in Appendix~\ref{sec:procedure}.

\lead{A test of complementarity}An adapted ensemble can improve the prediction from $p_A$ even when its own final estimate is less accurate. We test this directly by holding the larger predictor fixed and measuring the effect of transferring the matched change on the same splits.
\clearpage

\section{Experiments}\label{sec:results}
\subsection{Where the two spaces improve classification}
\lead{Evaluation protocol}We use the published splits of TabArena and BeyondArena~\cite{tabpaper,beyondpaper,tabarena}. On each split we fit the transformations and select corrections using the training partition alone. Comparisons on the published splits informed our choice of configurations for the main experiments. We score each predictor separately against the same task-specific reference panel (Appendix~\ref{app:panels}).\par
On the 594 TabArena classification splits, the \prediction{prediction path} combines 48 views and reaches 1991.3 Elo ($+36.6$ over the native eight-view classifier). The \representation{representation path} adapts the original eight views and reaches 1976.4 Elo ($+21.7$).

\fig{\resizebox{\linewidth}{!}{\begin{tikzpicture}[atlas]
\path (0,0)rectangle(15.8,4.68);
\node[lt,blue] at (.12,.33){Prediction space};
\node[lt,sea,anchor=east] at (15.65,.33){Representation space};
\node[note] at (.12,.93){27 datasets improved};
\node[note,anchor=east] at (15.65,.93){19 datasets improved};
\foreach \i in {0,...,37}{
\def\col{muted!20}
\ifnum\i<32\def\col{sea}\fi
\ifnum\i<27\def\col{violet}\fi
\ifnum\i<13\def\col{blue}\fi
\fill[\col] (.12+.410*\i,2.01)rectangle++(.352,.70);}
\draw[blue,thick] (.12,1.72)--(.12,1.54)--(11.13,1.54)--(11.13,1.72);
\draw[sea,thick] (5.45,1.72)--(5.45,1.31)--(13.18,1.31)--(13.18,1.72);
\foreach \x/\n/\co/\name in {2.75/13/blue/Prediction only,8.29/14/violet/Both,12.18/5/sea/Representation only,14.46/6/muted/Neither}{
\node[num,\co] at (\x,3.33){\n};
\node[sm,\co] at (\x,4.07){\name};}
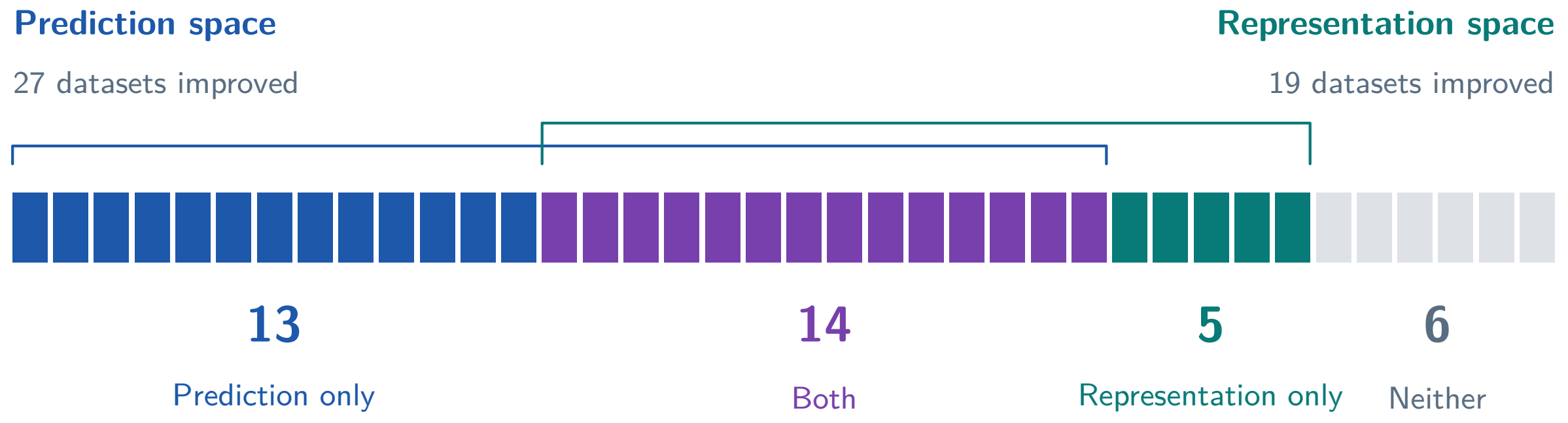
\end{tikzpicture}}}{\textbf{Where each space helps on its own.} Each mark represents one of 38 datasets. We compare each path with the native model using the mean primary metric across splits. Purple marks datasets on which both paths independently improve the score.\label{fig:overlap}}

\lead{Different strengths}Of the 38 datasets, 13 improve only with the prediction path, five only with the representation path and 14 with both. On Marketing Campaign, adapting the support memory raises AUC. On diabetes, combining views gives the higher AUC. On website phishing, both paths reduce log loss and the combination improves further.

\tbl{Separate evaluations on the same splits. The Paired column shows the 48-view predictor after transfer from the eight adapted views. Bold marks the best of the four configurations.}{
\begin{tabular*}{\linewidth}{@{\extracolsep{\fill}}llrrrr@{}}\toprule
Dataset & Metric & Native & \prediction{Prediction} & \representation{Representation} & Paired\\\midrule
Marketing Campaign & AUC $\uparrow$ & 0.926772 & 0.926549 & \textbf{0.930227} & 0.928987\\
Diabetes & AUC $\uparrow$ & 0.844857 & \textbf{0.845080} & 0.844099 & 0.844806\\
Website phishing & Log loss $\downarrow$ & 0.211880 & 0.208368 & 0.207598 & \textbf{0.206018}\\
\bottomrule\end{tabular*}}

\lead{Matched transfer}We held the 48-view predictor fixed and transferred the change measured on the eight matched views. Elo rose from 1991.3 to 2013.0 ($+21.7$). Across 594 splits, 303 improved, 107 tied and 184 declined. Transfer extended the gains on 19 of the 27 datasets that improved with the prediction path. It also helped seven of the other eleven, bringing four of the seven above the native baseline. Appendix~\ref{app:paths} reports all 38 comparisons.
\clearpage
\subsection{Classification and regression across benchmarks}
We ask how much Thinking improves predictions when the checkpoint and the evaluation splits stay fixed. Table~\ref{tab:leaders} reports the main experiments, which used separate implementations for each benchmark and task type (Appendices~\ref{app:fit}, \ref{sec:structure} and~\ref{app:reg}). We also test a shared policy on the same splits (Appendix~\ref{app:unified-thinking}).

\tbl{\textbf{Classification and regression on the same benchmarks.} Top four entries by Elo in each local comparison. Each column uses the benchmark's task-specific reference pool.\label{tab:leaders}}{
\setlength{\tabcolsep}{3pt}
\begin{tabular*}{\linewidth}{@{\extracolsep{\fill}}rlrlr@{}}\toprule
Rank &\multicolumn{2}{l}{\textbf{Classification}}&\multicolumn{2}{l}{\textbf{Regression}}\\
\cmidrule(lr){2-3}\cmidrule(l){4-5}
\multicolumn{5}{@{}l}{\textbf{TabArena}\quad 38 classification and 13 regression datasets}\\[2pt]
1&TabPFN-4-Thinking (xhigh)&2054.4&CAUSILO-1.5&2612.4\\
2&\hi{\sys{}}&\hi{2011.7}&TabPFN-4-Thinking (xhigh)&2543.6\\
3&CAUSILO-1.5&1996.7&\hi{\sys{}}&\hi{2481.3}\\
4&TA-LIMIX-2&1979.4&TA-LIMIX-2&2481.2\\\midrule
\multicolumn{5}{@{}l}{\textbf{BeyondArena}\quad 98 classification and 44 regression datasets}\\[2pt]
1&TabPFN-4-Thinking (max)&1555.5&TabPFN-4-Thinking (max)&1667.6\\
2&TabPFN-4-Plus&1498.5&TabPFN-4-Plus&1602.3\\
3&TabPFN-3.5-Thinking (max)&1496.7&\hi{\sys{}}&\hi{1562.7}\\
4&\hi{\sys{}}&\hi{1471.6}&TabPFN-3.5-Thinking (max)&1560.5\\
\bottomrule\end{tabular*}}

\lead{Classification}Thinking improves the mean score on 29 of 38 TabArena datasets and 70 of 98 BeyondArena datasets, gaining 57.0 and 51.3 Elo, respectively. The main experiments use the 48-view classifier on TabArena. On BeyondArena the split structure, label granularity and context capacity also determine which corrections we consider (Appendix~\ref{sec:structure}).

\lead{Regression}The regressor sees several representations of the same table, including transformations of the target. We invert each transformation before comparing the widths of predictive intervals. We favor narrower intervals more strongly when the consensus interval covers many distinct training responses. In a matched ablation on TabArena, this row-specific adjustment adds 9.6 Elo with the same 72 views (Appendix~\ref{app:reg}).

\lead{Transfer across populations}The policy reduces mean RMSE on all 13 TabArena regression datasets and 35 of 44 BeyondArena regression datasets, gaining 123.4 and 122.2 Elo, respectively. On four forecasting splits with a million training rows each, we keep the full history and use earlier forecasts to learn which column views to trust.

\lead{One policy across benchmarks}In a separate experiment, we fix one set of candidate corrections for classification and one for regression. Both benchmarks use the same selection procedure for a given task type. The policy fits the corrections on each training table. Compared with the native predictor, classification gains 41.5 Elo on TabArena and 17.6 on BeyondArena. Regression gains 119.7 and 73.1 Elo, respectively. Appendix~\ref{app:unified-thinking} gives the procedure and ranks.
\clearpage
\section{Discussion}
\question{Where additional computation helped}
The two paths spend computation differently. In prediction space we can score a new feature on saved logits. In representation space a new episode changes which rows supply the learning signal and requires another pass through the network.

\lead{Scoring views and pseudo-query coverage}Increasing the ensemble used to select Fourier features from 16 to 48 views changed 84.3\% of the selected frequencies. Both predictors scored 1991.3 Elo. Giving the support adapter more distinct pseudo-queries raised the paired system from 2013.0 to 2015.3 Elo. On the nine larger binary tables, the mean fraction of training rows used as pseudo-queries during the extension grew from 4.14\% to 19.46\%.

\lead{Evidence beyond one context}A tree can incorporate rows that lie outside the context of any one view. On the thirteen BeyondArena classification splits above capacity, the median full-table LightGBM fit and prediction took 42.2 seconds on two CPU cores. Held-out training blocks determine how much weight to give the tree predictions.

\fig{\resizebox{\linewidth}{!}{\begin{tikzpicture}[atlas]
\path (0,0)rectangle(15.8,3.91);
\foreach \i in {0,...,8}{\foreach \j in {0,...,7}{
\pgfmathtruncatemacro{\k}{26+mod(19*\i+17*\j,51)}
\ifnum\i<3\def\co{sea}\else\def\co{muted}\fi
\fill[\co!\k] (.12+.38*\j,.11+.33*\i)rectangle++(.338,.284);}}
\node[sm] at (1.62,3.54){Training rows};
\draw[conn=sea] (3.25,.58)--(4.51,.58);
\draw[line width=.7pt,navy] (3.33,.12)--(3.49,.12)--(3.49,3.04)--(3.33,3.04);
\draw[conn=navy] (3.49,2.66)--(4.51,2.66);
\node[hd,sea] at (6.64,.58){Native context};
\node[sm] at (6.64,1.17){Up to 200,000 rows};
\node[hd] at (6.64,2.66){Full-table fit};
\node[sm] at (6.64,3.25){LightGBM and CatBoost};
\draw[conn=sea,rounded corners=2pt] (8.62,.58)--(9.56,.58)--(9.56,1.62)--(10.62,1.62);
\draw[wire=navy,rounded corners=2pt] (8.62,2.66)--(9.56,2.66)--(9.56,1.62);
\node[hd,blue] at (13.10,1.62){Prediction space};
\node[sm] at (13.10,2.47){Learn the combination\\on held-out blocks};
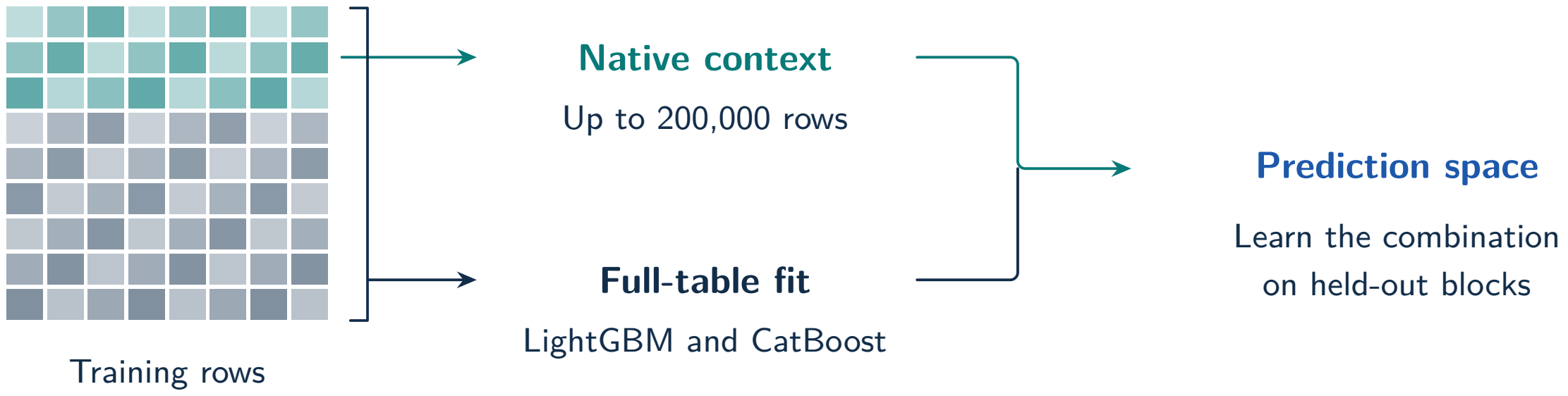
\end{tikzpicture}}}{\textbf{A larger population can enter through prediction space.} The contextual model retains its native support. Fast tree learners summarize the full training population, including the rows outside any one context.\label{fig:capacity}}

\lead{Rank and seed sensitivity}In the main comparison, the entries ahead of \sys{} are hosted TabPFN systems~\cite{prioraccess,priorthinking} and, on TabArena regression, CAUSILO-1.5~\cite{causilo}. On that regression task, just 0.1 Elo separates third and fourth place. Appendix~\ref{app:panels} examines how the ranking varies with the seed.

\lead{Conclusion}The same training error can suggest two different changes. If one view already assigns the right class a high probability, we can give it more weight. If all views agree on the wrong answer, we can change how the model reads the labeled examples. Paired transfer measures the effect of that second change on matched views. It improved the 48-view predictor on 26 of 38 TabArena classification datasets.
\clearpage

\phantomsection\addcontentsline{toc}{section}{References}
\begingroup
\small\renewcommand{\refname}{References}

\endgroup
\medskip
{\color{blue}\hrule}\medskip
\textbf{Guide to the technical appendices}\par
\smallskip
{\small\renewcommand{\arraystretch}{1.28}
\begin{tabular*}{\linewidth}{@{\extracolsep{\fill}}llr@{}}
\ref{app:backbone} & \hyperref[app:backbone]{Backbone and attention updates} & \pageref{app:backbone}\\
\ref{app:theory} & \hyperref[app:theory]{Recursive features and incremental gain} & \pageref{app:theory}\\
\ref{app:fit} & \hyperref[app:fit]{Fitting and prediction, including Algorithm 1 on page~\pageref{sec:procedure}} & \pageref{app:fit}\\
\ref{sec:structure} & \hyperref[sec:structure]{Task structure, long tables and full-table predictors} & \pageref{sec:structure}\\
\ref{sec:math}--\ref{sec:pairs} & \hyperref[sec:math]{Derivations for the model and the two spaces} & \pageref{sec:math}\\
\ref{app:ablate} & \hyperref[app:ablate]{Classification ablations and regression results} & \pageref{app:ablate}\\
\ref{app:paths}--\ref{app:breg} & \hyperref[app:paths]{Per-dataset results for both benchmarks} & \pageref{app:paths}\\
\ref{app:unified-thinking} & \hyperref[app:unified-thinking]{A shared Thinking policy across benchmarks} & \pageref{app:unified-thinking}
\end{tabular*}}
\clearpage

\appendix
\section{Backbone and attention updates}\label{app:backbone}
\subsection{Separating the direction and size of an update}
Let $S=\{(x_i,y_i)\}_{i=1}^n$ be a support set and $x_*$ a query. Our goal is to estimate $p(y_*\mid x_*,S)$. The support rows have two roles. Each row is an example for its neighbors and a prediction problem with a known answer. The original RefineICL argument makes these roles explicit through a soft neighborhood objective related to neighborhood components analysis \cite{nca}.

For this derivation, assume each class occurs at least twice in the support set. Write $Z=[z_1,\ldots,z_n]$ for the support representations and set $\kappa(z,z')=\exp(\tau z^\top z')$ with $\tau>0$. The probability mass that the other examples assign to the correct class is
\begin{equation}
 q_i=\frac{\sum_{j\ne i}\kappa(z_i,z_j)\,\mathbf 1[y_i=y_j]}
 {\sum_{j\ne i}\kappa(z_i,z_j)},\qquad
 J(Z)=-\frac{1}{n}\sum_i\log q_i .
\end{equation}
If a row is surrounded by confident votes for a different class, its current location is a poor description of the task. The negative gradient $F=-\nabla_Z J$ gives a field of desired movements. As each example also votes for its neighbors, changing one representation can benefit several predictions.

A smooth extension transfers this information to an unlabeled query. With $K_{ij}=\kappa(z_i,z_j)+\epsilon\mathbf 1[i=j]$, $k_{*i}=\kappa(z_i,z_*)$ and regularizers $\alpha,\beta>0$, the local quadratic problem in Appendix~\ref{sec:math} gives
\begin{equation}
 u(z_*)=F(\beta K+\alpha I)^{-1}k_* \ \simeq\
 \underbrace{\frac{s_*}{\alpha}}_{\text{strength}}\,
 \underbrace{\sum_i\frac{k_{*i}}{s_*}f_i}_{\text{normalized read}},
 \quad s_*=\sum_i k_{*i}.
 \label{eq:read}
\end{equation}
The approximation is the leading term for small $\beta\|K\|_2/\alpha$. Two queries can assign the same relative weights to their neighbors while differing greatly in total similarity. Softmax attention gives both the same normalized read. The scalar factor in Eq.~\eqref{eq:read} motivates a learned vector gate that controls the size of each attention update.

\subsection{Evidence from the original RefineICL design}
The earlier RefineICL study~\cite{first} intervened on a middle block. It kept the query output from that block and passed the previous support states to the next block. Query cross-entropy rose in all 72 episodes, by 0.0510 on average. The experiment isolates a path through the support states that later queries use. In a separate depth-by-expansion study, adding a feed-forward expansion at depth eight raised peak inference memory by 60.2\% with mixed validation effects.

These observations shaped two choices in \mdl{}. Labeled rows continue to evolve through the stack, and the principal nonlinearity in each contextual block controls the update extracted from memory. The resulting computation also gives the Thinking policy two precise points of intervention, the state carried by a row and the coordinates a query uses to read it.
\clearpage
\subsection{Exchanging partial row summaries}
Kumo's row attention updates the four readout slots, which bypass column attention~\cite{kumoPaper}. In \mdl{}, the slots enter the column blocks after the first within-row update. This gives partial row summaries access to corresponding summaries in the support set before compression.

Figure~\ref{fig:readout-detail} traces one of the four slots shown in Figure~\ref{fig:backbone}A. A slot first gathers features within its row. In the next block, the corresponding slot in each labeled row contributes to a shared summary through the inducing points. A query can read that summary when updating its own slot.

\lead{Cells}We impute a missing entry with the support-column mean and separately project its missingness indicator. A type-aware periodic embedding with 32 frequencies and groups of three input coordinates provides 256-dimensional tokens. The support label is embedded and added to the feature tokens of its row. The same scalar value can consequently acquire distinct representations in different tasks.

\lead{Two axes}The first column block uses 256 inducing points to summarize labeled rows in each feature channel. In blocks two through six, we include the four readouts as additional channels. For example, a slot that combines income and debt can now capture how unusual that combination is among the labeled applicants. The next within-row update can use this comparison to refine the summary.

\par\smallskip\begin{minipage}{\linewidth}\centering\begin{tikzpicture}[atlas]
\foreach \x/\name in {1.85/Within each row,7.83/Across labeled rows,13.63/Fixed-width output}{\node[hd] at (\x,0){\name};}
\foreach \i in {0,...,3}{
\ifnum\i=3\def\c{sea}\else\def\c{azure}\fi
\foreach \j in {0,...,4}{
\pgfmathtruncatemacro{\val}{23+mod(11*\i+18*\j,42)}
\fill[\c!\val] (.08+.49*\j,.71+.697*\i)rectangle++(.44,.53);}
\draw[conn=muted] (2.65,.975+.697*\i)--(3.39,.975+.697*\i);
\fill[violet!45] (3.58,.71+.697*\i)rectangle++(.50,.53);
\foreach \j in {0,...,3}{
\pgfmathtruncatemacro{\v}{23+mod(11*\i+18*\j,42)}
\fill[violet!\v] (6.20+.88*\j,.71+.697*\i) rectangle ++(.70,.53);
\fill[\c!\v] (11.68+1.02*\j,.71+.697*\i) rectangle ++(.97,.53);}}
\foreach \j in {0,...,3}{
\draw[conn=violet] (6.55+.88*\j,.48)--(6.55+.88*\j,3.12);}
\draw[conn=muted] (4.39,2.0)--(5.78,2.0);
\draw[conn=muted] (9.94,2.0)--(11.32,2.0);
\node[sm,muted] at (2.13,3.94){One of four slots};
\node[sm,muted] at (7.83,3.94){Compare corresponding slots};
\node[sm,muted] at (13.67,3.94){$4\times 256=1{,}024$ per row};
\end{tikzpicture}\par\captionsetup{font=footnotesize,skip=4pt}
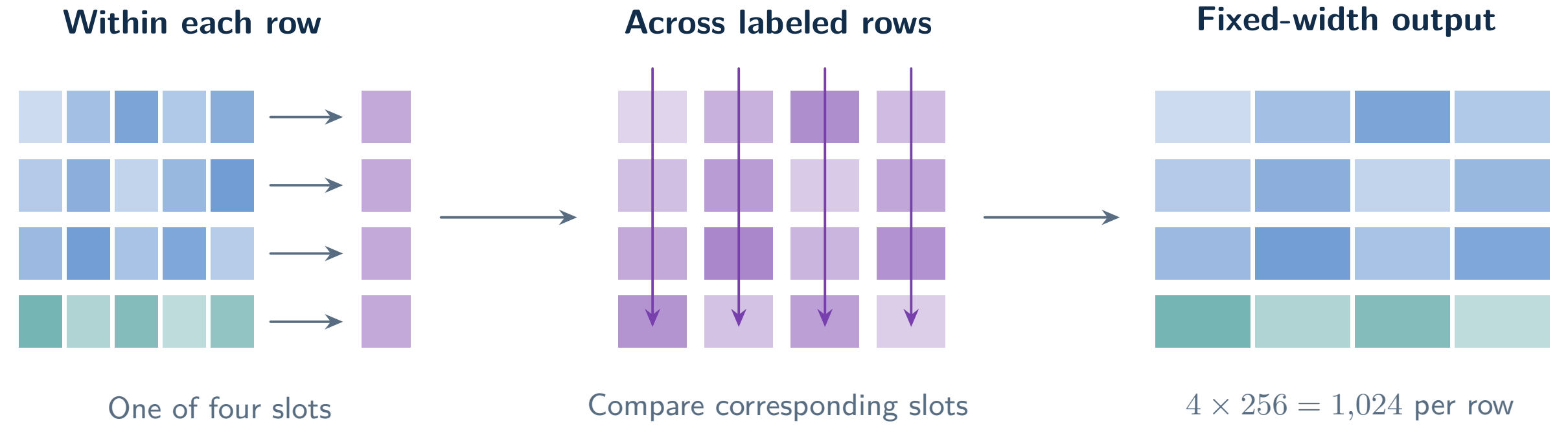
\captionof{figure}{\textbf{Following a readout through the encoder.} A learned slot summarizes the features in its row. In subsequent blocks, the same slot can read from the labeled examples. The teal query row reads those summaries before concatenation.}\label{fig:readout-detail}\end{minipage}\par\smallskip

\lead{Compression}In the sixth within-row operation only the four readouts request outputs. After normalization, concatenating four 256-dimensional states gives a vector $h_i\in\R^{1024}$. This provides a fixed interface to the rest of the network for every input schema. The four slots retain a second role after concatenation. Each slot supplies a natural scale for the support adapter in Appendix~\ref{sec:transport}.
\clearpage
\subsection{A memory that changes with the task}
We add a second label embedding to each encoded support row and append eight learned task registers. The registers start from the same vectors for every task. They read from the support rows and from each other, so their states can carry summaries across depth. If $H^\ell_S$ denotes the support states and $R^\ell$ the registers, the memory for block $\ell$ is $M^\ell=[H^\ell_S\,;R^\ell]$. Each row in this memory remains individually addressable.

Given a receiving state $h$, the block computes
\begin{align}
 a_\ell(h)&=\operatorname{Attention}_\ell(\norm_q h,\norm_k M^\ell),\\
 g_\ell(h)&=\operatorname{SiLU}(W_{g,\ell}\norm_g h+b_{g,\ell}),\\
 h^+&=h+W_{o,\ell}\big[\norm_u(a_\ell(h))\odot g_\ell(h)\big]+b_{o,\ell}.
 \label{eq:block}
\end{align}
The attention output plays the role of the normalized read in Eq.~\eqref{eq:read}. The learned vector gate lets one coordinate amplify the read while another suppresses or reverses it. Each of the 24 blocks has its own parameters. As in the original RefineICL, the gated attention correction is the entire contextual update. This FFN-free design ties every residual change to information read from the task memory. A two-layer classification head with a 2048-unit GELU hidden layer maps the final normalized query state to class logits.

\subsection{How one fit serves many queries}
At every layer, keys and values come from the pre-update support and register states. Support rows and registers use eight attention heads. A query has eight read heads sharing two key--value heads. In the last block, the model projects the current memory and evaluates only the query outputs. This distinction explains why a change to a support \emph{update} can affect later layers through layer 23 and why a change to a query \emph{read} can matter at all 24 layers.

\tbl{What changes during a prediction. The row and context stages share the same direction of information flow.}{
\begin{tabularx}{\linewidth}{@{}lXX@{}}\toprule
State & Fitted from labeled rows & Used by a new query\\\midrule
Column summaries & Feature channels and partial readouts & Compare each channel to the table\\
Row memory & Evolving rows and eight registers & Read layer-specific keys and values\\
Policy & Training predictions and their errors & Apply the learned transformations\\
\bottomrule\end{tabularx}}

For a fixed table, the model can construct the support-side state once and cache it. Each query can then read the same stored state. In the contextual stack, a half-precision cache for an additional row uses $24\times2\times2\times128\times2=24{,}576$ bytes per ensemble member. This calculation covers the attention keys and values. It motivates a policy that can learn from short episodes while retaining long contexts for prediction.
\clearpage

\section{Feature generation and incremental gain}\label{app:theory}
\subsection{Recursive feature generation}
\label{sec:recursive}
We generate features recursively by changing the \emph{input to the next search}. Each round adds the selected sine and cosine coordinates to the current representation. A later projection can mix these coordinates with the original features. In support space we also use the selected directions to shape the next sampling distribution.

For unit row vectors with pairwise similarities $s_{ij}>0$, let $D_{ij}$ be the squared distance between label vectors. A normalized measure of label variation on the similarity graph is
\begin{equation}
 L(f)=\frac{\sum_{ij} f(s_{ij})D_{ij}}{\sum_{ij} f(s_{ij})}.
\end{equation}
A representation has low variation if most of its similarity mass falls on pairs with similar labels. Assume the conditional mean of $D$ decreases with $s$. We show in Appendix~\ref{sec:fourierproof} that the normalized transformation
\begin{equation}
 h(s)=\frac{s+\eta(e^s-1)}{1+\eta(e-1)},\quad\eta>0,
 \label{eq:h}
\end{equation}
can be composed repeatedly with a nonincreasing value of $L$. The subtraction of one removes the constant similarity assigned equally to every pair. The normalization keeps each new representation on the unit sphere.

\lead{A feature map for the transformation}For $w\sim{\cal N}(0,I)$, use the paired map
\begin{equation}
 \psi_w(x)=(\cos(w^\top x)-e^{-1/2},\ \sin(w^\top x)).
\end{equation}
Its expected inner product on unit inputs is $e^{-1}(e^{x^\top x'}-1)$. The sine coordinate and the analytic centering each serve a specific purpose. Together the two coordinates represent a difference of phases \cite{rff}. Centering removes the constant in the power series. Concatenating the original coordinates with a scaled bank of these features implements Eq.~\eqref{eq:h} in the population limit.

\lead{From a kernel to a search procedure}With a finite budget, we can spend frequencies on directions that explain a particular table. Write $z_t$ for the search state, $W_t$ for an array of proposals and $I_t$ for the selected indices. For the support-state search, a round takes the form
\begin{equation}
 z_{t+1}=\norm\!\left([z_t,\ \gamma\psi_{W_t[I_t]}(z_t)]\right).
\end{equation}
\fig{\begin{tikzpicture}[x=1cm,y=1cm,font=\sffamily\footnotesize,text=ink]
\foreach \i/\x/\name in {0/0/Initial coordinates,1/5.62/After one round,2/11.24/After two rounds}{
\begin{scope}[shift={(\x,0)}]
\node[anchor=west,font=\sffamily\bfseries\small] at (0,0) {\name};
\foreach \j in {0,...,3}{\fill[blue!62] (.12+.51*\j,-.35) rectangle ++(.45,-.44);}
\ifnum\i>0 \foreach \j in {4,5}{\fill[pur!70] (.12+.51*\j,-.35) rectangle ++(.45,-.44);}\fi
\ifnum\i>1 \foreach \j in {6,7}{\fill[teal!85] (.12+.51*\j,-.35) rectangle ++(.45,-.44);}\fi
\end{scope}}
\draw[flow] (2.4,-.57)--(5.4,-.57);\draw[flow] (9.05,-.57)--(11.05,-.57);
\node[anchor=west] at (0,-1.22) {Project the row $x$};
\node[anchor=west,text=pur] at (5.62,-1.22) {Keep $\phi_1(x)$};
\node[anchor=west,text=teal] at (11.24,-1.22) {Keep $\phi_2(x,\phi_1(x))$};
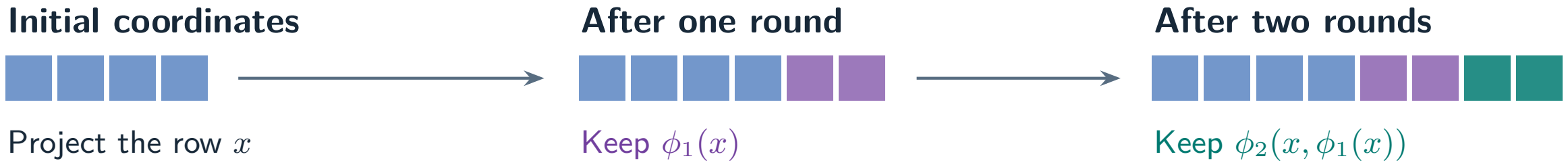
\end{tikzpicture}}{\textbf{What recursion adds.} The second proposal can use both the original row and the retained first pair. The example shows one selected pair per round.}
For instance, a second-round phase can contain $u^\top x+b\sin(w^\top x)$. The first selected direction can change where the next feature oscillates rapidly. A single bank of independent linear phases lacks this direct dependency. The score path also reuses selected pairs, appending their scaled coordinates as described in Appendix~\ref{sec:views}.
\clearpage
\subsection{Hermite expansion and the value of a new direction}
\label{sec:hermite}
To measure a feature's contribution, we separate the part the current predictor can already express from the part that can explain a new error. Hermite polynomials make this distinction particularly clear for interactions between two variables.

Let $a_w=(w^\top x-\mu_w)/\sigma_w$ be a direction standardized on the fitting population. The first probabilists' Hermite polynomials are
\[
 H_0(a)=1,\quad H_1(a)=a,\quad H_2(a)=a^2-1,\quad H_3(a)=a^3-3a.
\]
For $A\sim{\cal N}(0,1)$, $\E[H_m(A)H_n(A)]=n!\,\mathbf 1[m=n]$. If each existing feature has a conditional expectation given $A$ that is a polynomial of degree at most $k$, then $H_{k+1}(A)$ is orthogonal to every existing feature. This conditional statement gives a precise point of contact between a one-dimensional expansion and a multivariate representation.

\lead{Incremental gain}Let $F$ denote the existing design matrix, $P_F$ the orthogonal projector onto its columns and $g$ a proposed feature. Set $r=(I-P_F)y$ and $g_\perp=(I-P_F)g$. Adding $g$ and refitting the least-squares head with loss $\tfrac12\|y-F\theta\|^2$ reduces the optimal loss by
\begin{equation}
 \Delta(g)=\frac{(g_\perp^\top r)^2}{2\|g_\perp\|^2}
 \quad\text{if }g_\perp\ne0,\qquad \Delta(g)=0\quad\text{otherwise}.
 \label{eq:gain}
\end{equation}
The projection absorbs every component shared with the existing head. The remaining expression rewards agreement with residuals relative to the energy of the new direction. Appendix~\ref{sec:hermiteproof} gives the derivation and a two-feature example.

\par\smallskip\begin{minipage}{\linewidth}\centering\begin{tikzpicture}[atlas]
\draw[wire=muted] (.13,2.78)--(4.64,2.78);
\draw[conn=azure] (.38,2.78)--(3.35,2.78) node[midway,below=2pt] {$P_Fg$};
\draw[conn=violet] (.38,2.78)--(3.35,.29) node[midway,above left=2pt] {$g$};
\draw[conn=sea] (3.35,2.78)--(3.35,.29) node[midway,right=3pt] {$g_\perp$};
\draw[muted] (3.07,2.78)--(3.07,2.5)--(3.35,2.5);
\node[sm,muted,anchor=west] at (3.82,3.05) {$\operatorname{span}(F)$};
\draw[line] (5.29,.06)--(5.29,3.28);
\node[hd] at (8.01,.30) {Existing columns};
\node[hd] at (13.13,.30) {New information};
\foreach \i/\u/\v in {0/-1/-1,1/-1/1,2/1/-1,3/1/1}{
\foreach \x/\w in {6.35/1,7.95/\u,9.55/\v,11.72/{\u*\u-1},14.56/{\u*\v}}{
\pgfmathtruncatemacro{\z}{\w}
\ifnum\z<0\def\co{gold!26}\else\ifnum\z=0\def\co{paper}\else\def\co{azure!21}\fi\fi
\fill[\co] (\x-.68,.68+.494*\i) rectangle ++(1.36,.435);
\node[sm] at (\x,.90+.494*\i){$\z$};}}
\foreach \x/\w in {6.35/1,7.95/u,9.55/v,11.72/{u^2-1},14.56/{uv}}{\node[sm] at (\x,3.02){$\w$};}
\end{tikzpicture}\par\captionsetup{font=footnotesize,skip=4pt}
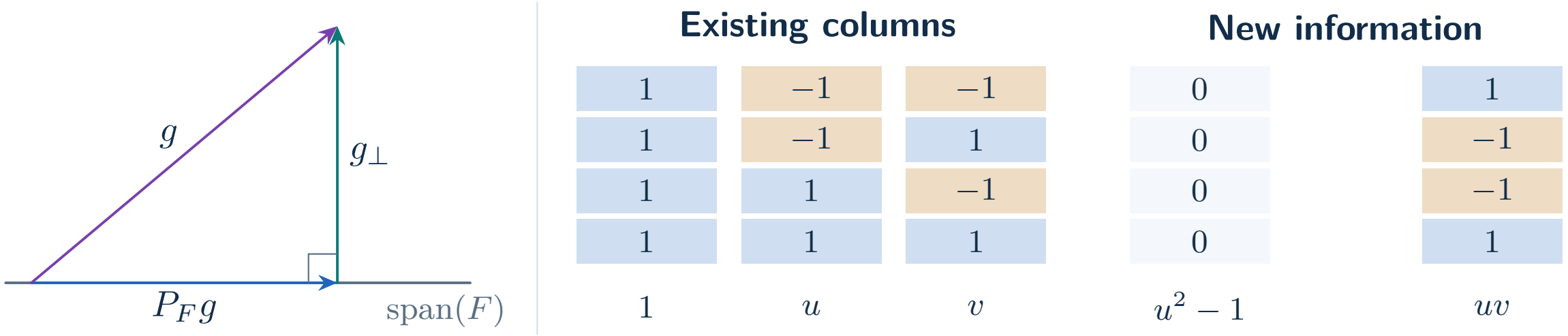
\captionof{figure}{\textbf{What survives projection?} For the four rows shown, $u^2-1$ vanishes. The product $uv$ is orthogonal to all three existing columns and can explain a residual aligned with their interaction.}\label{fig:perpendicular}\end{minipage}\par\smallskip

\lead{The classification analogue}For a block of candidate features with class-logit Jacobian $B_i$, define
\begin{align}
 b &=\sum_i B_i^\top(e_{y_i}-p_i),\\
 A &=\sum_i B_i^\top(\operatorname{diag}p_i-p_ip_i^\top)B_i+\lambda I .
 \label{eq:newton}
\end{align}
The regularized quadratic approximation to the gain is $b^\top v-\tfrac12v^\top A v$. Its maximizer is $v=A^{-1}b$ and its value is $\tfrac12 b^\top A^{-1}b$. This criterion lets us compare corrections of different scales. On the score path, disagreement between views supplies the candidate directions. We can now estimate when a shift toward one of them will help.
\clearpage

\section{Fitting and prediction}\label{app:fit}
\subsection{Learning a policy from predictions on training rows}
We fit two functions on a labeled table. One corrects the logits of the frozen classifier. The other changes the support states and keys that produce those logits. We give the equations for the 48-view configuration evaluated on TabArena.

We fit the score correction using predictions on held-out training rows. Each row is absent from the context that produced its prediction. For the support adapter we sample episodes, assigning disjoint sets of training rows to the roles of support and pseudo-query. Backpropagating the pseudo-query loss through the frozen network tells us how to change the memory.

\lead{View groups and correction functions}Two groups of eight views supply out-of-fold logits. We fit six correction functions by swapping the two halves of each of three folds. At prediction time we apply these functions to scores from six groups of eight views (Figure~\ref{fig:spaces}).

\lead{Cross-fitting within a fold}For each fold, run the frozen classifier using the other two folds as context. Split the held-out fold into halves $A$ and $B$. Search for features on $A$ and evaluate the proposed update on $B$, then reverse the roles. Within the search half we split once more to cross-fit the Hermite weights. Each row used to score a candidate therefore starts with weights fitted on other rows.

\par\smallskip\begin{minipage}{\linewidth}\centering\begin{tikzpicture}[atlas]
\foreach \x/\title in {1.93/Three training folds,7.72/Two fits per fold,13.65/Six fitted paths}{
\node[hd] at (\x,0) {\title};}
\foreach \i in {0,1,2}{
\foreach \j in {0,1,2}{
\ifnum\i=\j\def\co{violet}\else\def\co{azure}\fi
\fill[\co!14,rounded corners=1pt] (.08+1.27*\j,.45+.52*\i) rectangle ++(1.18,.43);
\ifnum\i=\j\node[sm,\co] at (.67+1.27*\j,.665+.52*\i){$A\,|\,B$};
\else\node[sm,\co] at (.67+1.27*\j,.665+.52*\i){Train};\fi}
\draw[conn=muted] (3.96,.665+.52*\i)--(4.90,.665+.52*\i);
\node[sm,text=violet] at (6.28,.665+.52*\i) {Fit $A\to$ check $B$};
\node[sm,text=sea] at (9.16,.665+.52*\i) {Fit $B\to$ check $A$};
\draw[conn=muted] (10.47,.665+.52*\i)--(11.48,.665+.52*\i);
\vectorrow{11.71}{.56+.52*\i}{1.78}{violet}{\i}
\vectorrow{13.76}{.56+.52*\i}{1.78}{sea}{\i+1}}
\node[sm,muted] at (1.93,2.34) {Predict the purple fold};
\node[sm,muted] at (7.72,2.34) {Exchange its two halves};
\node[sm,muted] at (13.65,2.34) {Pool validation gains};
\end{tikzpicture}\par\captionsetup{font=footnotesize,skip=4pt}
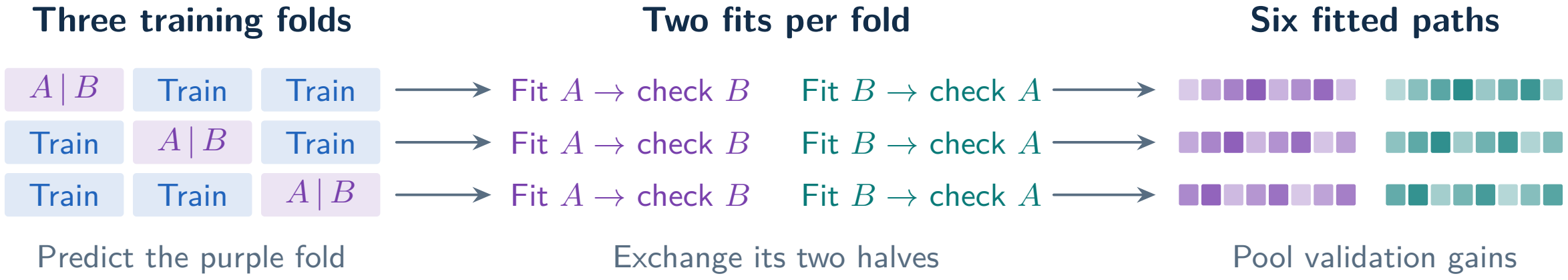
\captionof{figure}{\textbf{Three folds yield six fitted corrections.} Each purple block contains predictions made from the blue rows. Swapping halves lets every training row check a correction fitted on other examples.}\label{fig:fold-swap}\end{minipage}\par\smallskip

\lead{A common output space}Let $p$ be a reference prediction and let $d$ be the score change suggested by one path. We use the update
\begin{equation}
 {\cal U}(p,d)_c=\frac{p_c\exp(d_c)}{\sum_kp_k\exp(d_k)}.
 \label{eq:update}
\end{equation}
Each log odds ratio changes by $d_c-d_{c'}$. A path can therefore communicate a correction even if it uses a different number of ensemble members or a different context size. We now derive the correction $d$ and show how the training rows set its strength.
\clearpage
\subsection{Estimating the reliability of model views}\label{sec:views}
The reliability of a dissenting prediction can depend on the confidence of the member that made it. We model this interaction separately from the overall influence of each preprocessing family.

We use six independently seeded groups of eight members. Each group contains two realizations from each of four preprocessing families. These replicates help distinguish disagreement between families from variation within a family.

\lead{A low-dimensional reliability model}Let $\ell_m$ be a member's class-centered logits, $\bar\ell$ the member average, $p_m=\soft(\ell_m)$ and $p=\soft(\bar\ell)$. Define the following four coordinates for member $m$ on a given row.
\begin{equation}
 u_m=\left((\ell_m-\bar\ell)^\top p,\ \|\ell_m-\bar\ell\|_2,\
 -\sum_c p_{mc}\log p_{mc},\ \|p_m-p\|_2\right).
\end{equation}
These measure alignment, logit spread, entropy and probability distance. A model can be unusually confident while disagreeing with everyone else. The interaction of spread with entropy can identify this situation even when neither quantity is informative by itself.

\par\smallskip\begin{minipage}{\linewidth}\centering\begin{tikzpicture}[atlas]
\foreach \x/\title in {1.77/Four statistics,6.43/Ten quadratic terms,10.99/Member score,14.29/View weights}{\node[hd] at (\x,0){\title};}
\foreach \i/\t in {0/Alignment,1/Spread,2/Entropy,3/Distance}{
\node[sm,anchor=west] at (.22,.58+.43*\i){\t};
\fill[azure!20] (2.15,.43+.43*\i) rectangle ++(1.18,.32);
\node[sm] at (2.74,.59+.43*\i){$u_{\i}$};
\foreach \j in {\i,...,3}{
\ifnum\i=\j\def\co{azure}\else\def\co{violet}\fi
\fill[\co!16] (4.55+.94*\j,.4+.43*\i)rectangle++(.89,.39);
\node[tinylabel,\co] at (4.99+.94*\j,.59+.43*\i){$H_{\i\j}$};}}
\draw[conn=muted] (3.53,1.24)--(4.28,1.24);
\draw[conn=muted] (8.51,1.24)--(9.33,1.24);
\node[sm] at (10.99,1.23) {Add family ID\\Fit $a_m$ on labels\\Clip to $[-1.6,1.6]$};
\draw[conn=muted] (12.58,1.24)--(13.05,1.24);
\foreach \i/\h in {0/.43,1/.6,2/.23,3/1.22,4/.53,5/.76,6/.44,7/.42}{
\fill[sea] (13.26+.29*\i,1.78)rectangle++(.221,-\h);
\fill[azure!50] (13.26+.29*\i,1.81)rectangle++(.221,.18);}
\end{tikzpicture}\par\captionsetup{font=footnotesize,skip=4pt}
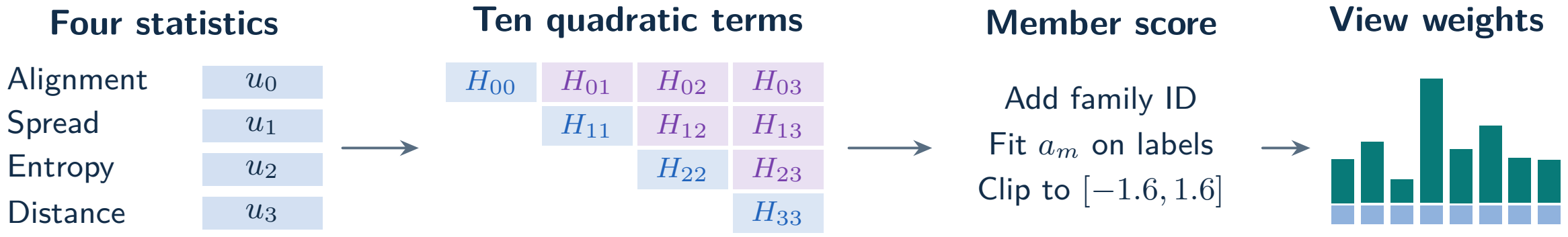
\captionof{figure}{\textbf{From disagreement to member weights.} The diagonal contains four normalized Hermite polynomials of degree two. The six cross terms include spread times entropy. Each bar combines a uniform share with a fitted share for one of eight views.}\label{fig:reliability}\end{minipage}\par\smallskip

After standardization, we combine family indicators, the four coordinates and the ten unique second-order Hermite terms
\begin{equation}
 H_{jk}(u)=\frac{u_j u_k-\mathbf 1[j=k]}{\sqrt{1+\mathbf 1[j=k]}}, \qquad j\le k .
\end{equation}
A quadratic fit using pairwise logistic loss for binary tasks and cross-entropy for multiclass tasks gives a score $a_m$ per member. The weight is $0.25/8+0.75\soft(\clip(a,-1.6,1.6))_m$. This reserves one quarter of the total mass for uniform averaging. We bound the maximum centered logit displacement from the mean at 0.8 by a common rescaling.

\clearpage
\lead{Recursive Fourier correction across families}The Hermite weights capture broad patterns of reliability. A family can still be especially useful in a narrow region, for instance when all views are confident yet differ on the size of the risk. We search for a Fourier pair that identifies where moving toward that family's prediction would reduce the remaining error.

The next search uses 14 coordinates. Two describe consensus entropy and confidence. Each family supplies its alignment, spread and within-family variation. A proposed pair $\phi_i=(\cos\theta_i,\sin\theta_i)$ modulates one family deviation $d_{ig}=\ell_{ig}-\bar\ell_i$ through
\begin{equation}
 \delta_i=d_{ig}(\phi_i^\top v),\qquad B_i=d_{ig}\phi_i^\top .
\end{equation}
\par\smallskip\begin{minipage}{\linewidth}\centering\begin{tikzpicture}[atlas]
\foreach \x/\title in {1.95/14 starting features,7.88/128 candidate updates,13.65/One selected pair}{\node[hd] at (\x,0){\title};}
\foreach \i/\name in {0/Consensus,1/Family 1,2/Family 2,3/Family 3,4/Family 4}{
\node[sm,anchor=west] at (.09,.62+.5*\i) {\name};
\foreach \j in {0,1,2}{
\ifnum\numexpr\i*3+\j\relax=2\else
\fill[azure!60] (2.06+.53*\j,.445+.5*\i)rectangle++(.466,.346);\fi}}
\draw[conn=muted] (3.8,1.59)--(4.96,1.59);
\node[sm,muted] at (7.88,.63){32 directions per family};
\foreach \i in {0,...,3}{\foreach \j in {0,...,31}{
\pgfmathtruncatemacro{\a}{10+mod(23*\j+11*\i+4*\i*\j,55)}
\fill[violet!\a] (5.22+.167*\j,1.06+.406*\i) rectangle ++(.145,.363);}}
\draw[navy,thick] (8.53,1.83)rectangle++(.21,.45);
\fill[violet] (8.56,1.87)rectangle++(.145,.36);
\draw[conn=violet] (10.77,1.62)--(11.65,1.62);
\foreach \q/\hue in {0/azure,90/violet}{
\draw[wire=\hue] plot[domain=0:3.45,samples=65] ({11.96+\x},{1.38-.7*sin(163*\x+\q)});}
\node[sm] at (13.67,2.57){$\phi=(\cos\theta,\sin\theta)$};
\draw[line] (.08,3.05)--(15.70,3.05);
\foreach \i/\n in {0/14,1/16,2/18,3/20}{
\pgfmathtruncatemacro{\t}{\i+1}
\node[hd,anchor=west] at (.13+4.05*\i,3.62){Round \t};
\foreach \j in {1,...,\n}{
\ifnum\j>14\def\c{violet}\else\def\c{azure}\fi
\fill[\c!73] (-.03+4.05*\i+.164*\j,4.05) rectangle ++(.135,.44);}
\node[sm,anchor=west,muted] at (.13+4.05*\i,4.9){\n\ inputs};}
\foreach \x in {3.1,7.15,11.2}{\draw[conn=muted] (\x,3.64)--++(.65,0);}
\end{tikzpicture}\par\captionsetup{font=footnotesize,skip=4pt}
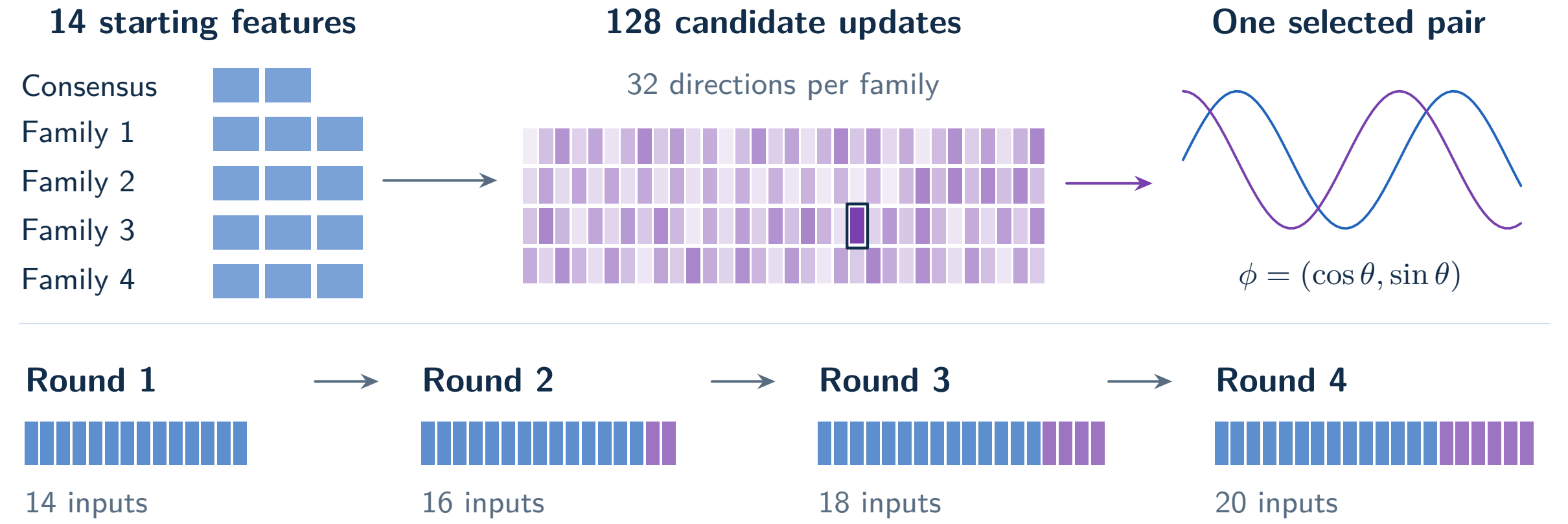
\captionof{figure}{\textbf{A search over directions and families.} Each cell represents a candidate gain. The selected pair joins the next input, so a later proposal can depend on the earlier correction. The colored grids illustrate the computation.}\label{fig:family-search}\end{minipage}\par\smallskip

This reduces Eq.~\eqref{eq:newton} to a two-dimensional solve. In each of four rounds we test 32 directions against four families, select the largest predicted gain and take a half step. Appending the chosen pair changes the input dimension from 14 to 16, 18 and 20 in successive rounds. The validation halves set a common shrinkage factor for the six paths. The family search uses the cross-entropy approximation for both binary and multiclass tasks. A further grouped correction on larger binary tables retains the training-derived category maps and numerical cut points learned in each path.

\lead{A worked update}Consider a binary row on which one family raises the positive margin by 0.6 relative to the mean. Suppose the selected phase gives $\phi=(0.8,0.6)$ and the fitted coefficients are $v=(0.4,-0.2)$. The family deviation receives a multiplier of $0.20$. After the half step, the positive margin rises by $0.06$. On a row with the opposite phase the same family would move the margin in the opposite direction.

\lead{Two quantities change at each round}We append $0.7\phi$ to the search coordinates and update the probabilities used to score the next candidates. At prediction time the fitted directions and coefficients stay fixed. Each new row supplies its own phases and family deviations.

This correction has a useful limiting case. If every family agrees on a row, then $d_{ig}=0$ for every $g$. Even a well-chosen Fourier pair leaves the scores unchanged. To correct a shared error we need a new source of evidence.
\clearpage
\subsection{Obtaining a second opinion from the same classifier}\label{sec:auxiliary}
One way to elicit fresh evidence is to change the question we ask the same classifier. We can expose a feature interaction directly or ask the model to predict a finer label. Held-out rows tell us how much each answer adds.

\lead{Second-order input evidence}For two standardized coordinates $u,v$, the identity
\[
 H_2(u+v)-H_2(u-v)=4uv
\]
links a Hermite expansion to an explicit interaction. We form squares and products, remove their projections on the constant and source columns, and check their association with the target across two training halves. We append selected columns to the original inputs and keep all support rows. Let $H$ denote the resulting mean logits and $M$ the mean from two native groups. Held-out predictions set the coefficient $\alpha$ on the difference $H-M$.

\par\smallskip\begin{minipage}{\linewidth}\centering\begin{tikzpicture}[atlas]
\foreach \x/\t in {1.81/Input interaction,7.36/Binary partition,13.34/Multiclass readout}{\node[hd] at (\x,0){\t};}
\draw[line] (4.17,-.14)--(4.17,2.36);\draw[line] (10.56,-.14)--(10.56,2.36);
\foreach \i/\n in {0/u,1/v,2/uv}{
\node[sm] at (.63+1.20*\i,.55){$\n$};
\foreach \j in {0,1,2,3}{
\pgfmathtruncatemacro{\idx}{mod(int(\j/2)*(\i==0)+mod(\j,2)*(\i==1)+(\i==2)*(1+mod(\j,2)+int(\j/2)),2)}
\ifnum\idx=0\def\c{gold}\else\def\c{azure}\fi
\fill[\c!26] (.10+1.20*\i,.92+.338*\j) rectangle ++(1.07,.292);
\node[tinylabel] at (.635+1.20*\i,1.066+.338*\j){\ifnum\idx=0$-$\else$+$\fi};}}
\foreach \i/\q in {0/.10,1/.30,2/.15,3/.45}{
\ifnum\i<2\def\co{muted}\else\def\co{violet}\fi
\node[sm,\co] at (5.16+1.47*\i,.55){$q_\i$};
\fill[\co!13] (4.52+1.47*\i,.88) rectangle ++(1.28,.53);
\node[sm,\co] at (5.16+1.47*\i,1.145){\q};}
\node[sm,violet] at (7.36,1.98){$g=1\ \Rightarrow\ .45/(.15+.45)=.75$};
\foreach \i/\l in {0/A,1/B,2/C}{
\node[sm] at (11.14, .60+.52*\i) {\l};
\foreach \j in {0,1,2}{\ifnum\i=\j\def\co{sea!76}\else\def\co{sea!14}\fi
\fill[\co] (11.55+.49*\j,.41+.52*\i) rectangle ++(.427,.39);}}
\draw[conn=sea] (13.22,1.13)--(13.69,1.13);
\node[sm] at (14.70,1.13){Compare\\with joint\\scores};
\end{tikzpicture}\par\captionsetup{font=footnotesize,skip=4pt}
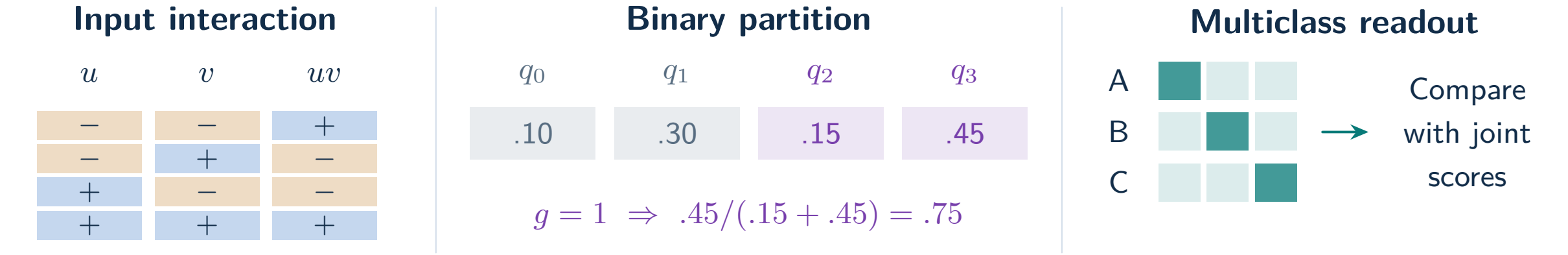
\captionof{figure}{\textbf{Three auxiliary views.} Left, signs of the original columns and their product. Center, a query in partition 1 selects the last two probabilities. Right, one binary task isolates each class.}\label{fig:second-opinion}\end{minipage}\par\smallskip

\lead{Changing the question for a binary task}We can also expose an interaction through the target. Choose a binary partition $g(x)$ associated with the target on training rows. Encode each support label as $2g(x)+y$ and predict the four-class distribution $q$. The query's features identify its partition. Up to a small smoothing term, its positive probability is
\[
 q(y=1\mid g,x)=\frac{q_{2g+1}}{q_{2g}+q_{2g+1}}.
\]
A one-dimensional fit on held-out margins determines how much of the difference in log odds to use. This view can identify a decision boundary that changes across regions of the input while the model still processes the entire table.

\lead{Changing the question for a multiclass task}We also ask how strongly each class separates from all remaining classes. A cross-fitted linear readout uses the differences between these one-versus-rest scores and the joint predictor. An auxiliary kernel on support-fitted feature indicators captures pairwise interactions through $k+0.85k^2$, where $k$ is the dot product of the encoded rows. These alternative scores can carry information even when the original members agree.

\lead{Combining the evidence}Let $h_g$ be the Hermite-weighted score for seed group $g$ and $m_g$ its uniform mean. The input correction already subtracts $\alpha M$. To expand from two groups to six, we add the difference between the six-group and two-group averages of $h_g-\alpha m_g$. This counts the input contrast once. Together, the auxiliary predictions, member weights and Fourier correction give the score prediction $p_A$ used in Section~\ref{sec:paired}.
\clearpage

\subsection{Support transformations and key scaling}
\label{sec:transport}
The context path has two trainable components. A row map changes the encoded support states, and a key map adjusts how each query reads them. The foundation model stays frozen.

\fig{\begin{tikzpicture}[x=1cm,y=1cm,font=\sffamily\small,text=ink]
\node[box=blue,minimum width=2.8cm] (h) at (1.5,0) {Encoded rows\\$4\times256$};
\node[box=pur,minimum width=3.15cm] (t) at (5.1,0) {\textbf{Support map}\\Rank 4 + features};
\node[box=blue,minimum width=3.4cm] (m) at (9.35,0) {Support memory\\Rows + registers};
\node[box=pur,minimum width=3.5cm] (k) at (13.73,0) {\textbf{Key scaling}\\Support keys only};
\node[box=teal,minimum width=3.15cm] (q) at (5.1,-2.06) {Query row\\Native encoding};
\node[box=blue,minimum width=3.4cm] (a) at (9.35,-2.06) {Attention read\\Gated update};
\node[box=teal,minimum width=3.5cm] (y) at (13.73,-2.06) {Query logits\\Pseudo-query loss};
\foreach \i/\j in {h/t,t/m,m/k,q/a,a/y}{\draw[flow] (\i)--(\j);}
\draw[flow] (h.south)|-(q.west);
\draw[flow] (m.south)--node[fill=white,font=\sffamily\footnotesize]{Values}(a.north);
\draw[flow,pur] (k.south)--++(0,-.49)-|([xshift=10mm]a.north);
\draw[flow,blue] (m.north)--++(0,.41)--++(-1.11,0)--([xshift=-11.1mm]m.north);
\node[anchor=west,text=blue,font=\sffamily\footnotesize] at (9.5,.92) {Update memory};
\node[anchor=west,text=pur,font=\sffamily\footnotesize] at (10.65,-.83) {Keys};
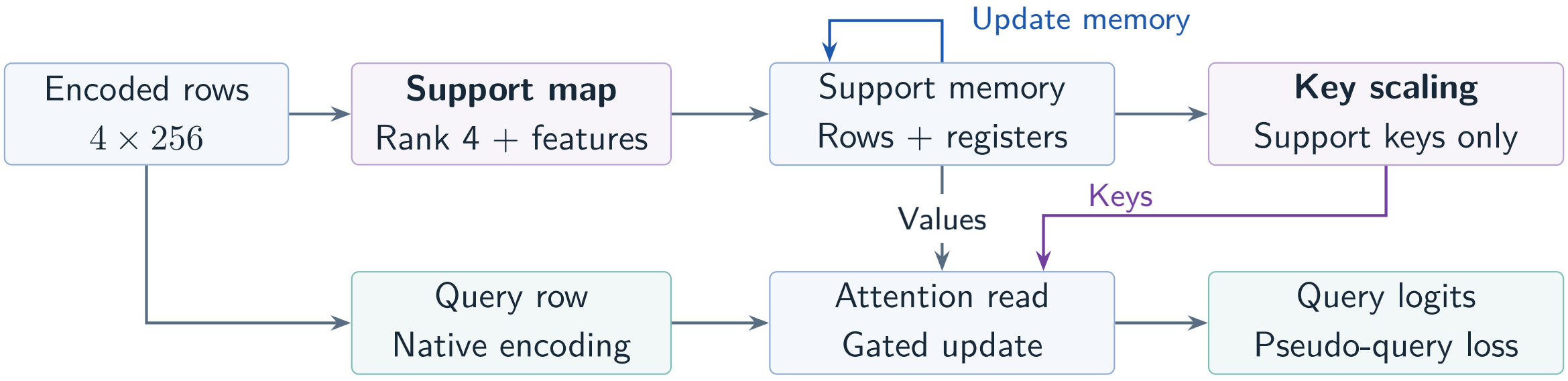
\end{tikzpicture}}{\textbf{Where the policy enters the model.} The row map acts after the six encoder blocks. The key map acts when a query reads a layer. Parameters of the pretrained network are shared across both evaluations.}

\lead{A low-rank movement of labeled rows}Let $h$ be an encoded support row and $s$ the vector of root mean square magnitudes, computed separately in its four readout groups and broadcast within each group. The adapter uses
\begin{equation}
 \widetilde h=h+0.1\,s\odot\tanh\!\left(\frac{(h\oslash s)UV}{\sqrt{r}}\right),
 \quad U\in\R^{1024\times r},\ V\in\R^{r\times1024},\ r=4.
 \label{eq:move}
\end{equation}
A zero-initialized $V$ gives the original representation. This map is shared across support rows within a member. It learns how to move examples with similar features in a similar way. The original query vector enters the contextual stack unchanged.

\lead{A learned reading metric}Each layer has two query-facing key heads of width 128. A member fits one vector $a_\ell$ with 256 entries for each layer. During query attention we modify support keys by
\begin{equation}
 \widetilde k_{\ell i}=k_{\ell i}\odot\exp(0.25\tanh a_\ell).
\end{equation}
The register keys and value vectors keep their original roles. The operation changes the relative contributions of coordinates in a dot product. In a head with two informative directions, a task can raise the weight of one and suppress the other while retaining both directions in memory.

\par\smallskip\begin{minipage}{\linewidth}\centering\begin{tikzpicture}[atlas]
\foreach \x/\title in {1.32/Support row,5.61/Rank 4,9.97/Row update,13.85/Effect}{\node[hd] at (\x,0){\title};}
\foreach \j in {0,1,2,3}{
\pgfmathtruncatemacro{\a}{29+15*\j}
\fill[azure!\a] (.10+.62*\j,.49)rectangle++(.56,.41);
\fill[violet!\a] (4.93+.36*\j,.49)rectangle++(.307,.41);
\fill[sea!\a] (8.71+.65*\j,.49)rectangle++(.59,.41);}
\foreach \x/\lab in {3.70/U,7.49/V}{
\draw[conn=muted] (\x-.72,.72)--++(1.44,0);
\node[sm] at (\x,.36){$\lab$};}
\node[sm,anchor=west] at (12.13,.70){Change the memory};
\draw[line] (.11,1.2)--(15.68,1.2);
\node[sm] at (1.33,1.76){Key $(1,1)$};
\draw[conn=muted] (2.98,1.76)--(4.42,1.76);
\node[sm,violet] at (5.61,1.76){$\odot\,(1.2,0.8)$};
\draw[conn=muted] (6.96,1.76)--(8.40,1.76);
\node[sm,sea] at (9.96,1.76){$(1.2,0.8)$};
\node[sm,anchor=west] at (12.13,1.76){Change the read};
\end{tikzpicture}\par\captionsetup{font=footnotesize,skip=4pt}
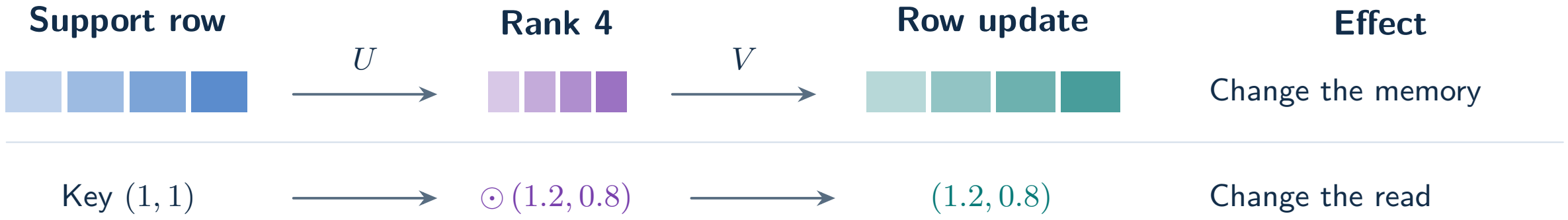
\captionof{figure}{\textbf{Two interventions on the same support row.} The low-rank map produces a residual for the stored state. The example below scales two key coordinates when a query reads them, leaving the value vector intact.}\label{fig:two-maps}\end{minipage}\par\smallskip

Together the maps fit $2(1024)(4)+24(256)=14{,}336$ scalars per member. Their value depends on how well the revised memory serves a different row.
\clearpage
\subsection{Optimizing context through short prediction episodes}\label{sec:episodes}
In each adaptation episode, we hide the labels of a subset of training rows and use them as pseudo-queries. We compute the loss from their labels after the model has predicted them from the support rows.

We reserve a validation set and draw episodes from the remaining training rows. Support rows and pseudo-queries are disjoint. We pool the eight members' logits and backpropagate the loss through the frozen stack to update the row and key maps.

\par\smallskip\begin{minipage}{\linewidth}\centering\begin{tikzpicture}[atlas]
\foreach \x/\title in {1.9/Inner training rows,7.69/Eight frozen views,13.50/Training holdout}{\node[hd] at (\x,0){\title};}
\foreach \i in {0,...,5}{\foreach \j in {0,...,7}{
\ifnum\i<4\def\co{azure}\else\def\co{violet}\fi
\pgfmathtruncatemacro{\mix}{21+mod(11*\i+17*\j,47)}
\fill[\co!\mix] (.08+.233*\j,.55+.313*\i)rectangle++(.207,.272);}}
\node[sm,azure,anchor=west] at (2.15,1.16){Support};
\node[sm,violet,anchor=west] at (1.96,2.11){Pseudo-queries};
\draw[conn=azure] (3.69,1.16)--(4.58,1.16);
\node[tag=azure,minimum width=2.45cm] (map) at (5.88,1.16){Row and key\\maps};
\foreach \i in {0,...,7}{\fill[azure!70] (7.89+.28*\i,.78) rectangle ++(.222,.76);}
\draw[conn=azure] (map.east)--(7.72,1.16);
\draw[conn=violet,rounded corners=2pt] (4.58,2.11)--(7.5,2.11)--(7.5,1.49)--(7.74,1.49);
\node[sm,violet] (loss) at (8.96,2.62){Pooled loss};
\draw[conn=muted] (8.96,1.67)--(8.96,2.29);
\draw[conn=violet,rounded corners=2pt] (8.96,2.91)--(8.96,3.22)--(4.34,3.22)--(4.34,1.46)--(4.59,1.46);
\node[sm,violet] at (6.20,2.89){Update maps};
\draw[line] (10.97,.32)--(10.97,3.38);
\foreach \i/\n in {0/0,1/4,2/16,3/64}{
\fill[sea!12] (11.50+1.02*\i,.63) rectangle ++(.90,.63);
\node[sm,sea] at (11.95+1.02*\i,.945){\n};}
\node[sm] at (13.48,1.72) {Choose update count};
\draw[conn=sea] (13.48,2.03)--(13.48,2.55);
\node[hd,sea] at (13.48,2.97){Refit on all training rows};
\end{tikzpicture}\par\captionsetup{font=footnotesize,skip=4pt}
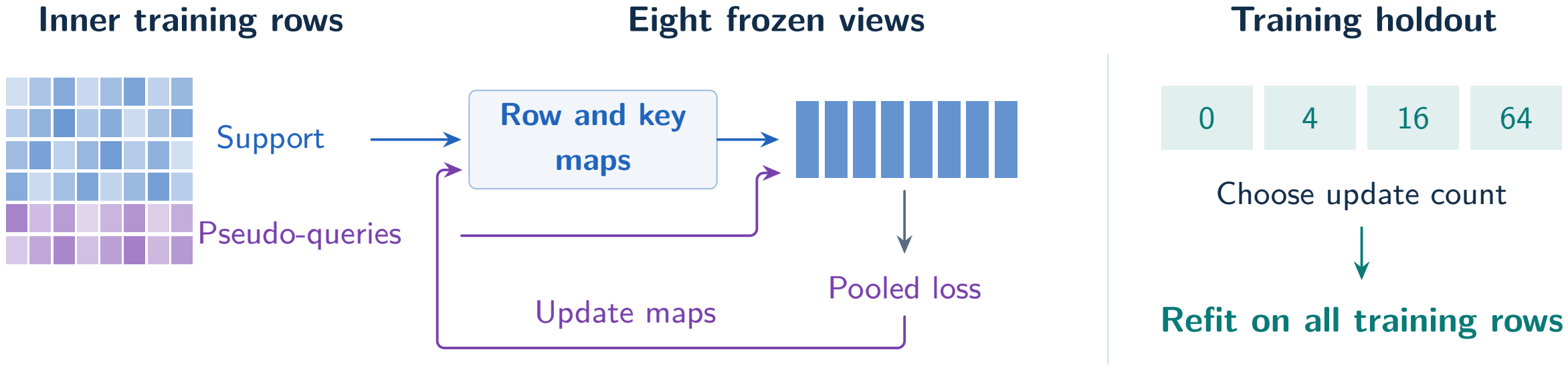
\captionof{figure}{\textbf{One adaptation episode.} The blue rows supply context. The purple pseudo-queries supply the supervised loss. Gradients flow back to the row and key maps. A separate holdout selects the number of updates for a fresh fit.}\label{fig:episode}\end{minipage}\par\smallskip

For multiclass tasks, the objective is cross-entropy. For binary tasks let $m_i$ denote the positive-class score minus the negative-class score and let $d_{ij}=m_i-m_j$ for a positive row $i$ and negative row $j$. We optimize the average
\begin{equation}
 \mathcal L_{\rm pair}=\E_{i+,j-}
 \left[0.9\,\sigma(-d_{ij}/0.1)+0.1\log(1+e^{-d_{ij}})\right].
\end{equation}
The sigmoid concentrates gradient near the decision between the two rows. The softplus supplies a gradient for confidently inverted pairs. The training holdout selects among 0, 4, 16 and 64 updates. We then fit a fresh adapter on the full training set at the selected exposure.

\lead{Different context lengths for learning and prediction}A training episode can use up to 8,192 support rows with a width-dependent cap. On larger tables the pseudo-query batch grows from 64 toward 512 as the training size permits. Each update changes which examples supply supervision. Prediction restores the full native support within the 200,000-row capacity of a member. This separation lets the policy learn a transformation cheaply and then apply it to a much richer context.
\clearpage
\lead{Generating additional support features}The same low-rank map acts on every support row. A change that helps one group of rows may harm another. We therefore bring the recursive search from Appendix~\ref{sec:views} into the support representation. Here a Fourier pair controls how much a row moves, and its value depends on the predictions of other rows.

After choosing the low-rank map, we center and normalize the moved support states and generate 32 paired directions. Let $\Phi_j$ be the two columns from direction $j$ and $C_j$ the new output matrix initialized at zero. If $G$ is the gradient of pseudo-query loss with respect to an additive support correction, the score is proportional to
\begin{equation}
 \|\nabla_{C_j}{\cal L}\|_F^2=\|\Phi_j^\top G\|_F^2
\end{equation}
for a linear residual, with the local scaling included in $G$ for the bounded map. The gradient incorporates the effect of the support change on a different row through all 24 layers.

\par\smallskip\begin{minipage}{\linewidth}\centering\begin{tikzpicture}[atlas]
\foreach \x/\title in {1.91/Generate 32 pairs,7.89/Score by gradient,13.68/Train four readouts}{\node[hd] at (\x,0){\title};}
\foreach \i in {0,...,3}{\foreach \j in {0,...,7}{
\pgfmathtruncatemacro{\a}{22+mod(11*\i+29*\j,48)}
\fill[azure!\a] (.09+.477*\j,.52+.45*\i) rectangle ++(.18,.383);
\fill[violet!\a] (.29+.477*\j,.52+.45*\i) rectangle ++(.18,.383);}}
\draw[conn=muted] (4.07,1.36)--(5.01,1.36);
\foreach \j in {0,...,31}{
\pgfmathsetmacro{\h}{.13+.012*mod(11*\j+7*\j*\j,50)}
\def\c{azure!30}
\ifnum\j=3\def\h{1.21}\def\c{violet}\fi
\ifnum\j=10\def\h{1.44}\def\c{violet}\fi
\ifnum\j=17\def\h{1.03}\def\c{violet}\fi
\ifnum\j=27\def\h{1.34}\def\c{violet}\fi
\fill[\c] (5.24+.166*\j,2.20) rectangle ++(.133,-\h);}
\draw[conn=muted] (10.77,1.36)--(11.66,1.36);
\foreach \i in {0,1,2,3}{
\fill[violet!71] (11.93,.56+.445*\i)rectangle++(.19,.345);
\fill[azure!71] (12.16,.56+.445*\i)rectangle++(.19,.345);
\draw[conn=muted] (12.55,.73+.445*\i)--(13.17,.73+.445*\i);
\vectorrow{13.37}{.63+.445*\i}{2.04}{sea}{\i}}
\node[sm] at (1.91,2.72) {Moved support states};
\node[sm] at (7.89,2.72) {Rank by $\|\Phi_j^\top G\|_F^2$};
\node[sm] at (13.68,2.72) {Four updates per round};
\draw[conn=violet,rounded corners=3pt] (15.53,2.36)--(15.53,3.39)--(.19,3.39)--(.19,2.36);
\node[sm,violet,fill=white,inner xsep=5pt] at (7.90,3.39){Append eight coordinates and adapt the projection distribution};
\end{tikzpicture}\par\captionsetup{font=footnotesize,skip=4pt}
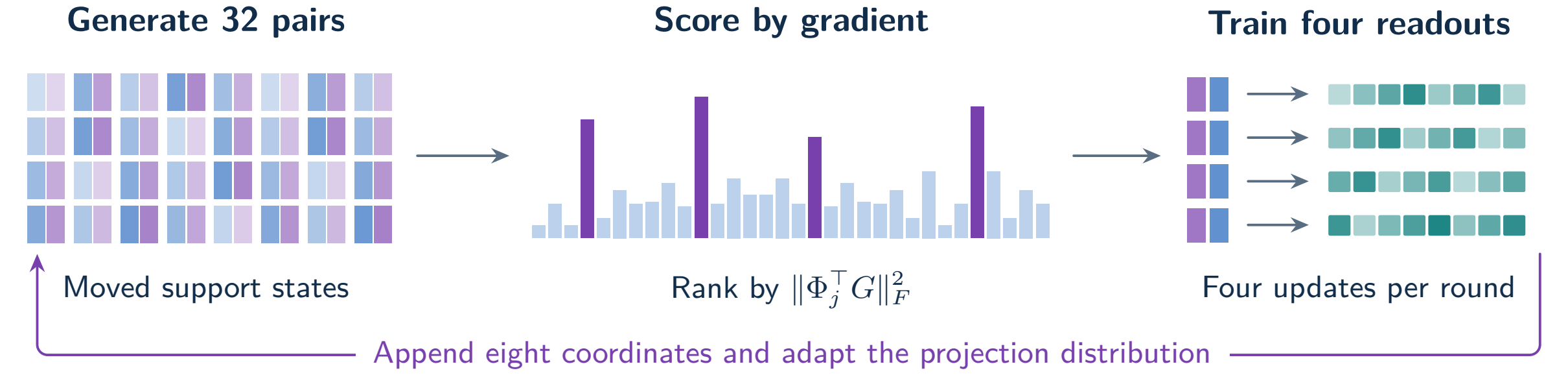
\captionof{figure}{\textbf{Searching in support space.} In this illustration four pairs have the largest gradient norms. Each adds a sine and a cosine coordinate. Their projections change the support states read by future queries.}\label{fig:support-search}\end{minipage}\par\smallskip

\lead{Why a pair can be evaluated before training it}At initialization $C_j=0$, so all candidates give the same prediction. Under a small gradient step of size $\eta$, the first-order loss decrease for pair $j$ is $\eta\|\Phi_j^\top G\|_F^2$. One backward pass provides $G$ for the entire bank. Scoring the 32 pairs then requires only matrix products.

We keep four pairs and fit their readouts with Adam. After each group of four updates, the chosen coordinates enter the next search state. The next Gaussian mixes an isotropic covariance with the empirical covariance of the selected directions in equal parts. Four rounds give search widths of 1024, 1032, 1040 and 1048. Each retained readout continues to learn. The extension has a separate radius of 0.2 in group RMS units. The inner validation metric determines whether to include it in the full fit.

\lead{What each path contributes}The score path gives us a prediction from 48 views. The context path tells us how eight views respond to a change in memory. Those eight may start at a different risk estimate from the full ensemble. We therefore need to separate the effect of adaptation from their initial disagreement.

\clearpage
\subsection{Transferring a change between predictors}\label{sec:paired}
For $C$ classes we transfer a change in log probabilities. Centering removes the additive constant shared by all classes and preserves every pairwise log odds ratio.

We transfer this change to $p_A$, the score prediction from Appendices~\ref{sec:views} and~\ref{sec:auxiliary}. We evaluate the same eight views twice, matching feature transforms, support rows, label encodings and queries. Write $p_0$ for their native prediction and $p_1$ for their adapted prediction. The class-centered change is
\begin{equation}
 d=\log p_1-\log p_0,\qquad
 d^\circ=d-\frac{1}{C}\mathbf 1\mathbf 1^\top d .
\end{equation}
\par\smallskip\begin{minipage}{\linewidth}\centering\begin{tikzpicture}[atlas]
\foreach \i/\y/\l/\co in {0/.29/Native/azure,1/1.13/Adapted/violet}{
\node[sm,\co,anchor=west] at (.06,\y){\l};
\foreach \j in {0,...,7}{\fill[\co!17] (1.9+.431*\j,\y-.204)rectangle++(.38,.408);
\pgfmathtruncatemacro{\t}{\j+1}\node[sm,\co] at (2.09+.431*\j,\y){\t};}
\draw[conn=\co] (5.51,\y)--(6.32,\y);
\node[sm] at (7.01,\y){$\log p_\i$};}
\foreach \j in {0,...,7}{\draw[muted,thin] (2.09+.431*\j,.53)--++(0,.36);}
\draw[conn=muted] (7.79,.29)--(8.08,.29)--(8.08,.71)--(8.49,.71);
\draw[wire=muted] (7.79,1.13)--(8.08,1.13)--(8.08,.71);
\node[hd,sea] at (9.90,.71){Bound the\\difference};
\draw[conn=sea] (11.26,.71)--(11.99,.71);
\node[sm] at (13.92,.71){Update the pooled\\prediction $p_A$};
\end{tikzpicture}\par\captionsetup{font=footnotesize,skip=4pt}
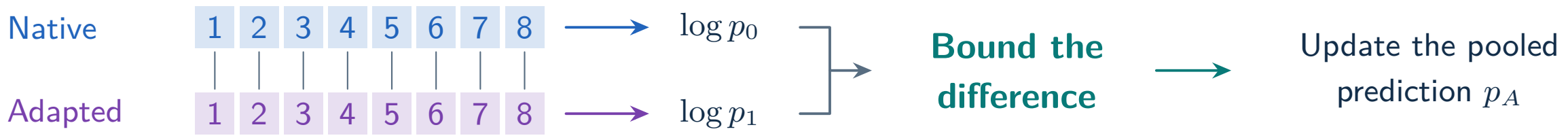
\captionof{figure}{\textbf{Matching views before transfer.} Each pair shares its preprocessing and support rows. Subtracting the two pooled log predictions isolates the shift associated with adaptation.}\label{fig:paired-views}\end{minipage}\par\smallskip

The system transfers this change using
\begin{equation}
 p_T={\cal U}\left(p_A,\frac{d^\circ}{\max(2,\max_c d_c-\min_c d_c)}\right).
 \label{eq:transfer}
\end{equation}
The denominator gives a half step for moderate changes and limits the change of every pairwise log odds to one natural unit. Comparing the same eight members twice removes their starting preference from the transferred quantity. If both evaluations agree, the full ensemble is preserved exactly.

\fig{\begin{tikzpicture}[x=1cm,y=1cm,font=\sffamily\small,text=ink]
\foreach \x/\v in {4/.30,6/.40,8/.50,10/.60,12/.70,14/.80}{
\draw[line] (\x,.07)--(\x,-1.7);\node[anchor=north,text=muted] at (\x,-1.71) {\v};}
\node[anchor=west] at (0,-.35) {Matched eight};
\node[anchor=west] at (0,-1.25) {Full ensemble};
\foreach \y/\s/\t/\a/\b/\c in {-.35/6/10/0.40/0.60/blue,-1.25/12/13.556/0.70/0.778/pur}{
\draw[flow,\c,very thick] (\s,\y)--(\t,\y);
\node[dot=\c] at (\s,\y) {};
\node[anchor=east,text=\c] at (\s-.13,\y) {\a};
\node[anchor=west,text=\c,font=\sffamily\bfseries] at (\t+.05,\y) {\b};}
\node[text=muted] at (9,-2.48) {Positive-class probability};
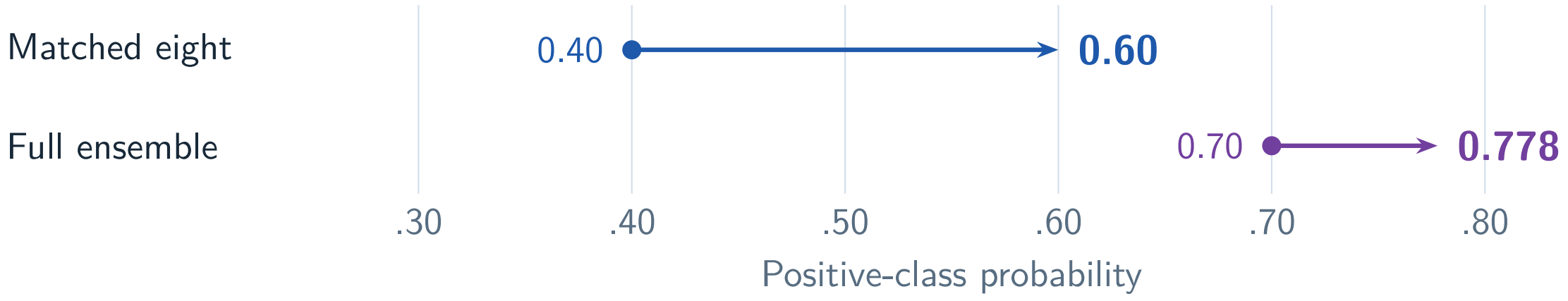
\end{tikzpicture}}{\textbf{A binary example.} A matched change from 0.40 to 0.60 increases log odds by 0.811. Transferring half of that change to an ensemble starting at 0.70 produces 0.778. The matched eight-view ensemble and the full ensemble begin at different confidence levels.}

\lead{Direction of the update}Averaging 0.60 and 0.70 would lower the estimated risk. Matching each view to its own unadapted counterpart preserves the direction of the change, while the larger ensemble supplies the starting point.

For a constant step $\alpha$, Eq.~\eqref{eq:update} gives $p_{T,c}\propto p_{A,c}(p_{1,c}/p_{0,c})^\alpha$. A class twice as likely after adaptation receives a factor of $\sqrt{2}$ at half strength. For binary ranking, the effect on AUC depends on which pairs of rows change order.
\clearpage
\subsection{Finding ranking errors where two scores are close}\label{sec:localranking}
Raising an applicant's predicted risk from 0.70 to 0.778 affects AUC only if the score crosses or ties that of an applicant with the opposite outcome. We therefore fit an optional correction on training pairs close enough in score for a small change to alter their order.

For each training row let $m_i^0$ be its initial margin and $m_i$ its current margin. Partition rows by $\operatorname{round}(m_i^0/w)$ at widths $w=1,2$. In each band $B$, of size $n_B$, form the loss
\begin{equation}
 {\cal L}_B=\frac{1}{2n_B}\sum_{i\in B^+}\sum_{j\in B^-}
                 \exp\!\left(-\frac{m_i-m_j}{2}\right).
 \label{eq:ranking}
\end{equation}
The initial bands stay fixed during the four rounds. Current margins change after each update. Opposite-label pairs that share both neighborhoods enter both losses. Appendix~\ref{sec:pairs} shows how weighted first and second moments evaluate every such pair with linear work in the band size for a fixed feature pair.

\lead{A phase combines a column and a prediction}A raw column may be informative only where preprocessing families disagree. Let $u_j(x)$ be a training-fitted quantile or categorical coordinate and $z$ a vector describing the consensus margin and family deviations. Generate
\[
 \theta=2\pi f\,u_j(x)+w^\top z,\qquad
 f\in\{0.5,1,2,4\}.
\]
The effect of a centered sine--cosine pair can therefore reverse across regions of a raw column even at the same model confidence.

\lead{Checking transfer across two batches}Split the fitting half of an out-of-fold block into two batches, $A$ and $B$. For each candidate, estimate a coefficient $v_A$ from $A$ and evaluate its quadratic gain on $B$. Reverse the roles and retain the lower estimate,
\[
 s=\min\{b_B^\top v_A-\tfrac12 v_A^\top A_Bv_A,\ 
         b_A^\top v_B-\tfrac12 v_B^\top A_Av_B\}.
\]
\par\smallskip\begin{minipage}{\linewidth}\centering\begin{tikzpicture}[atlas]
\foreach \x/\t in {2.48/Fixed margin bands,8.22/Check both directions,13.66/Select by minimum}{\node[hd] at (\x,0){\t};}
\foreach \y/\x/\n in {.70/1.32/1,1.35/.63/2}{
\node[sm] at (.40,\y){$w{=}\n$};
\foreach \j in {0,1,2,3}{
\ifnum\n=1\fill[azure!13] (1.16+.99*\j,\y-.24)rectangle++(.944,.48);
\fi}
\ifnum\n=2
\fill[azure!13] (1.16,\y-.24)rectangle++(1.431,.48);
\fill[azure!13] (2.642,\y-.24)rectangle++(1.93,.48);
\fill[azure!13] (4.622,\y-.24)rectangle++(.45,.48);
\fi
\foreach \xx/\s/\c in {1.53/+/azure,2.40/-/violet,2.87/+/azure,3.76/-/violet,4.84/+/azure}{
\node[sm,\c] at (\xx,\y){$\s$};}}
\foreach \x/\t in {6.64/{A\to B},8.92/{B\to A},11.39/{\min}}{\node[sm,muted] at (\x,.52){$\t$};}
\foreach \y/\a/\b/\c/\d/\co in {1.06/+.08/-.02/-.02/Reject/rust,1.61/+.04/+.03/+.03/Keep/sea}{
\foreach \x/\t in {6.64/\a,8.92/\b,11.39/\c}{\node[sm] at (\x,\y){$\t$};}
\draw[conn=\co] (12.19,\y)--(13.19,\y);
\node[hd,\co] at (14.34,\y){\d};}
\draw[line] (5.52,.31)--(5.52,1.90);
\end{tikzpicture}\par\captionsetup{font=footnotesize,skip=4pt}
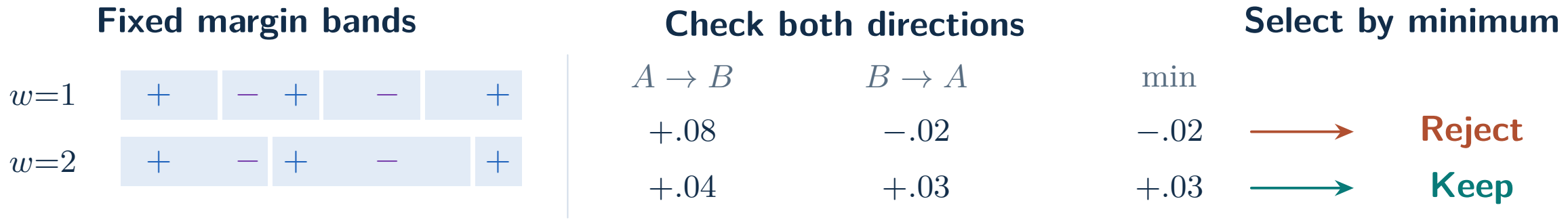
\captionof{figure}{\textbf{Testing the direction twice.} In this example the first proposal loses value when the batches exchange roles. The second improves both and enters the pooled fit.}\label{fig:bands}\end{minipage}\par\smallskip

Of 32 candidates, the best positive score advances. Refit on both batches, take a half step, append the pair, and repeat. The independent validation half measures AUC. The average of the two directional checks per fold must be positive on at least two of the three folds, and the overall mean must be positive. The final update is half the mean change of the six fitted paths.

The resulting rule uses only a new row's features and model scores. When the validation test fails, the policy omits the local ranking adjustment. Algorithm~1 shows where this decision enters the combined predictor.
\clearpage
\subsection{Putting the policy together}
\label{sec:procedure}
A single fit produces two reusable objects. The first is a set of contextual predictors with their fitted transformations. The second is a set of functions on the resulting logits. Their distinction is useful in practice. A change in the second object can be tested on saved training predictions. A change in the first object requires evaluating how the network responds.

\begin{center}
\begin{minipage}{.985\linewidth}
\color{blue}\hrule height .75pt\color{black}
\smallskip
\textbf{Algorithm 1.\quad Fitting and applying the 48-view classifier}\\[3pt]
\small
\textbf{Input}\quad Labeled rows $S$, task structure $\mathcal T$, frozen classifier $f_\theta$.\\
\textbf{Output}\quad A fitted function mapping a single new row $x$ to class probabilities.
\smallskip\hrule\smallskip

\textcolor{blue}{\textbf{Fit once on the table}}
\begin{enumerate}[label=\arabic*.,leftmargin=1.65em,itemsep=4pt,topsep=3pt]
\item Choose the training folds and admissible contexts from $\mathcal T$. For ordinary random splits, predict each training fold from the remaining rows and retain the member logits.
\item Fit the view weights and auxiliary predictions. Estimate the remaining errors relative to this fitted baseline.
\item Within each held-out block, learn a sequence of residual features, exchange the fitting and checking halves, and estimate the step from their held-out gains.
\item On adaptation episodes sampled from $S$, learn support and key maps. Choose the update budget and optional support expansion on a training holdout. Refit the selected transformation.
\item For binary ranking, learn the eligible grouped and local pair paths. Store the coordinate transforms, selected phases and validation decisions.
\end{enumerate}
\textcolor{blue}{\textbf{Predict a new row}}
\begin{enumerate}[label=\arabic*.,leftmargin=1.65em,itemsep=4pt,topsep=3pt,start=6]
\item Evaluate the native views and auxiliary tasks. Apply the fitted member weights, then add the family residual to obtain $p_A$.
\item For an active adapter, evaluate matched native and adapted views on $x$. Transfer their difference to $p_A$ using Eq.~\eqref{eq:transfer}.
\item Apply the fitted grouped correction and local pair update where active. Return the normalized class probabilities.
\end{enumerate}
\smallskip\color{blue}\hrule height .75pt
\end{minipage}
\end{center}

\par\smallskip\begin{minipage}{\linewidth}\centering\begin{tikzpicture}[atlas]
\foreach \x/\a/\b in {2.28/View weights and phases/Correct the 48-view score,7.91/Row and key maps/Transfer the eight-view change,13.48/Ranking features/Refine nearby scores}{
\node[hd,azure] at (\x,.10){\a};
\draw[conn=muted] (\x,.49)--(\x,1.13);
\node[sm] at (\x,1.51){\b};}
\foreach \x in {4.54,10.57}{\draw[conn=sea] (\x,1.51)--++(.86,0);}
\draw[sea!40] (.06,1.97)--(15.73,1.97);
\node[sm,sea] at (7.9,2.41){A new row uses the fitted transformations and its own model predictions.};
\end{tikzpicture}\par\captionsetup{font=footnotesize,skip=4pt}
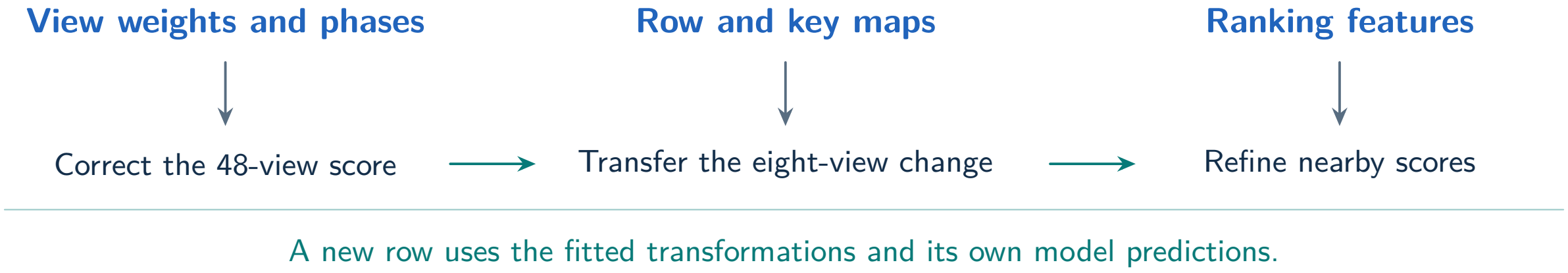
\captionof{figure}{\textbf{What a fit leaves behind.} Each learned object in the top row has a specific role in the prediction below it. Only the eight matched views need the adapted forward pass.}\label{fig:deploy}\end{minipage}\par\smallskip

The task structure $\mathcal T$ specifies which rows can supply context for a held-out prediction. Once fitted, the policy applies the stored transformations and weights to new rows. Algorithm~1 describes the main TabArena classification experiment. Appendix~\ref{sec:structure} gives the rules used in the main BeyondArena experiment, and Appendix~\ref{app:unified-thinking} evaluates a shared set of corrections.
\clearpage

\section{Training splits and context capacity}\label{sec:structure}
\subsection{Identifying the unit of generalization}
Predicting another visit by a known patient and predicting the first visit by a new patient call for different validation rows. The first task can use earlier visits by that patient. The second must hold out the patient entirely. A separate question is how much of the eligible history fits in one context. We describe how these choices enter the main BeyondArena classification experiment.

\tbl{Validation structure and context capacity in the main BeyondArena classification experiment. Counts cover all 98 datasets.}{
\begin{tabularx}{\linewidth}{@{}lrrX@{}}\toprule
Training setting & Tables & Splits & Main source of additional evidence\\\midrule
Random, within capacity & 75&1,227&Cross-fitted member differences and residual features\\
Grouped, within capacity & 8&166&Cross-entity support comparisons\\
Time, within capacity & 6&40&Recent observations and historical context\\
Over capacity, non-temporal & 5&8&Full-table predictors and spectral directions\\
Over capacity, temporal & 4&5&Chronological stacking and recency\\\midrule
Total &98&1,446&\\\bottomrule\end{tabularx}}

\lead{Ordinary random splits}On small binary tasks, highly flexible score maps face a data scarcity problem. The four preprocessing families often produce margins at different scales. For each family we estimate 64 midpoint quantiles of held-out training margins and use the mean quantile function as a shared target. A cosine expansion of orders zero through three fits the displacement to this target. Each family contributes a bounded adjustment. We average across families and seed pairs and take half the resulting step in log odds.

\par\smallskip\begin{minipage}{\linewidth}\centering\begin{tikzpicture}[atlas]
\foreach \x/\t in {2.42/Family margin quantiles,7.95/Shared quantile target,13.32/Target minus family}{\node[hd] at (\x,0){\t};}
\foreach \x in {.52,6.12,11.55}{\draw[muted,thin] (\x,.46)--++(0,1.83)--++(3.63,0);}
\foreach \i/\co in {0/azure,1/violet,2/gold,3/sea}{
\draw[wire=\co] plot[domain=0:1,samples=64] ({.52+3.62*\x},{2.18-1.13*\x-.16*\i-.09*sin(360*\x+60*\i)});
\draw[wire=\co] plot[domain=0:1,samples=64] ({11.55+3.62*\x},{1.40+.32*(\i-1.5)+.18*sin(360*\x+60*\i)-.18*.433*sin(360*\x+90)});}
\draw[navy,thick] plot[domain=0:1,samples=64] ({6.12+3.62*\x},{1.94-1.13*\x-.09*.433*sin(360*\x+90)});
\draw[muted,dashed] (11.56,1.4)--(15.18,1.4);
\foreach \x in {4.52,10.07}{\draw[conn=muted] (\x,1.36)--++(1.17,0);}
\end{tikzpicture}\par\captionsetup{font=footnotesize,skip=4pt}
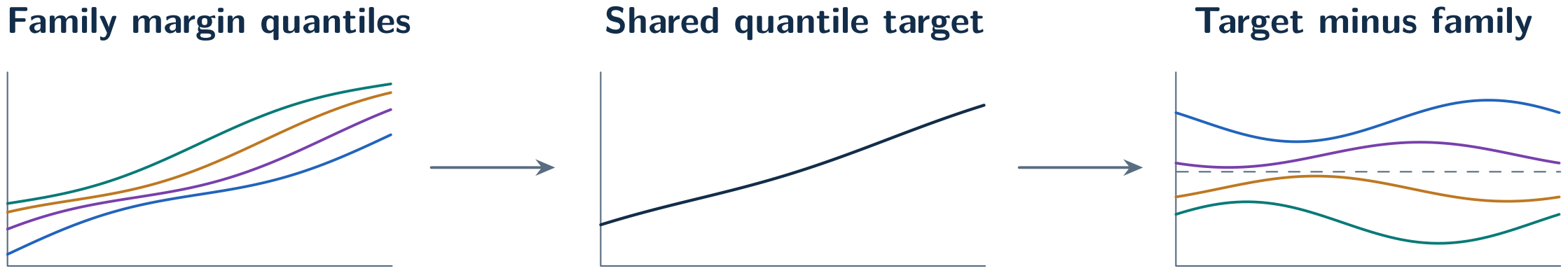
\captionof{figure}{\textbf{Aligning margin scales.} Schematic family quantiles, their pointwise mean and each family’s displacement toward that mean. The fit uses 64 midpoint quantiles per family.}\label{fig:quantiles}\end{minipage}\par\smallskip

For binary tasks with more than 10,000 and at most 200,000 training rows, the main configuration also considers variation in ranking errors along input directions. We fit low-dimensional phase features to training residuals and evaluate corrections across three folds. We discount the mean gain of a tree correction by one estimated standard error, giving more weight to improvements that recur across folds.

\lead{Which corrections are available}In this experiment, split type, training size and label granularity determine which corrections we consider. Held-out training errors then determine their contribution. Appendix~\ref{app:unified-thinking} studies the same prediction tasks with a common set of candidates.
\clearpage
\subsection{Repeated observations and entity-aware memory}
Suppose a table contains repeated measurements from the same patient. A labeled support row can find many close neighbors from the same person. In a stack with evolving memory, the same evidence can return to that row through other observations at successive depths. For prediction on a new patient, comparisons across patients can provide more useful evidence.

We intervene when the model builds its support cache for grouped tasks with at most 10,000 training rows. For a support receiver $i$, let $S_i$ be other rows of the same entity and $O_i$ rows from other entities. Write $a_{ij}$ for an attention weight. The transfer gate on a same-entity edge is
\[
 g_{ij}=\clip\left(0.25z_{ij}+0.125(z_{ij}^2-1),\,0,\,0.75\right),
\]
where $z_{ij}$ measures the edge score relative to scores for other entities. A linear term responds to an unusually strong match and a second Hermite term changes its response in the tails. The released mass is $b_i=\sum_{j\in S_i}a_{ij}g_{ij}$. For a nonempty recipient set the update is
\begin{equation}
 a'_{ij}=
 \begin{cases}
 a_{ij}(1-g_{ij})&j\in S_i,\\
 a_{ij}(1+b_i/\sum_{k\in O_i}a_{ik})&j\in O_i,\\
 a_{ij}&\text{self and registers}.
 \end{cases}
\end{equation}
Each row of attention still sums to one. The transfer preserves the relative weights among other entities, so the pretrained model chooses the recipients. We apply it during the first 23 memory updates. A query then reads the resulting cache using its own features.

\fig{\begin{tikzpicture}[x=1cm,y=1cm,font=\sffamily\small,text=ink]
\foreach \y/\name/\w/\a/\b in {0/Original/4.8/40/30,-.77/After transfer/2.4/20/50}{
\node[anchor=west] at (0,\y) {\name};
\foreach \x/\sz/\col/\pct in {3/2.4/muted/20,5.4/\w/pur/\a,{5.4+\w}/{8.4-\w}/teal/\b,13.8/1.2/blue/10}{
\fill[\col!85] (\x,\y-.26) rectangle ++(\sz,.52);
\node[white] at ({\x+(\sz)/2},\y) {\pct\%};}}
\foreach \x/\col/\titlex in {3.1/muted/Self,5.35/pur/Same entity,9/teal/Other entities,13/blue/Registers}{
\node[dot=\col] at (\x,-1.51) {};\node[anchor=west] at (\x+.11,-1.51) {\titlex};}
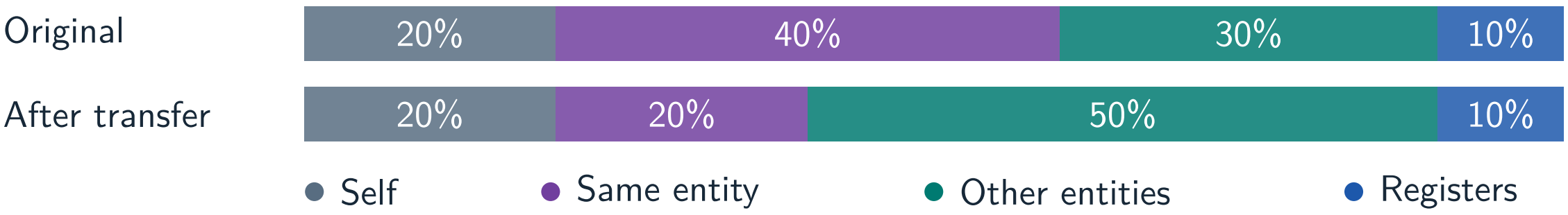
\end{tikzpicture}}{\textbf{Redistributing evidence without discarding rows.} In this illustration, 0.20 of the attention moves from repeated observations to other entities. Self and register weights remain fixed.}

\lead{Why label granularity matters}When labels are shared by all observations of an entity, features estimated from its training peers can summarize repeated measurements. We learn this relation from held-out training entities. When each row has its own label, we keep the individual prediction central and combine the edited eight-member logits with the parent log probabilities at weights 0.25 and 0.75. The resulting query path operates on one observation at a time.

\par\smallskip\begin{minipage}{\linewidth}\centering\begin{tikzpicture}[atlas]
\foreach \y/\lab/\desc/\res/\col in {.37/Entity label/Learn from other training entities/Combine repeated observations/azure,1.27/Row label/Preserve the individual prediction/Mix $25\%$ edited with $75\%$ parent/sea}{
\node[hd,anchor=west,\col] at (.12,\y){\lab};
\foreach \j in {0,1,2}{\fill[\col!50] (2.70+.365*\j,\y-.17)rectangle++(.32,.34);}
\draw[conn=muted] (4.01,\y)--(4.71,\y);
\node[sm] at (7.39,\y){\desc};
\draw[conn=muted] (10.04,\y)--(10.72,\y);
\node[sm] at (13.30,\y){\res};}
\end{tikzpicture}\par\captionsetup{font=footnotesize,skip=4pt}
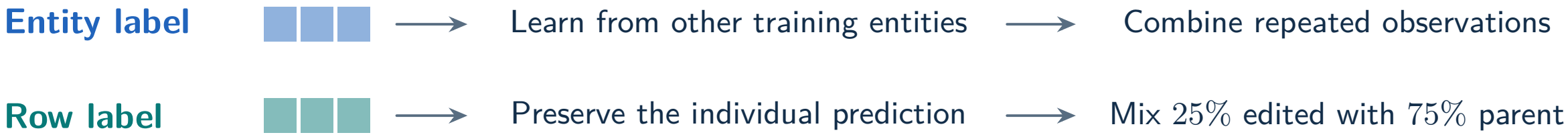
\captionof{figure}{\textbf{The label determines the unit of prediction.} With a row-level target the mixture preserves an individual prediction for each observation.}\label{fig:label-unit}\end{minipage}\par\smallskip
\clearpage
\subsection{Classification beyond the per-view context limit}
What can a model learn from a million labeled rows if each context holds 200,000? In \mdl{}, each additional support row requires 24 KiB of half-precision keys and values across the ICL stack. Expanding one view from 200,000 to a million rows raises this cache alone from 4.6 to 22.9 GiB. The encoder, activations and attention workspace add to that demand. Longer contexts can exhaust GPU memory, and the work of updating all support rows through dense attention grows quadratically with their number.

\fig{\begin{tikzpicture}[atlas]
\node[hd,anchor=west] at (.08,0) {One million labeled rows};
\foreach \k in {0,...,4}{
\foreach \j in {0,...,9}{\pgfmathtruncatemacro{\kcol}{20+mod(15*\k+13*\j,50)}
\fill[blue!\kcol] (.15+.346*\j,.48+.43*\k) rectangle ++(.305,.35);}}
\draw[azure,very thick,rounded corners=1pt] (.09,.425)rectangle(3.64,.88);
\draw[conn=azure] (3.68,.65)--(5.13,.65);
\draw[sea,line width=.7pt] (3.74,.41)--(3.89,.41)--(3.89,2.65)--(3.74,2.65);
\draw[conn=sea] (3.89,2.20)--(5.13,2.20);
\node[box=azure,minimum width=5.25cm,minimum height=1.13cm] at (7.84,.65) {\textbf{Contextual prediction}\\Up to 200,000 rows per view};
\node[box=sea,minimum width=5.25cm,minimum height=1.13cm] at (7.84,2.2) {\textbf{Full-table tree prediction}\\All 1,000,000 training rows};
\draw[conn=azure] (10.47,.65)--(11.2,.65)--(11.2,1.11)--(11.9,1.11);
\draw[conn=sea] (10.47,2.20)--(11.2,2.2)--(11.2,1.73)--(11.9,1.73);
\node[box=violet,minimum width=3.7cm,minimum height=1.76cm] at (13.8,1.42) {\textbf{Learn the mixture}\\Use predictions on\\held-out training rows};
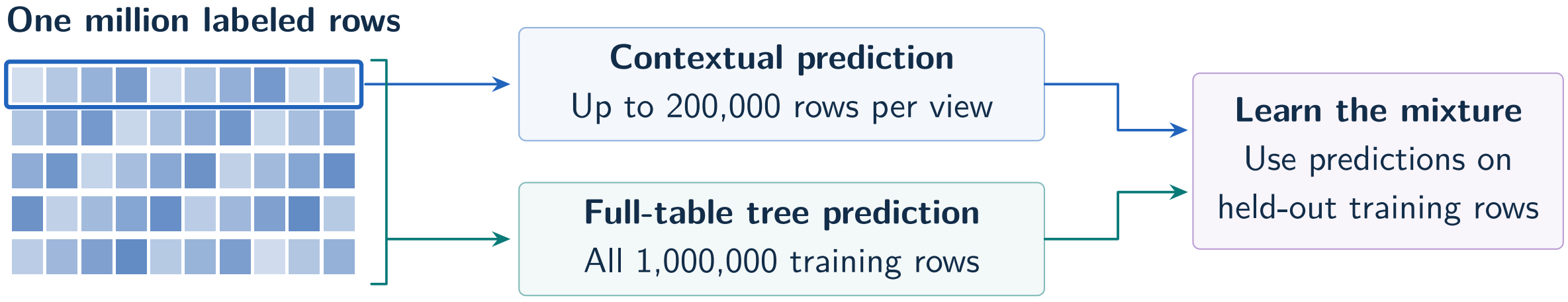
\end{tikzpicture}}{\textbf{One table, two scales of evidence.} Each band represents 200,000 rows. One contextual view can attend to a band, while the tree branch learns population statistics from all five. Different views can use different rows.}

\lead{Why trees}We want every labeled row to influence the prediction while keeping the GPU context within its budget. Boosted trees offer two advantages. First, histogram-based training is fast enough to fit several models inside a training split. Across the 13 BeyondArena splits above capacity, the median time for a full-table LightGBM job on two CPU cores was 42.2 seconds, including prediction. The job with one million rows and 710 features took 303 seconds. Second, split statistics can incorporate all training examples. At prediction time, the fitted trees summarize those examples in their splits and leaf values. A query can use that information without loading a key and value for every row into GPU memory.

\lead{How much population evidence to use}We keep the native contexts and fit CatBoost and LightGBM on the full training population \cite{cat,light}. Prediction stacking \cite{stacking} uses two held-out training blocks to estimate how much the population scores add to the contextual scores. The policy favors weights that improve both blocks. A further regularized correction uses their disagreements and the model's uncertainty. This path applies to nine BeyondArena datasets. Every TabArena training split fits within the native capacity.

\clearpage
\lead{Choosing the contribution of a full-table learner}A single good validation period can favor a large change that performs poorly in the next period. We compare the additional LightGBM scores with the current combination of contextual and tree predictions on two training blocks. Let $\Delta_j(w)$ be the improvement on block $j$ at logit weight $w$, measured by AUC or negative log loss. We select
\[
 w^*=\underset{w\in\{0,\,0.125,\,0.25,\,0.5,\,0.75,\,1\}}{\operatorname{arg\,max}}
 \min\{\Delta_1(w),\Delta_2(w)\}.
\]
At $w=0$ the gain is zero on both blocks. Ties favor smaller weights, so a positive weight requires a gain on each block.

\par\smallskip\begin{minipage}{\linewidth}\centering\begin{tikzpicture}[atlas]
\foreach \x/\t in {2.26/Two validation blocks,8.13/Gain at each tree weight,13.88/Use the smaller gain}{\node[hd] at (\x,0){\t};}
\foreach \i/\nam in {0/A,1/B}{
\node[sm] at (.23,.90+.87*\i){\nam};
\foreach \j in {0,...,6}{
\ifnum\j<\numexpr 4+\i\relax\def\c{azure!56}\else\ifnum\j=\numexpr 4+\i\relax\def\c{violet!75}\else\def\c{paper}\fi\fi
\fill[\c] (.60+.53*\j,.66+.87*\i)rectangle++(.482,.48);}}
\node[sm,muted] at (2.39,2.62){Train earlier, check later};
\draw[conn=muted] (4.49,1.35)--(5.12,1.35);
\foreach \x/\a/\b/\w in {5.61/0/0/0,6.64/.47/.33/.125,7.67/.71/.59/.25,8.70/.84/.17/.5,9.73/.52/-.30/.75,10.76/.23/-.44/1}{
\fill[azure] (\x-.28,1.49)rectangle++(.245,-\a);
\fill[violet] (\x+.025,1.49)rectangle++(.245,-\b);
\node[sm] at (\x,2.33){\w};}
\draw[muted] (5.21,1.49)--(11.15,1.49);
\draw[sea,rounded corners=2pt,line width=.8pt] (7.21,.49)rectangle(8.13,2.72);
\draw[conn=sea] (11.39,1.37)--(12.10,1.37);
\node[sm] at (13.95,.98){The worst-block gain\\peaks at};
\node[font=\sffamily\bfseries\Large,sea] at (13.95,1.90){25\%};
\foreach \x/\c/\t in {5.82/azure/Block A,8.58/violet/Block B}{
\fill[\c] (\x,2.98)rectangle++(.22,.22);
\node[sm,anchor=west] at (\x+.36,3.09){\t};}
\end{tikzpicture}\par\captionsetup{font=footnotesize,skip=4pt}
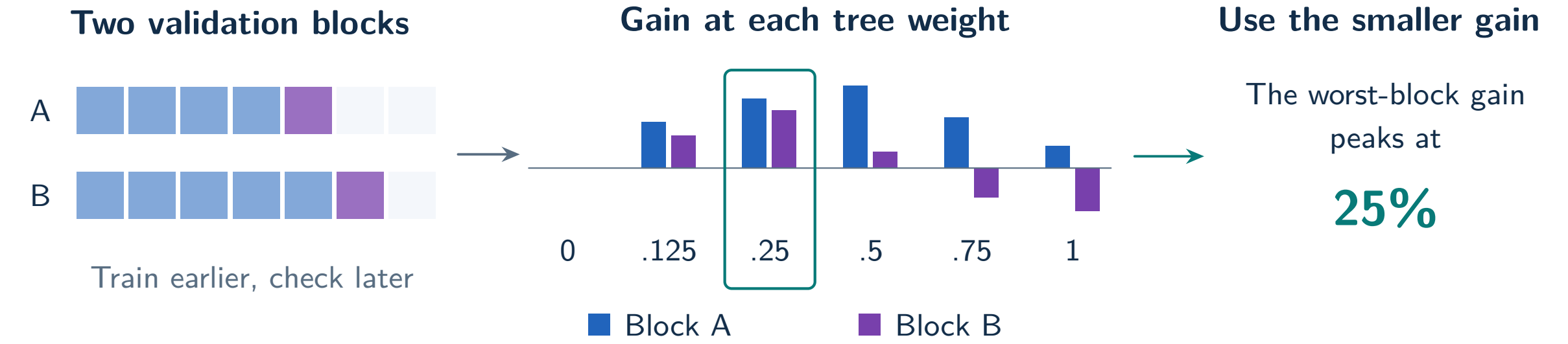
\captionof{figure}{\textbf{Selecting a tree weight on two training blocks.} The example uses chronological validation. The 50\% mixture has the largest gain on block A, while 25\% maximizes the smaller of the two gains.}\label{fig:stack-weight}\end{minipage}\par\smallskip

\lead{When the population changes over time}Temporal tasks use earlier rows to predict later blocks. A second view uses the most recent quarter of training rows, targeting at most 65,536 examples while preserving ties and class coverage. Its logit weight is one half, or one quarter on over-capacity binary tasks, where the full-history estimates retain greater weight.

\par\smallskip\begin{minipage}{\linewidth}\centering\begin{tikzpicture}[atlas]
\foreach \x/\title in {3.78/Training history,10.88/Two predictions,14.54/Mix logits}{\node[hd] at (\x,0){\title};}
\foreach \i in {0,...,15}{
\fill[azure!65] (.16+.46*\i,.59)rectangle++(.407,.47);
\ifnum\i>11\fill[sea!73] (.16+.46*\i,1.65)rectangle++(.407,.47);\fi}
\draw[conn=muted] (.18,1.9)--(5.32,1.9);
\node[sm,muted,fill=white,inner sep=2pt] at (2.75,1.9){Earlier to later};
\foreach \y/\label/\w/\co in {.825/Full history/{1-\alpha}/azure,1.885/Recent quarter/{\alpha}/sea}{
\draw[conn=\co] (7.67,\y)--(8.52,\y);
\node[sm,\co,anchor=west] at (8.78,\y){\label};
\node[sm] at (12.20,\y){$\w$};
\draw[conn=\co,rounded corners=2pt] (12.93,\y)--(13.51,\y)--(13.51,1.355)--(14.02,1.355);}
\node[op=navy] at (14.36,1.355){$+$};
\draw[conn=navy] (14.70,1.355)--(15.61,1.355);
\end{tikzpicture}\par\captionsetup{font=footnotesize,skip=4pt}
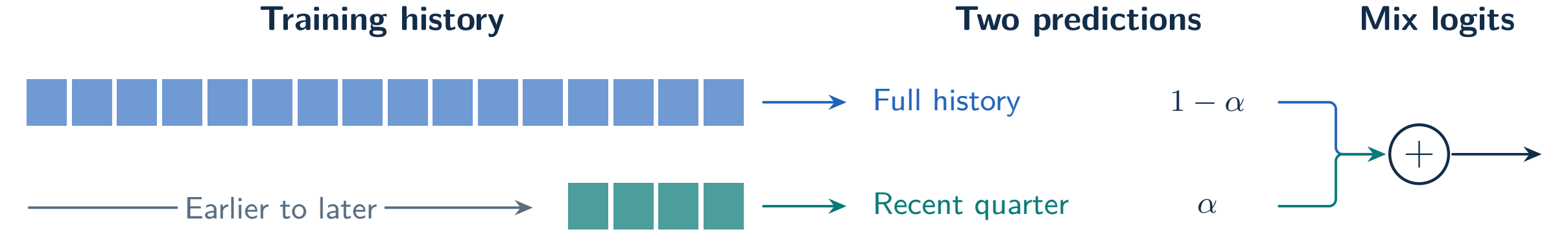
\captionof{figure}{\textbf{Two time scales for the same query.} Earlier examples supply the long-term signal. The recent view emphasizes the latest observations. Its weight $\alpha$ depends on context capacity and task type.}\label{fig:recent}\end{minipage}\par\smallskip
\clearpage
\subsection{Using Hermite directions to seed recursive Fourier features}
\label{sec:spectral}
On a large table the most valuable interaction may be easy to see in aggregate and hard to discover by random search. Imagine a classifier that underestimates risk whenever the absolute difference between two standardized measurements is large. Positive and negative deviations cancel in the linear residual correlation. A second moment can identify the direction of the difference.

Let $x_i$ denote encoded, standardized training coordinates. A fitted additive readout provides probabilities $p_i$. For each class $c$, form a residual $r_{ic}=\mathbf 1[y_i=c]-p_{ic}$ and its centered second moment
\begin{equation}
 M_c=\frac{1}{n}\sum_i(r_{ic}-\bar r_c)x_ix_i^\top .
\end{equation}
For every unit direction $w$,
\begin{equation}
 \frac1n\sum_i(r_{ic}-\bar r_c)H_2(w^\top x_i)=w^\top M_cw .
 \label{eq:hermiteray}
\end{equation}
The constant cancels by centering. The largest absolute eigenvalues identify directions with the strongest signed quadratic association. We retain up to eight eigenvectors per class, standardize their projections on the fitting rows and limit extreme values.

\lead{An error-dependent phase}Let $a$ denote the selected standardized projections and set $\phi(a)=[\sin a,\cos a]$. A regularized Newton fit at the current scores estimates the class-specific response $b_c$ of the first features. For each projection associated with class $c$ we form a second phase
\begin{equation}
 a'_j=2a_j+0.8\tanh(\phi(a)^\top b_c).
\end{equation}
\par\smallskip\begin{minipage}{\linewidth}\centering\begin{tikzpicture}[atlas]
\foreach \x/\title in {1.47/Residual moment,5.58/Strongest axis,9.69/First fit,13.90/Shifted phase}{\node[hd] at (\x,0){\title};}
\foreach \i in {0,...,3}{\foreach \j in {0,...,3}{
\pgfmathtruncatemacro{\v}{17+mod(23*(\i+\j)+13*\i*\j,64)}
\ifnum\i=\j\def\c{azure}\else\def\c{gold}\fi
\fill[\c!\v] (.70+.398*\i,.44+.398*\j)rectangle++(.36,.36);}}
\draw[muted] (4.09,1.22)--(6.98,1.22) (5.53,.28)--(5.53,2.13);
\draw[azure,rotate around={29:(5.53,1.22)}] (5.53,1.22)ellipse(1.28 and .37);
\draw[conn=violet] (5.53,1.22)--(6.77,.535);
\draw[wire=azure] plot[domain=0:2.96,samples=76] ({8.21+\x},{1.23-.62*sin(163*\x)});
\draw[wire=violet] plot[domain=0:2.96,samples=90] ({12.48+\x},{1.23-.62*sin(326*\x+45.84*tanh(sin(163*\x)))});
\foreach \x in {2.86,7.10,11.4}{\draw[conn=muted] (\x,1.22)--++(.92,0);}
\foreach \x/\lab in {1.47/{M_c},5.58/{w_j\ \to\ a_j},9.69/{\phi(a)^\top b_c},13.9/{2a_j+0.8\tanh(\cdot)}}{\node[sm] at (\x,2.51){$\lab$};}
\end{tikzpicture}\par\captionsetup{font=footnotesize,skip=4pt}
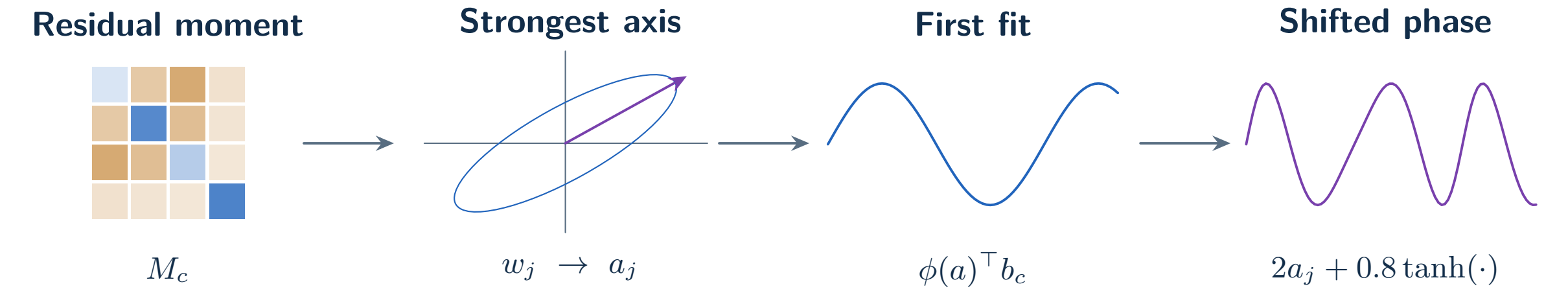
\captionof{figure}{\textbf{From a Hermite direction to a Fourier phase.} The leading residual direction supplies the first projection. The example uses a sine response to shift the phase of the second wave.}\label{fig:spectral-seed}\end{minipage}\par\smallskip

The first fit controls where the second set of features changes most rapidly. We fit the downstream coefficients on a separate part of the training population and exchange the halves. Both searches use the fitted response from one round to construct the next features. Here it enters as a phase shift.

\lead{Adding the nonlinear increment}For the five non-temporal tables above capacity, let $s_R$ and $s_L$ be recursive and linear scores from matched splits. The structure-aware update is
\begin{equation}
 p_{\rm new}={\cal U}\big(p_{\rm parent},(s_R-s_L)/8\big).
\end{equation}
Subtracting the companion readout isolates the nonlinear contribution, following the paired transfer in Eq.~\eqref{eq:transfer}. Chronological tasks retain their ordered fitting procedure.
\clearpage
\subsection{Where does the policy help on BeyondArena?}
The next question is how each setting affects performance on new rows. We compare the full policy with the native classifier on the same 1,446 splits. Across 98 datasets, the policy raises Elo from 1420.3 to 1471.6 and moves from fifth to fourth.

\tbl{\textbf{Classification by training setting.} We count datasets with better mean scores and individual splits with better scores. Equal scores contribute to neither count.}{
\begin{tabular*}{\linewidth}{@{\extracolsep{\fill}}lrr@{}}\toprule
Setting & Datasets improved & Splits improved\\\midrule
Random, within capacity & 53/75 & 701/1,227\\
Grouped, within capacity & 4/8 & 87/166\\
Time, within capacity & 5/6 & 26/40\\
Over capacity, non-temporal & 4/5 & 6/8\\
Over capacity, temporal & 4/4 & 4/5\\\midrule
Total & \textbf{70/98} & \textbf{824/1,446}\\\bottomrule
\end{tabular*}}

\lead{Evidence beyond one context}The system improves eight of the nine datasets above 200,000 training rows. On Covertype, log loss falls by 0.1343. On Sepsis Prediction, AUC rises by 0.0388. The exception is AMEX, where AUC falls by 0.0046. These comparisons measure the combined effect of the contextual views, full-table predictions and learned readout.

\tbl{All nine datasets above capacity. Gain is the increase in AUC or reduction in log loss. The first five datasets use grouped or random splits and the last four use temporal splits.}{
\setlength{\tabcolsep}{2pt}
\begin{tabular*}{\linewidth}{@{\extracolsep{\fill}}lrlrrr@{}}\toprule
Dataset & Splits & Metric & Native & Thinking & Gain\\\midrule
\tabinput figures/changes.tex
\bottomrule\end{tabular*}}

\lead{Isolating the two changes}In a separate matched ablation we hold the starting predictions fixed. Transferring support attention on grouped tasks with row-specific labels adds 1.54 Elo. The nonlinear score increment on large non-temporal tasks adds 0.72. Together they add 2.27 Elo and improve 56 of the 90 affected splits. The paired 95\% interval for the combined change is $[-0.23,5.43]$ Elo.
\clearpage

\section{From the support objective to the query update}
\label{sec:math}
Let $a_{ij}$ be the softmax of $\tau z_i^\top z_j$ over $j\ne i$, and set $a_{ii}=0$. Let $q_i$ be the mass on neighbors sharing label $y_i$. For the directed score $t_{ij}=\tau z_i^\top z_j$, differentiating $-\log q_i$ first with respect to its logits yields
\[
 \frac{\partial(-\log q_i)}{\partial t_{ij}}=
 a_{ij}\left(1-\frac{\mathbf 1[y_i=y_j]}{q_i}\right).
\]
With $c_{ij}=a_{ij}(\mathbf 1[y_i=y_j]/q_i-1)$, each support state therefore receives the negative gradient
\begin{equation}
 f_i=\frac{\tau}{n}\sum_{j\ne i}(c_{ij}+c_{ji})z_j .
\end{equation}
The two terms correspond to the row's role as a receiver and as a neighbor. This is one reason a single label embedding can play a richer role after a support update.

\lead{A regularized local problem}Let $K$ be the support Gram matrix with a small positive diagonal regularizer and let $J$ be $\beta$-smooth along the proposed update. For $F=-\nabla J(Z)$ minimize
\[
 Q(U)=-\langle F,U\rangle_F+
 \frac{\beta}{2}\|U\|_F^2+\frac{\alpha}{2}\operatorname{tr}(UK^{-1}U^\top).
\]
Stationarity gives $U^*(\beta I+\alpha K^{-1})=F$, hence
\[
 U^*=F(\beta K+\alpha I)^{-1}K .
\]
The identity $\langle F,U^*\rangle_F=\beta\|U^*\|_F^2+\alpha\operatorname{tr}(U^*K^{-1}U^{*\top})$ implies
\[
 J(Z+U^*)-J(Z)\le -\langle F,U^*\rangle_F+
 \tfrac{\beta}{2}\|U^*\|_F^2\le -\tfrac12\langle F,U^*\rangle_F\le0 .
\]

\lead{Extension}Write $U^*=CK$, so that $C=F(\beta K+\alpha I)^{-1}$. Evaluating the same kernel expansion at the new point gives $Ck_*$. At $\beta\|K\|_2/\alpha<1$ a Neumann expansion starts with $Fk_*/\alpha$ and has first correction $-\beta FKk_*/\alpha^2$. Normalizing $k_*$ exposes the direction and mass in Eq.~\eqref{eq:read}. The local descent calculation motivates the neural parameterization. The trained gate and the learned attention values give each layer its own estimate of these quantities.
\clearpage
\section{Recursive Fourier features and graph variation}
\label{sec:fourierproof}
\lead{How a feature block changes pairwise similarity}We first derive the effect of raising similarities to successive powers. Set $D=\|y_i-y_j\|^2$ and $s=s_{ij}\in(0,1]$ under a uniform draw of a pair. Write $\lambda_k=\E[s^kD]/\E[s^k]$. Denote by $\E_k$ the expectation after reweighting the pairs by $s^k$. The exact change between adjacent powers is
\begin{equation}
 \lambda_{k+1}-\lambda_k
 =\frac{\operatorname{Cov}_k(s,D)}{\E_k[s]}.
\end{equation}
The required sign belongs to the covariance under each tilted distribution. A sufficient condition for all powers is that $m(s)=\E[D\mid s]$ is nonincreasing. Reweighting by $s$ leaves this conditional mean unchanged. For independent draws $s,s'$ under a tilt, $(s-s')(m(s)-m(s'))\le0$. Taking expectations proves the sign.

\lead{Positive mixtures}For $f(s)=\sum_{k\ge1} a_k s^k$ with $a_k\ge0$, convergent sums and positive denominator,
\[
 L(f)=\sum_{k\ge1}
 \frac{a_k\E[s^k]}{\sum_{j\ge1}a_j\E[s^j]}\lambda_k .
\]
Whenever the sequence of $\lambda_k$ decreases, this weighted average is at most $\lambda_1$. A constant term introduces $\lambda_0$, which can exceed $\lambda_1$. For instance,
\[
 S=\begin{pmatrix}1&.9&.5\\.9&1&.5\\.5&.5&1\end{pmatrix},\qquad
 y=(0,0,1)^\top
\]
is a positive definite Gram example with decreasing $\lambda_k$. Including diagonal pairs in the graph statistic gives $L(s)=0.29412$ and $L(e^s)=0.33529$. The centered function $e^s-1$ starts at power one and obeys the mixture bound.

\lead{Repeating the transformation}The function $h$ in Eq.~\eqref{eq:h} has nonnegative coefficients and zero constant term. Every composition inherits both properties. The mixture bound compares each round with the start. For the stronger comparison of consecutive rounds let $t=h^{\circ k}(s)$. Reweighting the current pairs by $h(t)/t$ moves from $L(t)$ to $L(h(t))$. The ratio increases with $t$ and $t$ increases with $s$. Applying the covariance argument to $m(s)$ proves $L(h(t))\le L(t)$ at every step. This is a statement about the population kernel and the specified distribution of training pairs.
\clearpage
\subsection*{From an ideal kernel to a finite search}
For $w\sim{\cal N}(0,\beta I)$ the characteristic function gives
\begin{align}
 \E_w\cos(w^\top(x-y))&=\exp(-\beta\|x-y\|^2/2),\\
 \cos(a-b)&=\cos a\cos b+\sin a\sin b .
\end{align}
The plus sign pairs the two real components of the complex feature. A cosine product alone also includes a term depending on $x+y$. At $\beta=1$ and for unit inputs, $\E_w\cos(w^\top x)=e^{-1/2}$ and the paired, uncentered kernel is $e^{s-1}$. Subtracting the mean feature gives
\[
 \E_w\langle\psi_w(x),\psi_w(y)\rangle=e^{s-1}-e^{-1}.
\]
With $m$ independent directions, append $\sqrt{\eta e/m}\,\psi_{w_j}(x)$ for each $j$ and normalize the resulting row. As $m$ grows the numerator of its pairwise similarity approaches $s+\eta(e^s-1)$ and the squared norm approaches $1+\eta(e-1)$. Their ratio is Eq.~\eqref{eq:h}.

\lead{What changes under supervision}A trained feature selector conditions the distribution of directions on observed errors. In a fitting episode, we learn which directions to retain by differentiating through the predictor. Write $E$ for the matrix of selected directions after appending zeros for the new coordinates and subtracting their mean. A convenient way to generate one proposal in the next round is
\[
 w'=\frac{1}{\sqrt{2}}\left(\xi+\frac{E^\top u}{\sqrt{k-1}}\right),
 \qquad \xi\sim{\cal N}(0,I_d),\quad u\sim{\cal N}(0,I_k).
\]
With independent Gaussian draws this has covariance $(I+E^\top E/(k-1))/2$. It preserves exploration in every direction, including coordinates introduced at the latest step. The implemented support expansion uses this sampling rule with $k=4$. The fitted objective is pseudo-query loss.

\lead{Selection in a finite bank}The kernel calculation motivates feeding selected coordinates back into the search. The finite search ranks features by their estimated effect on the current pseudo-query loss. At zero readout, the candidates share the same support gradient, so a single backward pass suffices to score all 32 directions in a view.
\clearpage
\section{Hermite directions and incremental prediction}
\label{sec:hermiteproof}
\lead{Where orthogonality holds}For $A\sim{\cal N}(0,1)$, define
\[
 H_m(a)=(-1)^m e^{a^2/2}\frac{d^m}{da^m}e^{-a^2/2}.
\]
Repeated integration by parts gives $\E[f(A)H_m(A)]=\E[f^{(m)}(A)]$ for polynomials $f$. Taking $f=H_n$ and using symmetry yields $\E[H_n(A)H_m(A)]=m!\mathbf1[m=n]$. For a multivariate input $X$ and a feature $f_j$, the relevant identity is
\[
 \E[f_j(X)H_m(A)]=\E[\E(f_j(X)\mid A)H_m(A)].
\]
A jointly Gaussian input and a polynomial feature of degree at most $m-1$ are sufficient, because the conditional expectation remains a lower-degree polynomial. The condition concerns the joint law. With $X=(A,A^2-1)$, the first coordinate is Gaussian and $H_2(A)$ exactly reproduces the second. This example explains the use of empirical residualization and per-direction normalization on real tables.

\lead{Exact gain for a refitted linear head}Decompose $g=P_Fg+g_\perp$. For $g_\perp\ne0$ the enlarged subspace is the orthogonal sum of the original subspace and $\operatorname{span}(g_\perp)$. Its projector is
\[
 P_{[F,g]}=P_F+\frac{g_\perp g_\perp^\top}{g_\perp^\top g_\perp}.
\]
The additional fitted vector is $g_\perp(g_\perp^\top r)/\|g_\perp\|^2$. Half its squared norm gives Eq.~\eqref{eq:gain}. For example, let $F$ span $e_1$, $y=3e_1+e_2$ and $g=10e_1+e_2$. Projecting gives $g_\perp=e_2$ and the exact reduction is $1/2$, independent of the coefficient ten. The original head can absorb that coefficient.

\lead{Direction selection}When $g$ is orthogonal to the existing columns, $g^\top r=g^\top y$. For candidates of equal energy, maximizing the gain in Eq.~\eqref{eq:gain} then amounts to maximizing $|g^\top y|$. On a table, projection scales vary with direction. We standardize each projection using its own training moments. For classification we use the gradient of the current scores and regularize the local curvature matrix. Equation~\eqref{eq:hermiteray} lets us find directions with strong quadratic residual structure, then estimate their predictive value in a separate fit.
\clearpage
\section{Exact local ranking statistics}
\label{sec:pairs}
Let $\phi_i\in\R^2$ be the cosine and sine of one candidate phase. For an update $m_i\mapsto m_i+\phi_i^\top v$, write $u_i=e^{-m_i/2}$ for positives and $v_j'=e^{m_j/2}$ for negatives. Replacing each margin by its difference from the common band center preserves each product $u_iv_j'$. In one band of size $n$, accumulate
\[
 \begin{array}{lll}
 P=\sum_+u_i,& U=\sum_+u_i\phi_i,& S=\sum_+u_i\phi_i\phi_i^\top,\\
 N=\sum_-v_j',& V=\sum_-v_j'\phi_j,& T=\sum_-v_j'\phi_j\phi_j^\top .
 \end{array}
\]
At zero update, Eq.~\eqref{eq:ranking} has loss $PN/(2n)$. Differentiating each pair and gathering the terms gives negative gradient and Hessian
\[
 b=\frac{NU-PV}{4n},\qquad
 A=\frac{NS+PT-UV^\top-VU^\top}{8n}.
\]
The two cross terms come from expanding $(\phi_i-\phi_j)(\phi_i-\phi_j)^\top$. The sums have constant dimension per candidate regardless of the number of row pairs. Sorting band codes once gives an efficient implementation by segmented reductions.

\lead{Cross-batch fitting}Sum the statistics over each width and band. For fitting batches $a,b$, use $v_a=(A_a+4I)^{-1}b_a$ and the analogous $v_b$. Score the coefficient on the other batch with its unpenalized quadratic gain. After selecting the strongest positive minimum of the two gains, the committed coefficient is
\[
 v_{\rm step}=\tfrac12(A_a+A_b+8I)^{-1}(b_a+b_b).
\]
This reuses the two sufficient statistics, so rescoring the chosen direction does not require revisiting the pairs.

\lead{A numerical check}Take one positive with margin zero and feature $(1,0)$, and one negative with margin zero and feature $(0,1)$. In one band the exact loss is $\exp(-(v_1-v_2)/2)/4$. The expressions give $b=(1,-1)^\top/8$ and $A=\left(\begin{smallmatrix}1&-1\\-1&1\end{smallmatrix}\right)/16$. A common shift of both margins is a null direction of the Hessian. Only the change in their relative score contributes to the objective.
\clearpage

\section{Classification and regression results}\label{app:ablate}
\subsection{Which computations account for the gain?}
We hold the checkpoint fixed and compare the effects of adding views, adapting the support memory and refining the order of nearby scores.

\tbl{TabArena classification. The middle block tests combinations in controlled ablations. The last row gives the complete system evaluated end to end.\label{tab:paths}}{
\begin{tabularx}{\linewidth}{@{}Xrr@{}}\toprule
Configuration & Elo & Rank\\\midrule
Native, eight members &1954.7&6\\
Eight members with validation-selected support adaptation &1976.4&5\\
Six groups with Hermite weights and auxiliary predictions &1990.5&3\\
Six groups with the family residual search &1991.3&3\\\midrule
Paired transfer of the eight-member adaptation &2013.0&2\\
\quad With broader pseudo-query exposure &2015.3&2\\
\quad With grouped residuals on larger binary tasks &2016.2&2\\
\midrule Full \sys{}, fixed configuration &\hi{2011.7}&\hi{2}\\
\bottomrule\end{tabularx}}

\lead{Comparing the two spaces}The prediction and representation paths gain 36.6 and 21.7 Elo over the native classifier. The paired ablation gains 58.3 Elo. The full system gains 57.0 Elo and ranks second in both clean installations.

\lead{Combining evidence}Transfer adds 21.7 Elo to the 48-view predictor, with 303 wins, 107 ties and 184 losses across splits. Validation selected the low-rank and key maps alone on 220 splits, the Fourier extension alone on 48, both on 231 and the original state on 95.

\lead{Ensemble diversity}At the auxiliary prediction stage, expanding from 32 to 48 members improves 25 of 38 datasets. Holding the 48 views fixed and changing just the added ensemble contribution, second-order weighting improves 19 of 38 against uniform weighting and 16 of 38 against first-order weighting. The clearest signal here comes from adding independent views.

\lead{Spending compute on new rows}Increasing the inner scoring ensemble from 16 to 48 members changed 84.3\% of frequency choices while the score-space system remained at 1991.3 Elo. Increasing the number of distinct training rows used for pseudo-query supervision was more productive. Across nine larger binary datasets, the mean fraction of the inner training population used in the 16 extension steps grew from 4.14\% to 19.46\%. The combined score increased from 2013.0 to 2015.3.

\lead{Specializing the loss}In the matched loss ablation, local pair ranking activates on 189 binary splits. It improves 101, ties five and declines on 83. The estimated gain is 4.16 Elo with a paired 95\% interval of $[-2.19,14.37]$. Churn accounts for much of this contrast. Dropping it changes the increment to $-0.29$ Elo. The end-to-end evaluation regenerates all views and measures the complete policy.
\clearpage
\subsection{Where do the classification improvements occur?}
\tbl{TabArena classification. Each dataset contributes its mean score.}{
\begin{tabular*}{\linewidth}{@{\extracolsep{\fill}}lrrr@{}}\toprule
Primary metric&\mdl{}&\sys{}&Improved\\\midrule
Binary AUC $\uparrow$&0.861680&\textbf{0.862235}&22/30\\
Multiclass log loss $\downarrow$&0.235102&\textbf{0.229629}&7/8\\
\bottomrule\end{tabular*}}
\fig{\begin{tikzpicture}[x=1cm,y=1cm,font=\sffamily\footnotesize,text=ink]
\node[anchor=west,font=\sffamily\small\bfseries] at (0,0){AUC gain};
\node[anchor=east,text=muted] at (15.65,0){22 of 30 improved};
\draw[line] (1.42,-2.48)--(15.5,-2.48);\node[anchor=east,text=muted] at (1.4,-2.48) {0.000};
\draw[line] (1.42,-1.68)--(15.5,-1.68);\node[anchor=east,text=muted] at (1.4,-1.68) {0.002};
\draw[line] (1.42,-0.8799999999999999)--(15.5,-0.8799999999999999);\node[anchor=east,text=muted] at (1.4,-0.8799999999999999) {0.004};
\draw[rust,line width=1.2pt] (1.7513333333333334,-2.48)--(1.7513333333333334,-2.639030229757151);\node[dot=rust] at (1.7513333333333334,-2.639030229757151) {};
\node[anchor=west,text=rust,fill=white,inner sep=1pt] at (1.8713333333333333,-2.199030229757151) {Is-this-a-good-customer};
\draw[rust,line width=1.2pt] (2.214,-2.48)--(2.214,-2.527848872234846);\node[dot=rust] at (2.214,-2.527848872234846) {};
\draw[rust,line width=1.2pt] (2.6766666666666667,-2.48)--(2.6766666666666667,-2.51196844034532);\node[dot=rust] at (2.6766666666666667,-2.51196844034532) {};
\draw[rust,line width=1.2pt] (3.1393333333333335,-2.48)--(3.1393333333333335,-2.5095305369232723);\node[dot=rust] at (3.1393333333333335,-2.5095305369232723) {};
\draw[rust,line width=1.2pt] (3.602,-2.48)--(3.602,-2.5045789078657354);\node[dot=rust] at (3.602,-2.5045789078657354) {};
\draw[rust,line width=1.2pt] (4.064666666666667,-2.48)--(4.064666666666667,-2.4973538752696935);\node[dot=rust] at (4.064666666666667,-2.4973538752696935) {};
\draw[rust,line width=1.2pt] (4.527333333333333,-2.48)--(4.527333333333333,-2.4830473175154477);\node[dot=rust] at (4.527333333333333,-2.4830473175154477) {};
\draw[rust,line width=1.2pt] (4.99,-2.48)--(4.99,-2.4813627588064113);\node[dot=rust] at (4.99,-2.4813627588064113) {};
\draw[pur,line width=1.2pt] (5.452666666666667,-2.48)--(5.452666666666667,-2.4785316534614976);\node[dot=pur] at (5.452666666666667,-2.4785316534614976) {};
\draw[pur,line width=1.2pt] (5.915333333333335,-2.48)--(5.915333333333335,-2.473725840023795);\node[dot=pur] at (5.915333333333335,-2.473725840023795) {};
\draw[pur,line width=1.2pt] (6.378,-2.48)--(6.378,-2.469987284611409);\node[dot=pur] at (6.378,-2.469987284611409) {};
\draw[pur,line width=1.2pt] (6.840666666666667,-2.48)--(6.840666666666667,-2.464314119859554);\node[dot=pur] at (6.840666666666667,-2.464314119859554) {};
\draw[pur,line width=1.2pt] (7.303333333333333,-2.48)--(7.303333333333333,-2.455289720710607);\node[dot=pur] at (7.303333333333333,-2.455289720710607) {};
\draw[pur,line width=1.2pt] (7.766,-2.48)--(7.766,-2.4358333333333357);\node[dot=pur] at (7.766,-2.4358333333333357) {};
\draw[pur,line width=1.2pt] (8.228666666666667,-2.48)--(8.228666666666667,-2.4335123548677684);\node[dot=pur] at (8.228666666666667,-2.4335123548677684) {};
\draw[pur,line width=1.2pt] (8.691333333333334,-2.48)--(8.691333333333334,-2.4316712772361377);\node[dot=pur] at (8.691333333333334,-2.4316712772361377) {};
\draw[pur,line width=1.2pt] (9.154,-2.48)--(9.154,-2.4284587261411206);\node[dot=pur] at (9.154,-2.4284587261411206) {};
\draw[pur,line width=1.2pt] (9.616666666666667,-2.48)--(9.616666666666667,-2.405884488022629);\node[dot=pur] at (9.616666666666667,-2.405884488022629) {};
\draw[pur,line width=1.2pt] (10.079333333333334,-2.48)--(10.079333333333334,-2.4011480620472545);\node[dot=pur] at (10.079333333333334,-2.4011480620472545) {};
\draw[pur,line width=1.2pt] (10.542,-2.48)--(10.542,-2.388507343212327);\node[dot=pur] at (10.542,-2.388507343212327) {};
\draw[pur,line width=1.2pt] (11.004666666666667,-2.48)--(11.004666666666667,-2.3307385151595095);\node[dot=pur] at (11.004666666666667,-2.3307385151595095) {};
\draw[pur,line width=1.2pt] (11.467333333333334,-2.48)--(11.467333333333334,-2.2441314993951034);\node[dot=pur] at (11.467333333333334,-2.2441314993951034) {};
\draw[pur,line width=1.2pt] (11.93,-2.48)--(11.93,-2.234166402263822);\node[dot=pur] at (11.93,-2.234166402263822) {};
\draw[pur,line width=1.2pt] (12.392666666666667,-2.48)--(12.392666666666667,-2.036773669139431);\node[dot=pur] at (12.392666666666667,-2.036773669139431) {};
\draw[pur,line width=1.2pt] (12.855333333333332,-2.48)--(12.855333333333332,-1.8341197046932445);\node[dot=pur] at (12.855333333333332,-1.8341197046932445) {};
\draw[pur,line width=1.2pt] (13.318,-2.48)--(13.318,-1.7977240806547845);\node[dot=pur] at (13.318,-1.7977240806547845) {};
\draw[pur,line width=1.2pt] (13.780666666666667,-2.48)--(13.780666666666667,-1.7645949233107538);\node[dot=pur] at (13.780666666666667,-1.7645949233107538) {};
\draw[pur,line width=1.2pt] (14.243333333333334,-2.48)--(14.243333333333334,-1.6460841604386445);\node[dot=pur] at (14.243333333333334,-1.6460841604386445) {};
\draw[pur,line width=1.2pt] (14.706000000000001,-2.48)--(14.706000000000001,-1.5291860194153335);\node[dot=pur] at (14.706000000000001,-1.5291860194153335) {};
\draw[pur,thin] (14.706000000000001,-1.5291860194153335)--(13.606000000000002,-1.0691860194153335);
\node[anchor=east,text=pur,fill=white,inner sep=1pt] at (13.606000000000002,-1.0691860194153335) {Taiwanese bankruptcy};
\draw[pur,line width=1.2pt] (15.168666666666667,-2.48)--(15.168666666666667,-0.9022797523410686);\node[dot=pur] at (15.168666666666667,-0.9022797523410686) {};
\node[anchor=east,text=pur,fill=white,inner sep=1pt] at (15.028666666666666,-0.9822797523410686) {churn};
\node[anchor=west,font=\sffamily\small\bfseries] at (0,-3.64){Log loss reduction};
\node[anchor=east,text=muted] at (15.65,-3.64){7 of 8 improved};
\draw[line] (1.42,-6.12)--(15.5,-6.12);\node[anchor=east,text=muted] at (1.4,-6.12) {0.000};
\draw[line] (1.42,-5.47)--(15.5,-5.47);\node[anchor=east,text=muted] at (1.4,-5.47) {0.010};
\draw[line] (1.42,-4.82)--(15.5,-4.82);\node[anchor=east,text=muted] at (1.4,-4.82) {0.020};
\draw[line] (1.42,-4.17)--(15.5,-4.17);\node[anchor=east,text=muted] at (1.4,-4.17) {0.030};
\draw[rust,line width=1.2pt] (2.3875,-6.12)--(2.3875,-6.158133922830081);\node[dot=rust] at (2.3875,-6.158133922830081) {};
\node[anchor=west,text=rust,fill=white,inner sep=1pt] at (2.5075000000000003,-5.718133922830081) {anneal};
\draw[pur,line width=1.2pt] (4.1225000000000005,-6.12)--(4.1225000000000005,-6.115903462404924);\node[dot=pur] at (4.1225000000000005,-6.115903462404924) {};
\draw[pur,line width=1.2pt] (5.8575,-6.12)--(5.8575,-6.096504123624402);\node[dot=pur] at (5.8575,-6.096504123624402) {};
\draw[pur,line width=1.2pt] (7.592500000000001,-6.12)--(7.592500000000001,-6.05916671791652);\node[dot=pur] at (7.592500000000001,-6.05916671791652) {};
\draw[pur,line width=1.2pt] (9.3275,-6.12)--(9.3275,-5.930507740673811);\node[dot=pur] at (9.3275,-5.930507740673811) {};
\draw[pur,line width=1.2pt] (11.0625,-6.12)--(11.0625,-5.802658597498292);\node[dot=pur] at (11.0625,-5.802658597498292) {};
\draw[pur,line width=1.2pt] (12.7975,-6.12)--(12.7975,-5.738912657117577);\node[dot=pur] at (12.7975,-5.738912657117577) {};
\draw[pur,line width=1.2pt] (14.5325,-6.12)--(14.5325,-4.212493712792172);\node[dot=pur] at (14.5325,-4.212493712792172) {};
\node[anchor=east,text=pur,fill=white,inner sep=1pt] at (14.3925,-4.292493712792172) {maternal health risk};
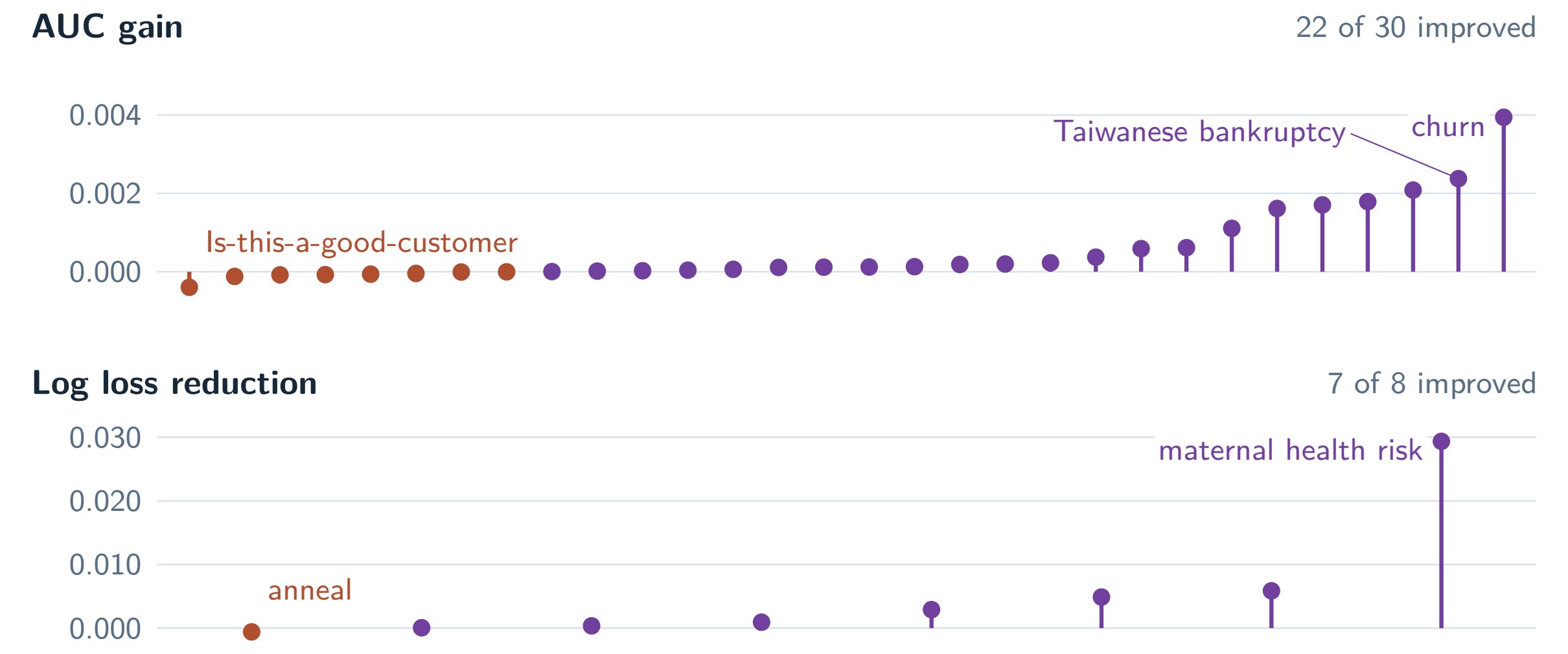
\end{tikzpicture}}{\textbf{Within-dataset changes on TabArena.} Each mark is one dataset, ordered by change in its primary metric. Purple marks favor Thinking and orange marks favor the native model. The scales differ because AUC measures ordering and log loss measures the probability assigned to the correct class.}

\lead{Sensitivity to the dataset mix}The 57.0-point gain ranges from 45.8 to 62.2 when omitting each dataset in turn. In 2,000 paired resamples of whole datasets, the descriptive 95\% interval is $[25.8,96.6]$ Elo. The system places in the top two in 64.9\% of these resamples.

\lead{Multiclass confidence}On maternal health risk, average log loss decreases from 0.40276 to 0.37342. The system improves 27 of 30 splits and beats an average of 23.23 additional reference models. On SDSS17 it improves all nine splits, reducing loss from 0.05998 to 0.05707. The two tasks differ in their starting error by almost a factor of seven.

\lead{Binary ordering}On churn, AUC rises from 0.93280 to 0.93675. The net change is 13.22 additional reference methods beaten per split. On Taiwanese bankruptcy prediction, AUC rises from 0.95752 to 0.95989 with improvements on eight of nine splits. Each of these tasks gives a measurable gain even though the native model already ranks most positive--negative pairs correctly.

\lead{Magnitude and frequency}On anneal, Thinking improves 22 of 30 splits, yet the average loss rises by 0.00059. The size of the declines in the remaining splits outweighs the more frequent gains. On hiva agnostic a reduction of just 0.00094 in log loss is enough to move past 17.89 additional references on average. These cases explain why we examine the primary metric, the distribution of its changes, and competitive ranking together.
\clearpage
\subsection{How do the results compare across reference pools?}\label{app:panels}
We add the native model and the full policy separately to the same fixed reference panel for each task. Both evaluations use identical splits. The benchmark software also supplies a newer TabArena reference pool. All eight entries have the same positions in both comparisons.

\tbl{\textbf{Full benchmark results.} Each cell gives Elo and position. Gains use the unrounded ratings in the main comparison. Both installations give the same scores and positions at the precision shown.}{
\setlength{\tabcolsep}{3pt}
\begin{tabular*}{\linewidth}{@{\extracolsep{\fill}}llrrr@{}}\toprule
Benchmark & Task & Native & Thinking & Gain\\\midrule
\multicolumn{5}{@{}l}{\textbf{Main comparison}}\\[2pt]
TabArena & Classification & 1954.7 (6/123) & \hi{2011.7 (2/123)} & $+57.0$\\
& Regression & 2357.9 (7/117) & \hi{2481.3 (3/117)} & $+123.4$\\
BeyondArena & Classification & 1420.3 (5/55) & \hi{1471.6 (4/55)} & $+51.3$\\
& Regression & 1440.5 (6/54) & \hi{1562.7 (3/54)} & $+122.2$\\\midrule
\multicolumn{5}{@{}l}{\textbf{Benchmark software comparison}}\\[2pt]
TabArena & Classification & 1942.1 (6/128) & 1998.6 (2/128) & $+56.5$\\
& Regression & 2329.6 (7/125) & 2450.7 (3/125) & $+121.1$\\
BeyondArena & Classification & 1420.3 (5/55) & 1471.6 (4/55) & $+51.3$\\
& Regression & 1440.5 (6/54) & 1562.7 (3/54) & $+122.2$\\
\bottomrule\end{tabular*}}

\lead{Reproducibility}Each installation evaluates 2,816 splits for the native model and the same 2,816 for the policy. The two runs agree exactly on 5,617 primary scores. The remaining 15 are regression RMSE values on BeyondArena, with a maximum absolute difference below $2\times10^{-15}$.

\lead{Fixed configuration}The policy uses internal seed zero on TabArena and on BeyondArena regression. BeyondArena classification takes the split seed from the benchmark. Both regression tasks use a fixed permutation of training rows with seed 86420.

\lead{Sensitivity to the seed}On TabArena regression, the third and fourth systems in the main comparison are separated by 0.1 Elo. Across five seeds (0, 17, 23, 42 and 20261218), the policy averages 2471.1 Elo and ranks between third and sixth. Averaging the five RMSE values for each split before scoring gives 2476.3 Elo and fifth place. The rank is sensitive to the seed even though the fixed configuration reproduces across installations.
\clearpage
\subsection{Regression on the two benchmarks}\label{app:reg}
We use a separate \mdl{} regressor with numerical label embeddings and a head that predicts 999 quantiles. We freeze the same regression checkpoint on both benchmarks. The native predictor uses eight views. The main TabArena experiment uses 72 views. The main BeyondArena experiment varies the available views with the training population and split structure.

\tbl{\textbf{Regression Elo and RMSE.} We compare each predictor with the same external references within a benchmark. The last two columns count lower mean RMSE by dataset and lower RMSE by split, respectively.}{
\begin{tabular*}{\linewidth}{@{\extracolsep{\fill}}lrrrrr@{}}\toprule
Benchmark & Native & Thinking & Gain & Datasets & Splits\\\midrule
\tabinput figures/regressionBoard.tex
\bottomrule\end{tabular*}}

\lead{How a representation changes a distribution}Rank and inverse hyperbolic sine transformations let the same regressor resolve different parts of the response range. For a nonlinear transformation $T$, we return every predicted quantile to the original units before averaging,
\[
   \mu_j(x)=\frac1{999}\sum_{k=1}^{999} T_j^{-1}\big(\widehat q_{jk}(x)\big).
\]
An average taken before the inverse transformation would generally give a different answer. We can now compare the means and interval widths from different representations on one scale.

\lead{From views to forecasts}On TabArena we average three eight-member groups at matching quantiles to obtain one native distribution. We retain six transformed distributions separately, each from eight more views. The transformations include recursive feature interactions, phase and algebraic features, detrending and alternative target scales. Predictions on three held-out training folds determine global mixing weights, calibration and a bounded kernel correction.

\lead{Row-specific evidence}Two groups with similar average errors can give very different intervals for the same query. We adjust each group's weight using its central 80\% interval on the original target scale. The adjustment weakens when the consensus interval contains few distinct training responses.

\lead{Holding the views fixed}We compared global mixture weights with this row-specific adjustment on all 222 TabArena splits. The adjustment added 9.6 Elo using identical quantiles from the same 72 views.
\clearpage
\subsection{Estimating reliability for a continuous target}
Let $\pi_j$ be the global weights and $w_j$ the difference between the 90th and 10th percentiles predicted by view group $j$. Let $s$ be the median of the seven widths for the query, floored at 5\% of the median training-fold width and at $10^{-12}$. Take the median lower endpoint and median upper endpoint across views. Count the distinct training responses $n$ in this closed interval. We update the weights by
\begin{align*}
 r&=\frac{n^2}{n^2+16},\qquad
 u_j=\clip\!\left(\log\frac{w_j+0.2s}{1.2s},-1,1\right),\\
 d_j&=0.35\tanh(u_j/0.35),\qquad
 \pi'_j=\frac{\pi_j\exp(-3.5 r d_j)}{\sum_k\pi_k\exp(-3.5 r d_k)} .
\end{align*}
When $n=0$, the original weights are unchanged. Four distinct values give half strength. Only the weighted mean component receives the increment $\sum_j(\pi'_j-\pi_j)\mu_j$, scaled by its existing mixture coefficient. The calibration and kernel terms stay fixed.

\lead{Repeated values and grouped observations}In the main BeyondArena experiment, 243 splits use the standard readout. In a small random sample, a common target value can make an interval narrow simply because many observations are identical. For up to 512 training rows we construct features from the geometry of the training fold. If a value $a$ occurs at least $\max(8,0.1N)$ times with at least 24 other observations, we also use the decomposition
\[
 \mathbb{E}[Y\mid x]=a+P(Y\ne a\mid x)\,\mathbb{E}[Y-a\mid Y\ne a,x].
\]
This gives the predictor separate estimates of how often the response leaves $a$ and how far it moves. Of 212 small random splits, 106 use the two-part estimate.

On 92 grouped splits, an auxiliary network uses projections that capture variation between entities. Held-out entities determine its weight. Above 200,000 training rows, we match recurring daily observations to earlier states in temporal panels (three splits). For the remaining large temporal tasks (four splits), we fit CatBoost~\cite{cat} on each training prefix and rank the columns by importance. One view retains every column. Two others retain up to 64 and 128 of the highest-ranked columns, respectively. The last view also maps target ranks to normal quantiles. Three forward validation windows determine the weights of the three forecasts and the tree prediction. Every final view retains the full training history.

\lead{Evaluation}We use the All reference pools. TabArena budgets one hour per split and BeyondArena budgets four hours for the native model and eight for the system. The native budget covers fitting. The system budget covers fitting and prediction. The median reduction in mean RMSE across datasets is 0.27\% on TabArena and 0.36\% on BeyondArena.

\clearpage

\section{Two spaces and their combination by dataset}\label{app:paths}
Prediction (48 views) and Representation (8 views) are evaluated separately on the same splits. Paired transfers the learned context change to Prediction. Full reports the fixed configuration evaluated end to end. Comparisons use unrounded means over the same splits.
\par\medskip
{\linespread{1.01}\footnotesize\setlength{\tabcolsep}{3pt}\renewcommand{\arraystretch}{1.17}
\begin{tabular*}{\linewidth}{@{\extracolsep{\fill}}lrrrrr@{}}\toprule
Dataset & Native & \prediction{Prediction} & \representation{Representation} & Paired & Full\\
\tabinput figures/pathRows.tex
\bottomrule\end{tabular*}\par}
\clearpage
\section{TabArena results by dataset}
\label{sec:tabrows}
Each entry averages the primary metric over the indicated splits. Positive gain favors Thinking. The last column is the change in the mean number of reference methods beaten per split. Bold marks the better score.
\par\medskip
{\linespread{1.01}\footnotesize\setlength{\tabcolsep}{3.2pt}\renewcommand{\arraystretch}{1.19}
\begin{tabular*}{\linewidth}{@{\extracolsep{\fill}}lrrrrr@{}}\toprule
Dataset & Splits & \mdl{} & Thinking & Gain & Net wins\\
\tabinput figures/tabRows.tex
\bottomrule\end{tabular*}\par}
\clearpage
\section{BeyondArena results by dataset}\label{app:beyond}
\newcommand{\beyondpart}[2]{\textcolor{blue}{\textbf{BeyondArena classification\quad #1 of 3}}\par
\smallskip{\small\linespread{1.04}\renewcommand{\arraystretch}{1.24}\setlength{\tabcolsep}{4pt}
\begin{tabular*}{\linewidth}{@{\extracolsep{\fill}}llrlr@{}}\toprule
Dataset & Split type & Splits & Metric & Thinking\\\midrule
\tabinput figures/#2.tex
\bottomrule\end{tabular*}\par}}
Scores are means over the indicated splits. Higher AUC and lower log loss are better. Table~6 compares the native and full predictors on the nine datasets above capacity.
\par\medskip
\beyondpart{1}{beyond1}
\clearpage
\beyondpart{2}{beyond2}
\clearpage
\beyondpart{3}{beyond3}

\clearpage
\section{Regression results by dataset}\label{app:breg}
Each row compares the native regressor and the full policy on the same splits. Gain is the percentage reduction in the dataset's mean RMSE. We compute gains before rounding.

\newcommand{\regrows}[2]{\par\medskip\textbf{#1}\par\smallskip
{\linespread{1.01}\footnotesize\setlength{\tabcolsep}{3pt}\renewcommand{\arraystretch}{1.39}
\begin{tabular*}{\linewidth}{@{\extracolsep{\fill}}lrrrr@{}}\toprule
Dataset & Splits & Native & Thinking & Gain\\\midrule
\tabinput figures/#2.tex
\bottomrule\end{tabular*}\par}}
\regrows{TabArena\quad 13 datasets, 222 splits}{regressionRows}
\regrows{BeyondArena\quad 44 datasets, 554 splits\quad (1 of 2)}{breg1}
\clearpage
\regrows{BeyondArena regression\quad (2 of 2)}{breg2}

\clearpage
\section{RefineICL-2-Thinking across benchmarks}\label{app:unified-thinking}
For a new table, the policy takes labeled rows, a task type, a random seed and any group or time constraints. The task type specifies the candidate corrections. Predictions on held-out training rows tell us which corrections to use and how much weight to give them. At prediction time we apply the fitted rule to each new row.

\lead{Validation}We hold out individual rows for independent observations, entire groups for unseen entities and later blocks for forecasts. We remove any overlap in protected entities. The seed controls sampling, random splits and feature search.

\subsection{Classification}
The classifier combines Hermite weighting, recursive Fourier search and paired transfer. A tree can contribute in both spaces. In \prediction{prediction space}, we can blend its class scores with the ensemble. In \representation{representation space}, we can append its class probabilities to the input features. Each tree prediction used as a support feature comes from a tree fitted without that row.

A tree that adds little to a vote may still help the classifier identify similar rows. When validation favors the reference scores over a direct blend, we test whether the tree adds information beyond a rescaling of those scores. We remove the rescaling component from the tree logits and require the residual direction to reduce log loss in every calibration fold.

We compare eight matched views with and without the selected features. As in Appendix~\ref{sec:paired}, we transfer a bounded fraction of the change to the ensemble.

\subsection{Regression}
For each of three feature families (interactions, phase features and algebraic transformations), we search twice with different row orders. Each search supplies four views. We pool their quantiles and apply the interval weighting in Appendix~\ref{app:reg}.

A narrow interval can accompany a systematically high forecast. We estimate an offset $a$ and a slope correction $b$ from held-out residuals. Let $m(x)$ be the reference forecast, $\bar m$ the average of its calibration block means and $w$ its weight after blending with auxiliary forecasts. We add
\[
              w\bigl[a+b\bigl(m(x)-\bar m\bigr)\bigr]
\]
to the mixture. We shrink each coefficient toward zero according to its uncertainty. We require at least two usable blocks and retain a coefficient only if its sign agrees across all of them.

\tbl{\textbf{A shared policy across 2,816 splits.} We use one score per split from the evaluation runs and the reference pools of Section~\ref{sec:results}. Gains use unrounded ratings relative to the native predictor.}{
\begin{tabular*}{\linewidth}{@{\extracolsep{\fill}}llrrrr@{}}\toprule
Benchmark & Task & Splits & Thinking Elo & Rank & Gain\\\midrule
TabArena & Classification & 594 & 1996.2 & 2/123 & $+41.5$\\
& Regression & 222 & 2477.6 & 5/117 & $+119.7$\\\midrule
BeyondArena & Classification & 1,446 & 1437.8 & 4/55 & $+17.6$\\
& Regression & 554 & 1513.6 & 5/54 & $+73.1$\\
\bottomrule\end{tabular*}}

\end{document}